\pdfoutput=1
\documentclass[letterpaper]{article} 
\usepackage[preprint]{aaai2027}
\usepackage[hyphens]{url}  
\usepackage{graphicx} 
\usepackage{amsmath}
\usepackage{amssymb}
\usepackage{natbib}  
\usepackage{caption} 
\usepackage{algorithm}
\usepackage{algorithmic}

\usepackage{newfloat}
\usepackage{listings}
\DeclareCaptionStyle{ruled}{labelfont=normalfont,labelsep=colon,strut=off} 
\floatstyle{ruled}
\newfloat{listing}{tb}{lst}{}
\floatname{listing}{Listing}

\usepackage{booktabs}
\usepackage{multirow}

\title{MAB-Sparse: Accelerating MLLM Prefill via \\ Modality-Aware Balanced  N:M Activation Sparsity}
\author{
    Yaoxin Yang\textsuperscript{\rm 1}\equalcontrib,
    Peng Ye\textsuperscript{\rm 3}\textsuperscript{\rm 4}\equalcontrib,
    Maosen Zhao\textsuperscript{\rm 2}\textsuperscript{\rm 1}\equalcontrib,
    Chenyu Huang\textsuperscript{\rm 1},
    Xudong Tan\textsuperscript{\rm 1},
    Jia Hao\textsuperscript{\rm 5},
    Tao Chen\textsuperscript{\rm 1}\textsuperscript{\rm 2}\corresponding
}
\affiliations{
    \textsuperscript{\rm 1}College of Future Information Technology, Fudan University\\
    \textsuperscript{\rm 2}Shanghai Innovation Institute\\
    \textsuperscript{\rm 3}Shanghai Artificial Intelligence Laboratory\\
    \textsuperscript{\rm 4}The Chinese University of Hong Kong\\
    \textsuperscript{\rm 5}Zhangjiang Laboratory

}

\begin{document}

\maketitle

\begin{abstract}
Multimodal large language models (MLLMs) process many visual and text tokens during prefill, making decoder linear layers a major inference bottleneck. N:M
activation sparsity can reduce this cost,
but existing methods overlook multimodal activation characteristics. 
Our work presents the first systematic study of N:M activation sparsity for MLLM prefill and identifies two key challenges: visual and text tokens rely on different important channels, and important channels compete for a fixed retention budget within local groups. 
To this end, we propose MAB-Sparse, a Modality-Aware Balanced N:M Activation Sparsity framework. 
First, Modality-aware Channel Reordering (MCR) combines modality-specific activation statistics with weight sensitivity to distribute important channels across local groups at three activation sites. Second, Head-aware Balanced Grouping (HBG) exploits head-level importance to construct stratified cross-head groups at shared within-head dimensions. 
Third, a fused CUDA packing kernel performs mapped reads, dynamic Top-$N$ selection, and sparse packing for direct sparse-GEMM execution. Experiments on four MLLMs and nine multimodal benchmarks show that MAB-Sparse better preserves performance
than existing methods under 2:4, 4:8, and 8:16 sparsity, while achieving up to
$1.62\times$ decoder-prefill speedup.
\end{abstract}

\section{Introduction}
\label{Introduction}

Multimodal large language models (MLLMs) have made remarkable progress on complex multimodal tasks~\cite{alayrac2022flamingo,li2023blip,liu2023visual}.
Unlike text-only LLMs, MLLMs must additionally process visual tokens produced by a vision encoder. A large number of visual tokens are fed into the LLM decoder together with text tokens, substantially increasing the subsequent computational cost. In long-context scenarios involving high-resolution images, document pages, or multiple images, the visual sequence becomes even longer, further exacerbating this issue~\cite{wang2024qwen2,li2024llava}.
Before decoding begins, MLLMs must process all input tokens at once during the prefill phase. Consequently, all these visual tokens participate in computation at every decoder layer, making prefill a major component of the overall inference cost. Reducing the computational cost of MLLM prefill is therefore a key challenge for efficient multimodal inference.

\begin{figure}[t]
    \centering
    \includegraphics[width=\columnwidth]{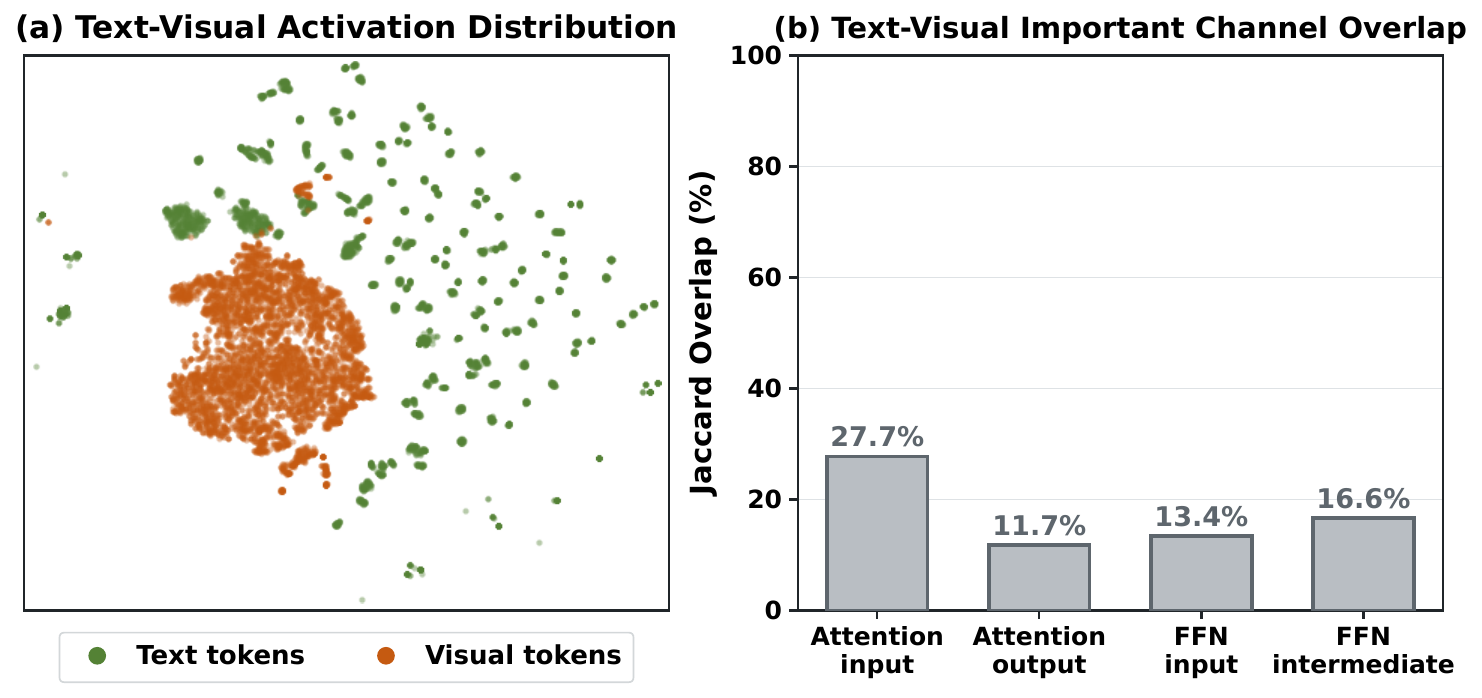}
    \caption{Text-visual activation differences in Qwen3-VL-8B-Instruct on the ShareGPT4V dataset. (a) t-SNE visualization of text-visual activations. (b) Overlap of text-visual important activation channels.}
    \label{fig:text-visual-activation-differences}
\end{figure}

Existing studies have reduced MLLM prefill inference costs from several perspectives, including efficient attention kernels, quantization, and visual-token compression~\cite{dao2024flashattention,wang2024qvlm,li2025mbq,chen2024image,zhang2024sparsevlm,Yang_2025_CVPR}.
Beyond these optimizations, the multimodal sequence must still pass through numerous dense linear projections at every decoder layer, making linear-layer computation an important remaining target for efficient prefill. N:M activation sparsity provides a natural way to address this cost: it imposes a structured sparsity constraint on the input activations of linear layers, retaining only $N$ important activations within every $M$ consecutive channels and thereby reducing linear-layer computation through sparse matrix multiplication kernels~\cite{haziza2025accelerating}.
Most existing studies on N:M activation sparsity focus on the decoding phase or unimodal LLM inference~\cite{wang2024q,liu2025training,haziza2025accelerating}.
More recently, Amber Pruner was the first to introduce N:M activation sparsity for the LLM prefill phase~\cite{an2025amber}.
However, Amber Pruner does not account for the characteristics of multimodal inputs in MLLMs, and directly transferring it to multimodal tasks causes performance degradation. Designing N:M activation sparsity specifically for MLLM prefill therefore remains a problem that has not been systematically studied.

\begin{figure}[t]
    \centering
    \includegraphics[width=\columnwidth]{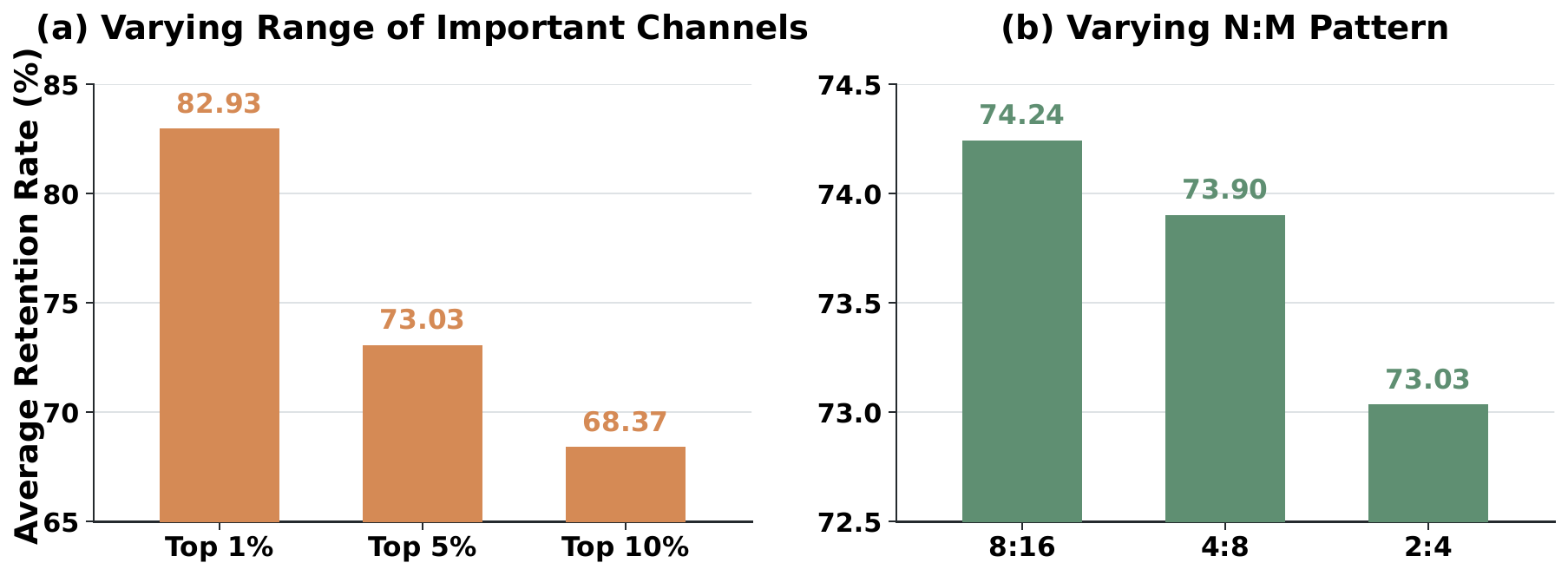}
    \caption{Important-channel retention under native top-$k$ on Qwen3-VL-8B-Instruct using ShareGPT4V. (a) Under 2:4 sparsity, retention decreases as the range of important channels expands from the top 1\% to the top 10\%. (b) For the top 5\% channels at 50\% density, retention falls as the local budget shrinks from 8:16 to 2:4, indicating intensified competition, while substantial losses persist across all patterns.}
    \label{fig:important-channel-retention}
\end{figure}

To fill this gap, we analyze modality-specific activations in the MLLM decoder. Unlike text-only LLMs, MLLM prefill jointly carries text semantics and visual perception. As shown in Figure~\ref{fig:text-visual-activation-differences}, text and visual tokens exhibit clearly separated activation distributions, while their high-importance channels overlap only partially, indicating that modality-agnostic importance estimation cannot reliably preserve critical information from both modalities. Beyond these modality differences, we further find that, under native contiguous grouping, the average retention of important channels across four activation sites decreases as the evaluated range expands from the top 1\% to the top 10\% under 2:4 sparsity (Figure~\ref{fig:important-channel-retention}(a)). We attribute this trend to competition among important channels: each $M$-channel group provides only $N$ retained positions, so clustered important channels compete and some are discarded. Figure~\ref{fig:important-channel-retention}(b) further supports this explanation. At the same 50\% density, changing the pattern from 8:16 to 4:8 and 2:4 reduces the local retention budget from eight positions to four and two, and retention decreases accordingly. Thus, smaller local budgets intensify competition; larger budgets alleviate it, although substantial important-channel loss remains. Therefore, N:M activation sparsity for MLLM prefill should combine modality-aware importance estimation with balanced grouping to mitigate important-channel competition under limited local budgets.

Based on these observations, we propose MAB-Sparse, a Modality-Aware Balanced N:M Activation Sparsity framework for MLLM prefill. MAB-Sparse performs offline balanced grouping and online dynamic packing across all four activation sites. Offline, for Attention Input, FFN Input, and FFN Intermediate, Modality-aware Channel Reordering (MCR) combines text and visual activation statistics with linear-layer weight sensitivity to estimate channel importance and constructs balanced reordered groups. By distributing high-importance channels from both modalities across local groups, MCR mitigates their competition for the fixed local Top-$N$ budget. Attention Output exposes an explicit head-channel structure that enables importance balancing at head granularity. Head-aware Balanced Grouping (HBG) uses modality-aware head importance to construct stratified cross-head groups from channels at the same within-head dimension, drawn from heads at different importance levels, systematically dispersing channels associated with important heads across local groups to mitigate competition under the fixed local budget. Online, our CUDA packing kernel uses the offline balanced permutations to perform activation mapping, local Top-$N$ selection, and sparse packing, and directly feeds the packed results to sparse GEMM.

We comprehensively evaluate MAB-Sparse on LLaVA-OneVision-1.5-8B, Qwen3-VL-8B, Qwen3-VL-32B, and Qwen3-VL-30B-A3B across general visual question answering, OCR and document understanding, hallucination evaluation, long-context understanding, and complex multimodal reasoning. Experiments show that MAB-Sparse better preserves model performance under 2:4, 4:8, and 8:16 sparsity, while our sparse operator achieves up to $1.62\times$ decoder-prefill speedup in practice.

Our contributions are as follows:
\begin{enumerate}
    \item To the best of our knowledge, we present the first systematic study of N:M activation sparsity for MLLM prefill and reveal two key issues: modality-dependent differences in important channels and competition among important channels under a fixed local sparsity budget.
    \item We propose MAB-Sparse. MCR evenly distributes important channels from different modalities across local groups at three activation sites; HBG constructs importance-stratified cross-head groups for the head-structured Attention Output. We further design a CUDA packing kernel to achieve practical hardware acceleration.
    \item We comprehensively evaluate MAB-Sparse on four MLLMs spanning different architectures and scales across diverse multimodal benchmarks. Experiments show that MAB-Sparse better preserves model performance and that our sparse operator achieves up to $1.62\times$ decoder-prefill speedup in practice.
\end{enumerate}

\section{Related Work}
\label{Related Work}

\noindent\textbf{Multimodal Large Language Models.}
Multimodal large language models 
connect visual encoders to autoregressive
language decoders. Flamingo~\cite{alayrac2022flamingo} injects visual context through gated cross-attention,
BLIP-2~\cite{li2023blip} bridges frozen vision and language models with a Q-Former, and LLaVA~\cite{liu2023visual} uses
projection-based visual instruction tuning.
Qwen2-VL~\cite{wang2024qwen2} and LLaVA-OneVision~\cite{li2024llava} further support arbitrary-resolution images,
multiple images, and videos, but their longer visual sequences increase decoder
cost.
Existing efficiency work improves attention kernels with FlashAttention-2~\cite{dao2024flashattention},
adapts quantization to MLLMs through Q-VLM~\cite{wang2024qvlm} and MBQ~\cite{li2025mbq}, or reduces visual tokens
through pruning, merging, and selection with FastV~\cite{chen2024image}, LLaVA-PruMerge~\cite{shang2025llava}, and
SparseVLM~\cite{zhang2024sparsevlm}.
These approaches primarily optimize attention, representation precision, or
sequence length. Redundancy in decoder linear-layer activations during
multimodal prefill remains less explored, motivating structured activation
sparsity that preserves the original token stream.

\noindent\textbf{Activation Sparsity.}
Activation sparsity 
reduces input-dependent computation while retaining dense
weights~\cite{liu2023deja,lee2024cats,song2023powerinfer}. ReLU Strikes Back~\cite{mirzadeh2024relu}, ProSparse~\cite{song2025prosparse}, and Turbo Sparse~\cite{song2024turbo} induce intrinsic FFN
sparsity through training, while Q-Sparse~\cite{wang2024q} applies trainable
Top-$K$ selection across activations.
TEAL~\cite{liu2025training} performs training-free magnitude pruning and
demonstrates sparse-kernel decoding acceleration. However, retraining
requirements, irregular patterns, and a focus on autoregressive decoding
complicate efficient prefill deployment.
Structured N:M sparsity is more
hardware-friendly because each local group retains exactly $N$ of $M$ values.
Prior 2:4 activation sparsity~\cite{haziza2025accelerating} exploits intrinsic
zeros in Squared-ReLU FFNs but assumes a sparsity-aware architecture. Amber
Pruner~\cite{an2025amber} extends training-free, weight-aware N:M activation
sparsity to text-LLM prefill. These methods do not account for
modality-dependent activation statistics or the head structure of attention
outputs in MLLMs. MAB-Sparse addresses this gap with modality-aware channel
reordering, head-aware grouping, and fused sparse packing.

\section{Method}
\label{Method}

\subsection{Preliminaries}

\noindent\textbf{Decoder activations.}
Consider an MLLM decoder layer that processes $T$ prefill tokens, including both
text and visual tokens. Let $\mathbf{X}\in\mathbb{R}^{T\times D}$ denote its
 input, where the layer index is omitted for clarity. Let
$\mathbf{A}=\operatorname{Norm}_{\mathrm{attn}}(\mathbf{X})$ denote the
Attention Input. It is projected into $\mathbf{Q}$, $\mathbf{K}$, and
$\mathbf{V}$ by $\mathbf{W}_{q}$, $\mathbf{W}_{k}$, and $\mathbf{W}_{v}$,
respectively. Their multi-head attention output is
$\mathbf{O}=\operatorname{Concat}_{h=1}^{H}
\bigl(\operatorname{Attn}_{h}(\mathbf{Q},\mathbf{K},\mathbf{V})\bigr)$.
The output projection and residual connection yield
$\mathbf{Y}=\mathbf{X}+\operatorname{vec}(\mathbf{O})\mathbf{W}_{o}^{\top}$,
whose normalized activation
$\mathbf{F}=\operatorname{Norm}_{\mathrm{ffn}}(\mathbf{Y})$ is the FFN Input.
The gated FFN then computes
\begin{equation}
\begin{aligned}
\mathbf{Z} &= \operatorname{SiLU}(\mathbf{F}\mathbf{W}_{\mathrm{gate}}^{\top})
\odot \bigl(\mathbf{F}\mathbf{W}_{\mathrm{up}}^{\top}\bigr), \\
\mathbf{X}' &= \mathbf{Y}+\mathbf{Z}\mathbf{W}_{\mathrm{down}}^{\top}.
\end{aligned}
\label{eq:decoder-activations}
\end{equation}
Here, $\mathbf{A}$, $\mathbf{O}$, $\mathbf{F}$, and $\mathbf{Z}$ correspond
to the Attention Input, Attention Output, FFN Input, and FFN Intermediate
sites in Figure~\ref{fig:mab-sparse-overview}, respectively. The first, third,
and fourth sites are token-by-channel matrices. Before the output projection,
$\mathbf{O}\in\mathbb{R}^{T\times H\times d_h}$ preserves an explicit
multi-head layout, where $D=Hd_h$. Our goal is to sparsify all four activations
during prefill without retraining or modifying the decoder topology.

\noindent\textbf{N:M activation sparsity.}
For a linear transform $\mathbf{Y}=\mathbf{X}\mathbf{W}^{\top}$, N:M
activation sparsity partitions the input channels into contiguous groups
$\{\mathcal{G}_g\}$ of size $M$ and retains $N$ activations per group for each
token. Given a binary mask $\mathbf{B}$, the sparse activation
$\widetilde{\mathbf{X}}$ satisfies
\begin{equation}
\widetilde{\mathbf{X}}=\mathbf{X}\odot\mathbf{B},\qquad
\sum_{c\in\mathcal{G}_g}B_{t,c}=N,\quad \forall t,g.
\label{eq:nm-sparsity}
\end{equation}
Let $\mathcal{P}_{N:M}(\mathbf{X},\mathbf{S})$ denote the local Top-$N$ operator
that selects the $N$ channels with the largest scores in every $M$-channel
group. This regular structure allows the resulting activations to be consumed
by structured sparse matrix multiplication.

\subsection{MAB-Sparse}

\begin{figure*}[t]
    \centering
    \includegraphics[width=\textwidth]{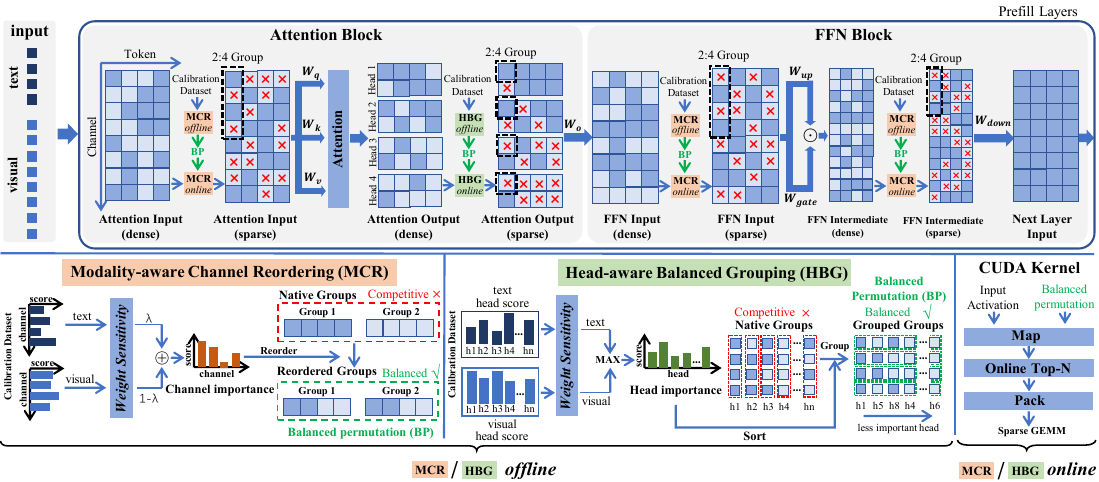}
    \caption{Overview of MAB-Sparse (illustrated with 2:4 sparsity). Offline, MCR uses modality-aware channel importance to construct balanced channel groups for Attention Input, FFN Input, and FFN Intermediate; HBG uses modality-aware head importance to construct stratified cross-head groups for Attention Output, each comprising channels at the same within-head dimension from different importance strata to disperse channels associated with high-importance heads. Online, our CUDA kernel performs dynamic 2:4 packing at each activation site and directly feeds the results to sparse GEMM.}
    \label{fig:mab-sparse-overview}
\end{figure*}

As illustrated in Figure~\ref{fig:mab-sparse-overview}, MAB-Sparse separates
offline balanced grouping from online dynamic packing across all four decoder
activation sites. Offline importance estimates combine text and visual
calibration statistics with weight sensitivity. Modality-aware Channel
Reordering (MCR) constructs balanced channel permutations for Attention Input,
FFN Input, and FFN Intermediate, whereas Head-aware Balanced Grouping (HBG)
uses head-level importance to construct stratified cross-head groups for
Attention Output. These four sites feed the Q/K/V, Output, Gate/Up, and Down
projections, respectively; all intervening decoder operations remain dense. At
inference, a shared CUDA kernel maps each activation using its offline
permutation, performs local Top-$N$ selection, packs the retained values, and
directly feeds them to sparse GEMM.

\subsubsection{Modality-aware Channel Reordering}

MCR applies to Attention Input, FFN Input, and FFN Intermediate. For a site
$s$, let $\mathbf{X}^{s}\in\mathbb{R}^{T\times D_s}$ denote its activation.
We partition calibration tokens into $\mathcal{T}_{\mathrm{text}}$ and
$\mathcal{T}_{\mathrm{visual}}$. The modality-specific second-moment statistic
of channel $c$ is
\begin{equation}
A_{s,c}^{m}=\frac{1}{|\mathcal{T}_{m}|}
\sum_{t\in\mathcal{T}_{m}}\left(X_{t,c}^{s}\right)^2,
\qquad m\in\{\mathrm{text},\mathrm{visual}\}.
\label{eq:channel-statistics}
\end{equation}
Each site can be consumed by multiple projections:
$\mathcal{W}_{\mathrm{attn\_in}}=\{\mathbf{W}_q,\mathbf{W}_k,\mathbf{W}_v\}$,
$\mathcal{W}_{\mathrm{ffn\_in}}=\{\mathbf{W}_{\mathrm{gate}},
\mathbf{W}_{\mathrm{up}}\}$, and
$\mathcal{W}_{\mathrm{ffn\_mid}}=\{\mathbf{W}_{\mathrm{down}}\}$.

We use $\operatorname{Norm}(\mathbf{v})=
\mathbf{v}/\max\{\operatorname{mean}(\mathbf{v}),\epsilon\}$, with
$\epsilon=10^{-12}$ for numerical stability. For consumer $W$, the channel-wise
weight sensitivity is $\omega_{s,c}^{W}=\lVert\mathbf{W}_{:,c}\rVert_2^2$.
We combine activation and weight sensitivity, normalizing each modality-consumer
pair:
\begin{equation}
U_{s,c}^{m,W}=\operatorname{Norm}
\left(A_{s,c}^{m}\omega_{s,c}^{W}\right),
\label{eq:modality-aware-score}
\end{equation}
The modality-aware channel importance is then
\begin{equation}
I_{s,c}=\sum_{W\in\mathcal{W}_{s}}\operatorname{Norm}
\left(\lambda U_{s,c}^{\mathrm{text},W}
+(1-\lambda)U_{s,c}^{\mathrm{visual},W}\right),
\label{eq:channel-importance}
\end{equation}
where $\lambda\in[0,1]$ balances text and visual contributions. The separate
normalization prevents a larger token population or weight scale from
dominating the statistic, and the aggregation lets one reordering serve every
consumer of the site.

Native contiguous groups can place several high-importance channels in the
same local budget, making them competitive during Top-$N$ selection. MCR
instead constructs reordered groups by traversing channels in descending order
of $I_{s,c}$ and assigning channel $c$ to the non-full group with the smallest
accumulated importance:
\begin{equation}
g^{\star}(c)=\arg\min_{g:\,|\mathcal{G}_g|<M}
\sum_{j\in\mathcal{G}_g}I_{s,j}.
\label{eq:balanced-groups}
\end{equation}
Expanding the completed reordered groups yields a static balanced permutation
$\pi_s$. It spreads high-importance channels across local groups and is applied
consistently to the activation and the input columns of its consumer weights.
Equation~\ref{eq:balanced-groups} treats summed importance as group load;
least-loaded assignment limits concentration while preserving $M$ channels.
The layer- and site-specific mapping is prompt-independent and reusable.

For online selection, MCR also derives a shared per-channel weight sensitivity
for the site's consumers:
\begin{equation}
\gamma_{s,c}=\sqrt{\operatorname{Norm}\left(
\sum_{W\in\mathcal{W}_{s}}\operatorname{Norm}
\left(\omega_{s,c}^{W}\right)\right)}.
\label{eq:aggregate-sensitivity}
\end{equation}
The balanced permutation $\pi_s$ and sensitivity
$\boldsymbol{\gamma}_{s}$ are passed to the shared online packing procedure
described below.

\subsubsection{Head-aware Balanced Grouping}

Attention Output has a structured representation
$\mathbf{O}\in\mathbb{R}^{T\times H\times d_h}$. HBG exploits this explicit
$(h,d)$ organization to model importance at head granularity. It constructs
static cross-head groups that draw channels at a shared within-head dimension
from different head-importance strata.

For the output projection $\mathbf{W}_{o}$, the weight sensitivity of channel
$(h,d)$ is
\begin{equation}
\gamma_{h,d}^{o}=\sqrt{\operatorname{Norm}\left(
\left\lVert(\mathbf{W}_{o})_{:,(h,d)}\right\rVert_2^2\right)}.
\label{eq:head-sensitivity}
\end{equation}
We use it to compute a sensitivity-weighted response for each head and
modality:
\begin{equation}
J_h^{m}=\frac{1}{|\mathcal{T}_m|d_h}
\sum_{t\in\mathcal{T}_m}\sum_{d=1}^{d_h}
|O_{t,h,d}|\gamma_{h,d}^{o}.
\label{eq:head-statistics}
\end{equation}
The modality-aware head importance takes the larger normalized response of the
two modalities,
\begin{equation}
I_h^{\mathrm{head}}=\max\left(
\operatorname{Norm}(J_h^{\mathrm{text}}),
\operatorname{Norm}(J_h^{\mathrm{visual}})\right).
\label{eq:head-importance}
\end{equation}

After sorting heads by $I_h^{\mathrm{head}}$, HBG combines heads from different
rank intervals and places their corresponding channels into balanced
four-channel base blocks $\mathcal{B}^{o}_{b}$. Each local $N$:$M$ group
concatenates $q$ adjacent blocks, where $q=M/4$. Thus, 2:4, 4:8, and 8:16
grouping combines one, two, and four blocks, respectively.

The resulting regular cross-head mapping $\pi_o$ covers each head-channel pair
once and disperses channels associated with important heads across local groups,
reducing repeated competition under the fixed Top-$N$ budget. All heads remain
in attention computation, while $\pi_o$ and $\boldsymbol{\gamma}^{o}$ are
passed to the shared online packing procedure.

\begin{table*}[!t]
    \centering
    \small
    \setlength{\tabcolsep}{1mm}
    \renewcommand{\arraystretch}{1.0}
    \begin{tabular}{@{}ccl*{10}{c}@{}}
        \toprule
        Model & $N$:$M$ & \multicolumn{1}{c}{Method} & DocVQA & GQA & MME & MMMU & MMStar & MuirBench & POPE & TextVQA & MathVista & Avg. \\
        \midrule
        \multirow{13}{*}{\rotatebox[origin=c]{90}{LLaVA-OneVision-1.5-8B}} & -- & Dense & 97.06 & 62.16 & 2249.7 & 55.67 & 68.50 & 34.46 & 89.11 & 79.68 & 69.5 & 100.00\% \\
        \cmidrule(l){2-13}
         & \multirow{4}{*}{2:4} & Native Top-$k$ & \underline{90.64} & 56.52 & \underline{1951.4} & 43.22 & 53.86 & \underline{28.50} & 88.11 & \underline{76.16} & 55.5 & \underline{87.15\%} \\
         &  & Wanda & 90.52 & \underline{56.57} & 1928.4 & \underline{43.67} & \underline{54.28} & \underline{28.50} & \underline{88.30} & 76.06 & 54.8 & 87.08\% \\
         &  & Amber Pruner & 90.40 & 56.35 & 1916.4 & 42.44 & 53.79 & 27.27 & 88.04 & 75.61 & \underline{56.3} & 86.40\% \\
         &  & \textbf{MAB-Sparse} & \textbf{92.37} & \textbf{57.89} & \textbf{2071.9} & \textbf{46.78} & \textbf{57.28} & \textbf{29.73} & \textbf{88.77} & \textbf{77.47} & \textbf{59.0} & \textbf{90.67\%} \\
        \cmidrule(l){2-13}
         & \multirow{4}{*}{4:8} & Native Top-$k$ & 92.85 & 58.90 & \underline{2048.3} & 45.78 & 58.18 & 29.92 & 88.37 & 77.41 & \textbf{63.2} & 91.41\% \\
         &  & Wanda & 93.13 & \underline{59.11} & 2036.0 & 47.11 & 57.69 & \underline{30.81} & \underline{88.77} & \underline{77.94} & 60.5 & 91.59\% \\
         &  & Amber Pruner & \underline{93.29} & 58.45 & 2044.0 & \underline{48.56} & \underline{59.52} & 29.15 & 88.61 & 77.78 & 61.3 & \underline{91.66\%} \\
         &  & \textbf{MAB-Sparse} & \textbf{93.97} & \textbf{59.63} & \textbf{2137.3} & \textbf{50.67} & \textbf{61.92} & \textbf{31.50} & \textbf{89.02} & \textbf{78.53} & \underline{63.1} & \textbf{94.42\%} \\
        \cmidrule(l){2-13}
         & \multirow{4}{*}{8:16} & Native Top-$k$ & 94.09 & 59.71 & 2081.1 & 50.00 & \underline{60.84} & 31.15 & 88.62 & \underline{78.23} & 62.9 & 93.63\% \\
         &  & Wanda & 93.66 & \underline{60.05} & 2046.6 & \underline{50.22} & 60.21 & 30.62 & 88.57 & 78.14 & 62.8 & 93.20\% \\
         &  & Amber Pruner & \underline{94.11} & 59.92 & \underline{2083.8} & 49.56 & 60.57 & \underline{31.31} & \underline{88.73} & 78.10 & \textbf{64.7} & \underline{93.89\%} \\
         &  & \textbf{MAB-Sparse} & \textbf{94.78} & \textbf{60.45} & \textbf{2164.6} & \textbf{50.89} & \textbf{62.70} & \textbf{32.23} & \textbf{89.00} & \textbf{78.66} & \underline{64.2} & \textbf{95.40\%} \\
        \midrule
        \multirow{13}{*}{\rotatebox[origin=c]{90}{Qwen3-VL-8B}} & -- & Dense & 95.50 & 61.70 & 2364.5 & 51.56 & 63.18 & 50.42 & 88.79 & 81.74 & 64.5 & 100.00\% \\
        \cmidrule(l){2-13}
         & \multirow{4}{*}{2:4} & Native Top-$k$ & 90.90 & 54.99 & 1976.7 & 43.56 & 48.95 & \textbf{43.69} & 87.61 & \underline{76.82} & 47.5 & 86.98\% \\
         &  & Wanda & \underline{91.74} & \underline{55.30} & 2011.8 & 40.56 & 47.36 & 41.77 & \underline{88.17} & 76.35 & \underline{47.9} & 86.02\% \\
         &  & Amber Pruner & 91.23 & 55.24 & \underline{2030.1} & \underline{44.22} & \underline{49.55} & 42.50 & 87.51 & 76.57 & 47.7 & \underline{87.29\%} \\
         &  & \textbf{MAB-Sparse} & \textbf{92.79} & \textbf{56.85} & \textbf{2134.8} & \textbf{46.22} & \textbf{53.35} & \underline{43.04} & \textbf{88.24} & \textbf{78.28} & \textbf{52.3} & \textbf{90.58\%} \\
        \cmidrule(l){2-13}
         & \multirow{4}{*}{4:8} & Native Top-$k$ & \underline{93.51} & 57.73 & 2155.9 & 45.33 & 51.55 & \textbf{45.54} & 88.18 & \underline{78.79} & 51.0 & 90.81\% \\
         &  & Wanda & 93.42 & 57.60 & \underline{2210.5} & 44.67 & \underline{53.31} & 44.46 & \underline{88.24} & 78.61 & 49.7 & 90.72\% \\
         &  & Amber Pruner & 93.39 & \underline{58.01} & 2144.7 & \underline{45.78} & 52.44 & \underline{45.42} & 88.08 & 78.13 & \underline{51.5} & \underline{91.00\%} \\
         &  & \textbf{MAB-Sparse} & \textbf{94.07} & \textbf{58.42} & \textbf{2241.8} & \textbf{48.44} & \textbf{55.90} & 45.27 & \textbf{88.49} & \textbf{79.49} & \textbf{55.3} & \textbf{93.65\%} \\
        \cmidrule(l){2-13}
         & \multirow{4}{*}{8:16} & Native Top-$k$ & 93.66 & \underline{59.07} & 2234.0 & \underline{47.33} & 54.72 & 43.15 & 88.07 & \underline{78.85} & 51.5 & 91.98\% \\
         &  & Wanda & \underline{93.82} & 58.61 & \underline{2251.1} & 46.22 & 55.23 & \underline{44.69} & \underline{88.16} & 78.36 & \underline{54.3} & 92.61\% \\
         &  & Amber Pruner & 93.72 & 58.86 & 2249.9 & 47.22 & \underline{55.44} & 43.58 & 88.12 & 78.72 & 54.2 & \underline{92.67\%} \\
         &  & \textbf{MAB-Sparse} & \textbf{94.41} & \textbf{59.16} & \textbf{2252.6} & \textbf{48.78} & \textbf{56.61} & \textbf{46.69} & \textbf{88.86} & \textbf{79.70} & \textbf{56.8} & \textbf{94.72\%} \\
        \bottomrule
    \end{tabular}
    \caption{Main results for LLaVA-OneVision-1.5-8B-Instruct and Qwen3-VL-8B-Instruct on nine multimodal benchmarks. Avg. is the average retention relative to Dense; bold and underlined values denote the best and second-best sparse results, respectively.}
    \label{tab:main-results-8b}
\end{table*}

\subsection{CUDA Packing Kernel}

At inference, our CUDA kernel fuses the \emph{Map--Online Top-$N$--Pack} path
in Figure~\ref{fig:mab-sparse-overview}. \emph{Map} turns offline MCR
permutations and HBG mappings into activation read addresses without
materializing reordered activations. For mapped $x_{t,c}$, \emph{Online
Top-$N$} computes $S_{t,c}=|x_{t,c}|\gamma_c$ and retains the $N$ largest scores
per token and group; $\gamma_c=\gamma_{s,c}$ for MCR and
$\gamma_c=\gamma^o_{h,d}$, $c=(h,d)$, for HBG. \emph{Pack} writes selected
values and sparse metadata directly in the sparse-GEMM layout without
materializing scores or masks. Consumer weight columns are reordered once
offline with the same mapping, eliminating runtime inverse permutations.

The packed Attention Input is reused by Q/K/V, and the packed FFN Input by
Gate/Up; FFN Intermediate packing is fused with the SwiGLU output. For
Attention Output, encoding the HBG mapping in read addresses preserves the
head-channel structure through regular cross-head access. Further kernel design
details are provided in the Appendix.

\section{Experiments}
\label{Experiments}

\subsection{Experimental Setup}

\noindent\textbf{Models and benchmarks.}
We evaluate MAB-Sparse on four MLLMs spanning different architectures and
scales: LLaVA-OneVision-1.5-8B-Instruct~\cite{an2025llava},
Qwen3-VL-8B-Instruct,
Qwen3-VL-32B-Instruct, and Qwen3-VL-30B-A3B-Instruct~\cite{bai2025qwen3}.
We consider nine benchmarks: DocVQA~\cite{mathew2021docvqa}, GQA~\cite{hudson2019gqa}, MME~\cite{fu2026mme},
MMMU~\cite{yue2024mmmu}, MMStar~\cite{chen2024we}, MuirBench~\cite{wang2025muirbench}, POPE~\cite{li2023evaluating}, TextVQA~\cite{singh2019towards}, and MathVista~\cite{lu2024mathvista}.
All task evaluations are conducted with LMMS-Eval~\cite{zhang2025lmms}.

\noindent\textbf{Baselines and sparsity settings.}
We compare against dense inference and three sparse baselines: Native
Top-$k$, an activation-sparsity variant of Wanda~\cite{sun2024simple}, and
Amber Pruner~\cite{an2025amber}. Since the original Wanda targets weight
pruning, we adapt its weight-aware importance metric to select activations
within each local N:M group.
All sparse methods use 2:4, 4:8, and 8:16 sparsity.

\noindent\textbf{Implementation details.}
Following prior calibration-based MLLM compression studies~\cite{wang2024qvlm,li2025mbq}, we use 2,048 multimodal samples from ShareGPT4V~\cite{chen2024sharegpt4v}, whose high-quality image-text pairs provide representative activation statistics for both modalities.
Activation
sparsity is applied only during decoder prefill, while autoregressive decoding
remains dense. We use NVIDIA CUTLASS \texttt{SparseGemm} as the backend for
BF16 2:4 structured sparse matrix multiplication. Experiments are
conducted on a single NVIDIA H200 GPU.

\subsection{Main Results}

\noindent\textbf{8B models.}
Table~\ref{tab:main-results-8b} compares MAB-Sparse with existing methods on
both 8B models. Across the two architectures and three sparsity patterns,
MAB-Sparse improves average retention over the strongest baseline by $2.63$
percentage points. Its advantage is largest under the restrictive 2:4 budget,
reaching $3.52$ and $3.30$ points on LLaVA-OneVision and Qwen3-VL,
respectively. The gains are particularly pronounced on perception and
reasoning benchmarks: relative to the strongest baseline, MAB-Sparse improves
MME by $120.5$/$104.7$ points, MMStar by $3.00$/$3.80$ points, and MathVista by
$2.7$/$4.4$ points on the two models under 2:4 sparsity.

\noindent\textbf{32B model.}
Table~\ref{tab:main-results-32b} summarizes average retention for Qwen3-VL-32B
over nine benchmarks; detailed results are provided in the Appendix. MAB-Sparse improves
average retention over the strongest baseline by $2.55$ percentage points and
retains $95.02\%$--$97.04\%$ of dense performance, showing stronger sparsity
tolerance than the 8B models. Under 2:4 sparsity, its margin reaches $3.95$
points. Moreover, its gains span diverse tasks: MAB-Sparse improves MMMU,
MMStar, MuirBench, and MathVista by $3.66$, $3.66$, $3.58$, and $3.30$ points,
respectively, demonstrating consistent effectiveness across multimodal
capabilities at larger scale.

\noindent\textbf{MoE model.}
Table~\ref{tab:main-results-moe} reports average retention on Qwen3-VL-30B-A3B
over nine benchmarks; detailed results are provided in the Appendix. MAB-Sparse retains
$92.57\%$, $95.19\%$, and $96.19\%$ of dense performance under 2:4, 4:8, and
8:16 sparsity, exceeding the strongest baseline by $2.40$, $1.61$, and $1.27$
points, respectively. These consistent gains show that MAB-Sparse also applies
to expert-routed MLLMs rather than being specific to dense architectures.

\begin{table}[t]
    \centering
    \small
    \renewcommand{\arraystretch}{1.0}
    \begin{tabular*}{\columnwidth}{@{\extracolsep{\fill}}lccc@{}}
        \toprule
        Method & 2:4 & 4:8 & 8:16 \\
        \midrule
        Native Top-$k$ & 91.04\% & 93.88\% & \underline{95.20\%} \\
        Wanda & 91.02\% & \underline{94.51\%} & 94.67\% \\
        Amber Pruner & \underline{91.07\%} & 93.88\% & 95.06\% \\
        \textbf{MAB-Sparse} & \textbf{95.02\%} & \textbf{96.36\%} & \textbf{97.04\%} \\
        \bottomrule
    \end{tabular*}
    \caption{Average performance retention (\%) for Qwen3-VL-32B-Instruct over nine multimodal benchmarks.}
    \label{tab:main-results-32b}

    \medskip

    \begin{tabular*}{\columnwidth}{@{\extracolsep{\fill}}lccc@{}}
        \toprule
        Method & 2:4 & 4:8 & 8:16 \\
        \midrule
        Native Top-$k$ & 89.32\% & 93.32\% & \underline{94.92\%} \\
        Wanda & \underline{90.17\%} & 93.19\% & 94.66\% \\
        Amber Pruner & 90.02\% & \underline{93.58\%} & 94.48\% \\
        \textbf{MAB-Sparse} & \textbf{92.57\%} & \textbf{95.19\%} & \textbf{96.19\%} \\
        \bottomrule
    \end{tabular*}
    \caption{Average performance retention (\%) for Qwen3-VL-30B-A3B-Instruct over nine multimodal benchmarks.}
    \label{tab:main-results-moe}
\end{table}

\begin{table}[t]
    \centering
    \small
    \renewcommand{\arraystretch}{0.95}
    \begin{tabular*}{\columnwidth}{@{\extracolsep{\fill}}ccccc@{}}
        \toprule
        \multirow{2}{*}{Batch} & \multicolumn{2}{c}{GQA} & \multicolumn{2}{c}{POPE} \\
        \cmidrule(lr){2-3}\cmidrule(l){4-5}
         & Decoder-prefill & TTFT & Decoder-prefill & TTFT \\
        \midrule
        1  & $\times 1.05$ & $\times 1.00$ & $\times 1.04$ & $\times 1.01$ \\
        2  & $\times 1.28$ & $\times 1.10$ & $\times 1.36$ & $\times 1.26$ \\
        4  & $\times 1.46$ & $\times 1.24$ & $\times 1.47$ & $\times 1.22$ \\
        8  & $\times 1.58$ & $\times 1.36$ & $\times 1.59$ & $\times 1.37$ \\
        16 & $\times 1.61$ & $\times 1.39$ & $\times 1.62$ & $\times 1.38$ \\
        \bottomrule
    \end{tabular*}
    \caption{Inference speedup on Qwen3-VL-8B-Instruct using our 2:4 packing kernel and CUTLASS sparse GEMM. TTFT denotes time to first token.}
    \label{tab:inference-speedup}
\end{table}

\subsection{Inference Speedup}

We benchmark 2:4 acceleration for Qwen3-VL-8B-Instruct in BF16 on one NVIDIA
RTX 4090. Decoder-prefill covers decoder computation and KV-cache construction,
whereas TTFT additionally includes visual encoding and multimodal input
construction. With CUTLASS sparse GEMM and our fused packing kernel, batch
size 16 achieves
$1.61\times$/$1.62\times$ decoder-prefill speedups and
$1.39\times$/$1.38\times$ TTFT speedups on GQA/POPE, respectively
(Table~\ref{tab:inference-speedup}). Larger batches improve sparse-GEMM
utilization and amortize packing overhead; GPU memory limits the batch to 16.
Batch-1 long-sequence speedups are provided in the Appendix.

\begin{figure}[t]
    \centering
    \includegraphics[width=0.9\columnwidth]{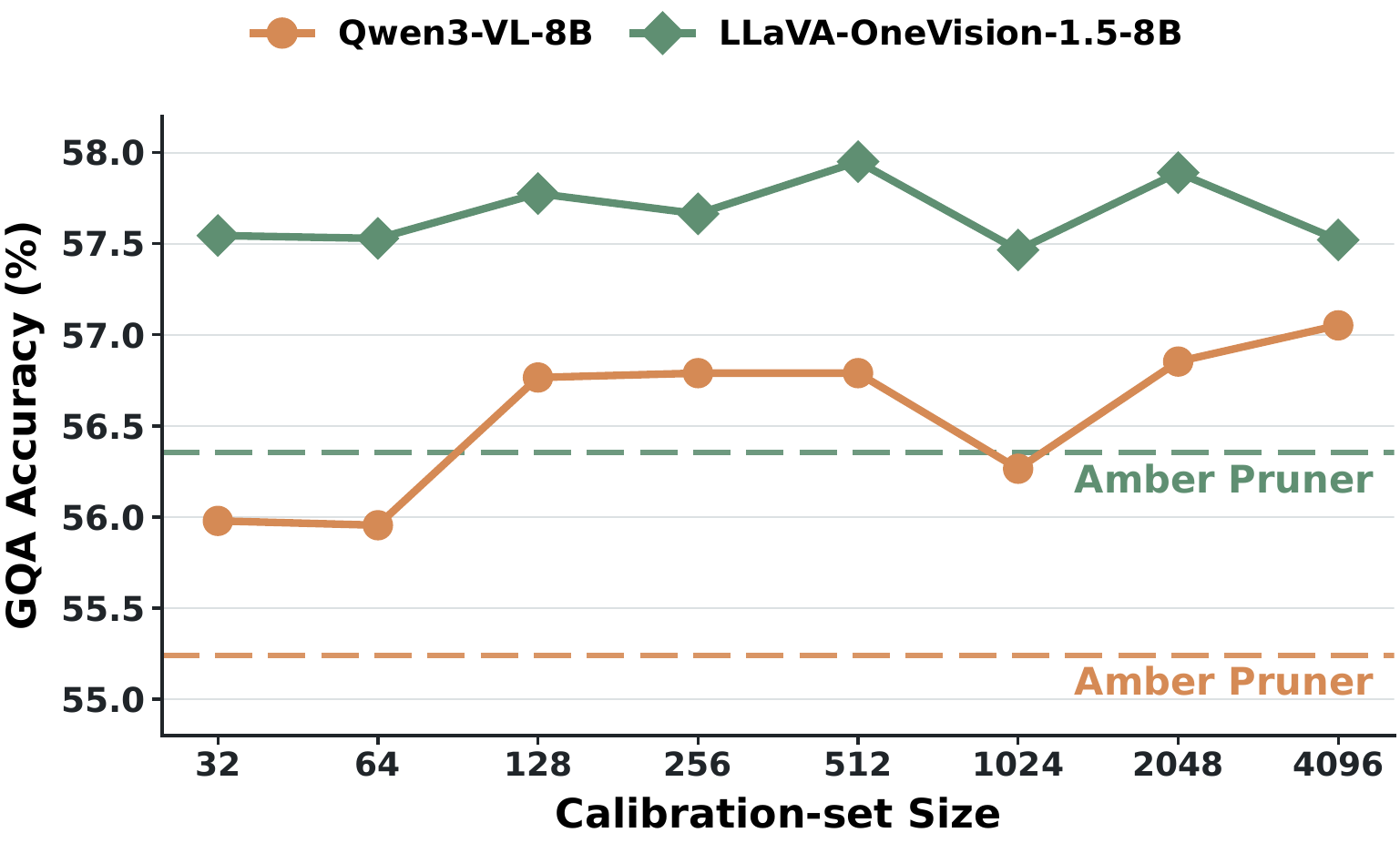}
    \caption{Effect of calibration-set size on GQA accuracy under 2:4 activation sparsity.}
    \label{fig:calibration-size}
\end{figure}

\begin{figure}[t]
    \centering
    \includegraphics[width=\columnwidth]{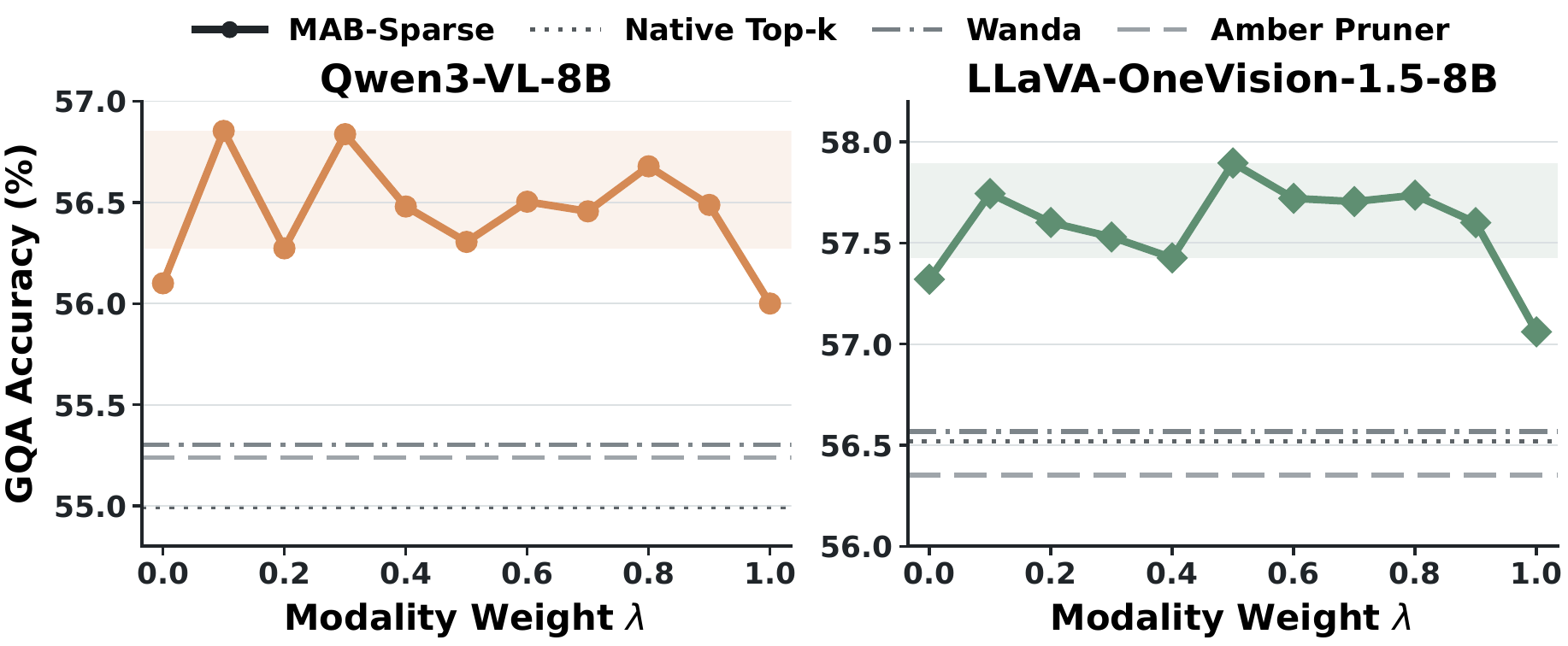}
    \caption{Effect of modality weight on GQA accuracy under 2:4 activation sparsity.}
    \label{fig:modality-weight}
\end{figure}

\subsection{Calibration Robustness}

\noindent\textbf{Calibration set size.}
We vary calibration size from 32 to 4,096 on GQA under 2:4 sparsity for
Qwen3-VL-8B-Instruct and LLaVA-OneVision-1.5-8B-Instruct, with fixed modality
weights. Figure~\ref{fig:calibration-size} shows stable accuracy across the
sweep and consistent gains over Amber Pruner, indicating that modality-aware
importance can be reliably estimated with limited calibration data. With 2,048
samples, they reach $56.85\%$ and $57.89\%$, only $0.20$ and $0.06$ points below
their optima. We therefore use 2,048 samples throughout to balance accuracy
and offline calibration cost.

\noindent\textbf{Calibration data domain.}
We compare the default out-of-domain ShareGPT4V calibration data with the
corresponding training sets of DocVQA, GQA, and TextVQA on
Qwen3-VL-8B-Instruct under 2:4, 4:8, and 8:16 sparsity, testing whether
balanced grouping depends on task-matched calibration. Across the evaluated
settings in Table~\ref{tab:calibration-domain}, the two sources
differ by only $0.32$ points on average and at most $0.70$ points. This small
gap indicates that modality-aware importance estimated from a generic
multimodal corpus transfers across tasks without task-specific calibration.

\subsection{Ablation Study}

\noindent\textbf{Modality weight.}
We sweep $\lambda$ from 0.0 to 1.0 on GQA under 2:4 sparsity for Qwen3-VL-8B
and LLaVA-OneVision-1.5-8B with 2,048 calibration samples.
Figure~\ref{fig:modality-weight} provides two complementary signs of
hyperparameter robustness. First, MAB-Sparse outperforms all three sparse
baselines throughout the sweep. Second, its accuracy remains within
$56.25\%$--$56.85\%$ and $57.06\%$--$57.89\%$ on the two models, corresponding
to variations of only $0.60$ and $0.83$ points, respectively. Moreover, the
single-modality endpoints, $\lambda\in\{0,1\}$, underperform the best
mixed-modality settings, confirming the benefit of jointly incorporating text
and visual statistics in MCR. These small fluctuations demonstrate robustness
to the modality weight without careful tuning of $\lambda$.

\begin{table}[t]
    \centering
    {    \small
    \renewcommand{\arraystretch}{0.95}
    \begin{tabular*}{\columnwidth}{@{\extracolsep{\fill}}l*{6}{c}@{}}
        \toprule
        \multirow{2}{*}{Task}
            & \multicolumn{2}{c}{2:4}
            & \multicolumn{2}{c}{4:8}
            & \multicolumn{2}{c}{8:16} \\
        \cmidrule(lr){2-3}\cmidrule(lr){4-5}\cmidrule(l){6-7}
            & OOD & ID & OOD & ID & OOD & ID \\
        \midrule
        DocVQA & 92.79 & 93.38 & 94.07 & 94.17 & 94.41 & 94.36 \\
        GQA     & 56.85 & 57.55 & 58.42 & 58.88 & 59.16 & 59.48 \\
        TextVQA & 78.28 & 78.69 & 79.49 & 79.48 & 79.70 & 79.91 \\
        \bottomrule
    \end{tabular*}
    \caption{Effect of calibration-data domain on Qwen3-VL-8B-Instruct. OOD uses ShareGPT4V, while ID uses the corresponding benchmark training set.}
    \label{tab:calibration-domain}
\par}
    \medskip
    {    \small
    \renewcommand{\arraystretch}{0.95}
    \begin{tabular*}{\columnwidth}{@{\extracolsep{\fill}}lcccc@{}}
        \toprule
        Dataset & w/o both & w/ MCR & w/ HBG & MAB-Sparse \\
        \midrule
        GQA  & 54.99 & 55.98 & 56.56 & \textbf{56.85} \\
        POPE & 87.61 & 88.09 & 88.02 & \textbf{88.24} \\
        TextVQA & 76.82 & 77.76 & 77.74 & \textbf{78.28} \\
        MMStar & 48.95 & 49.65 & 50.26 & \textbf{53.35} \\
        \bottomrule
    \end{tabular*}
    \caption{Ablation of MCR and HBG on Qwen3-VL-8B under 2:4 sparsity. w/o denotes Native Top-$k$ without either module.}
    \label{tab:module-ablation}
\par}
    \medskip
    {    \small
    \renewcommand{\arraystretch}{0.95}
    \begin{tabular*}{\columnwidth}{@{\extracolsep{\fill}}lcccc@{}}
        \toprule
        Scoring & GQA & POPE & TextVQA & MMStar \\
        \midrule
        Act. & 56.50 & 87.74 & 78.12 & 49.94 \\
        Wgt. & \textbf{56.85} & \textbf{88.24} & \textbf{78.28} & \textbf{53.35} \\
        \bottomrule
    \end{tabular*}
    \caption{Weight-sensitivity ablation on Qwen3-VL-8B under 2:4 sparsity. Act. and Wgt. denote activation-only and weight-aware scoring, respectively.}
    \label{tab:weight-sensitivity}
\par}
\end{table}

\begin{table}[t]
    \centering
    {    \small
    \renewcommand{\arraystretch}{0.95}
    \begin{tabular*}{\columnwidth}{@{\extracolsep{\fill}}lcccc@{}}
        \toprule
        Task & Pooled & Text-only & Visual-only & MAB-Sparse \\
        \midrule
        GQA     & 56.30 & 56.38 & 56.50 & \textbf{56.85} \\
        POPE    & 87.86 & 88.03 & 87.10 & \textbf{88.24} \\
        TextVQA & 78.06 & 77.49 & 77.69 & \textbf{78.28} \\
        MMStar  & 48.99 & 52.85 & 50.28 & \textbf{53.35} \\
        \bottomrule
    \end{tabular*}
    \caption{Ablation of modality-aware importance on Qwen3-VL-8B under 2:4 sparsity. Pooled estimates importance from combined text and visual tokens.}
    \label{tab:modality-awareness}
\par}
    \medskip
    {    \small
    \renewcommand{\arraystretch}{0.95}
    \begin{tabular*}{\columnwidth}{@{\extracolsep{\fill}}lccc@{}}
        \toprule
        Task & Native Top-$k$ & Random & MAB-Sparse \\
        \midrule
        GQA     & 54.99 & $55.20 \pm 0.28$ & \textbf{56.85} \\
        POPE    & 87.61 & $87.81 \pm 0.35$ & \textbf{88.24} \\
        TextVQA & 76.82 & $77.03 \pm 0.14$ & \textbf{78.28} \\
        MMStar  & 48.95 & $48.63 \pm 1.95$ & \textbf{53.35} \\
        \bottomrule
    \end{tabular*}
    \caption{Comparison of native, random, and importance-guided reordering on Qwen3-VL-8B under 2:4 sparsity. Random reports mean $\pm$ std over three seeds.}
    \label{tab:random-reordering}
\par}
\end{table}

\noindent\textbf{Module ablation.}
We ablate MCR and HBG on Qwen3-VL-8B under 2:4 sparsity across GQA, POPE,
TextVQA, and MMStar. As shown in Table~\ref{tab:module-ablation}, enabling MCR
or HBG alone improves over w/o on every task, with average gains of $0.78$ and
$1.05$ points, respectively. Combining both yields the best result on all four
tasks and improves the average by $2.09$ points, including a $4.40$-point gain
on MMStar. These results validate MCR and head-aware cross-head balancing as
effective and complementary.

\noindent\textbf{Weight sensitivity.}
We replace weight-aware scoring with activation-only scoring in both offline
importance estimation and online Top-$N$ selection. Table~\ref{tab:weight-sensitivity}
reports Qwen3-VL-8B results under 2:4 sparsity. Weight-aware scoring improves
all four tasks by $1.11$ points on average, including a $3.41$-point gain on
MMStar, showing that activation magnitude alone cannot fully capture the
downstream impact of each channel.

\noindent\textbf{Modality-aware importance.}
We assess whether MCR and HBG require modality-specific importance estimates.
We replace their separate text and visual statistics with a shared estimate
from pooled tokens, or compute importance using only text or visual calibration
tokens. As shown in Table~\ref{tab:modality-awareness}, MAB-Sparse improves over
Pooled by $1.38$ points on average and $4.36$ points on MMStar. It also exceeds
Text-only and Visual-only by $0.49$ and $1.29$ points on average, demonstrating
that preserving distinct statistics for both modalities provides a more
reliable importance signal.

\noindent\textbf{Random reordering.}
We compare Native Top-$k$, random reordering, and MAB-Sparse on Qwen3-VL-8B
under 2:4 sparsity. As shown in Table~\ref{tab:random-reordering}, Random
improves GQA, POPE, and TextVQA by $0.20$--$0.21$ points, indicating that
channel dispersion can partially alleviate local competition. However, it
degrades MMStar and has high variance there, while MAB-Sparse outperforms
Random by $2.01$ points on average. Random permutations may still cluster
important channels; importance-guided balancing systematically separates
them, yielding stronger and more stable gains.

\FloatBarrier

\section{Conclusion}
\label{Conclusion}

In this work, we identify modality-dependent importance and local competition
as key challenges for N:M activation sparsity in MLLM prefill. We propose
MAB-Sparse, a modality-aware balanced N:M activation sparsity framework that
addresses them through balanced channel and cross-head grouping, with a fused
CUDA kernel enabling sparse-GEMM execution. Experiments on four MLLMs and nine
benchmarks show improved performance retention across multiple sparsity
patterns and up to $1.62\times$ decoder-prefill speedup, demonstrating the
effectiveness of modality-aware balanced grouping for efficient multimodal
inference.

However, several limitations remain. MAB-Sparse currently accelerates only decoder
linear layers, leaving attention and visual encoding outside its optimization
scope. Moreover, our kernel evaluation focuses on 2:4 sparsity on a single GPU,
and the method requires a one-time offline multimodal calibration step. Future
work will extend the framework to complementary attention and visual-token
optimizations, develop efficient kernels for broader sparsity patterns and
hardware platforms, and investigate calibration-free importance estimation for
additional multimodal architectures, modalities, and deployment scenarios.

\bibliography{main}

\clearpage
\appendix
\setcounter{secnumdepth}{2}
\twocolumn[{%
  \begin{center}
    \vspace*{0.5em}
    {\LARGE\bf Appendix\par}
    \vspace{1.5em}
  \end{center}
}]

\noindent\textbf{Appendix Organization.}
\par
\noindent\textbf{A. Additional Observations}\par
{\leftskip=1em\noindent A.1 Layer-wise Text--Visual Activation Differences\par}
{\leftskip=1em\noindent A.2 Layer-wise Important-Channel Retention\par}
\noindent\textbf{B. Additional Method Details}\par
{\leftskip=1em\noindent B.1 Detailed MCR and HBG Construction\par}
{\leftskip=1em\noindent B.2 CUDA Packing Kernel Design\par}
{\leftskip=1em\noindent B.3 Effectiveness Analysis\par}
\noindent\textbf{C. Additional Experiments}\par
{\leftskip=1em\noindent C.1 Detailed Results on Large Models\par}
{\leftskip=1em\noindent C.2 Detailed Experimental Settings\par}
{\leftskip=1em\noindent C.3 Additional Speedup Results\par}
{\leftskip=1em\noindent C.4 Additional Ablation Results\par}
\noindent\textbf{D. Models and Datasets}\par
{\leftskip=1em\noindent D.1 Models\par}
{\leftskip=1em\noindent D.2 Datasets\par}

\section{Additional Observations}
\label{app:additional-observations}

\begin{figure*}[p]
    \centering
    \begingroup
    \setlength{\tabcolsep}{2pt}
    \begin{tabular}{cc}
        \includegraphics[width=0.367\textwidth]{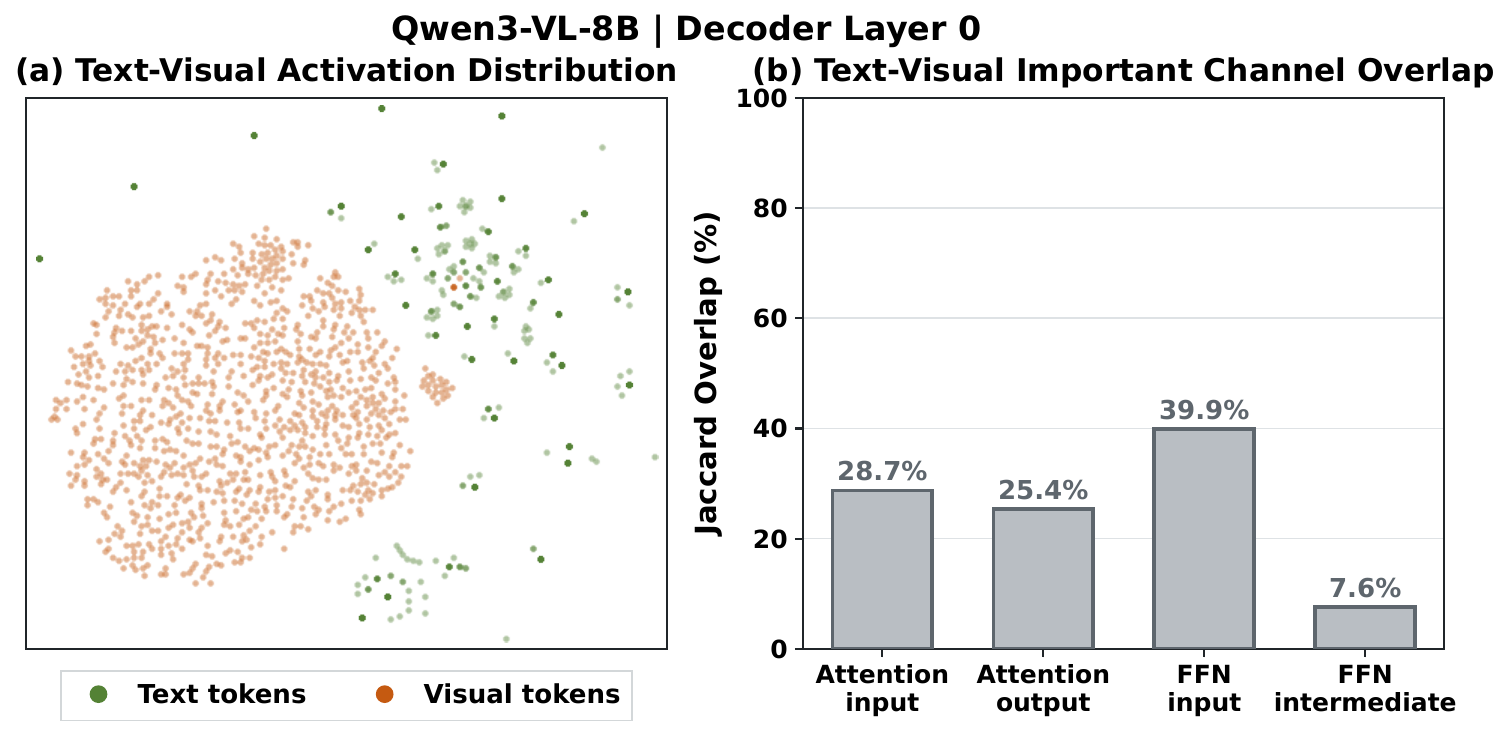} &
        \includegraphics[width=0.367\textwidth]{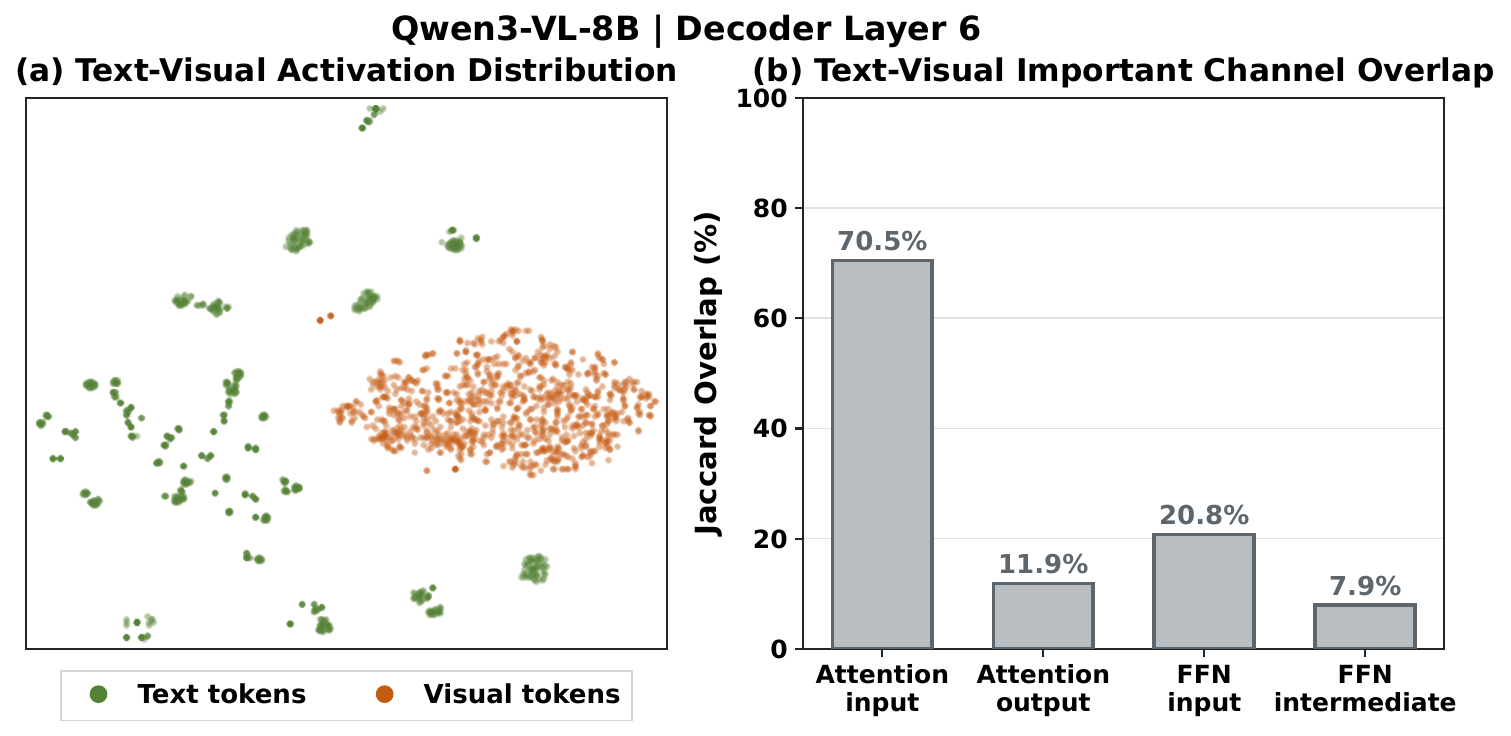} \\
        \includegraphics[width=0.367\textwidth]{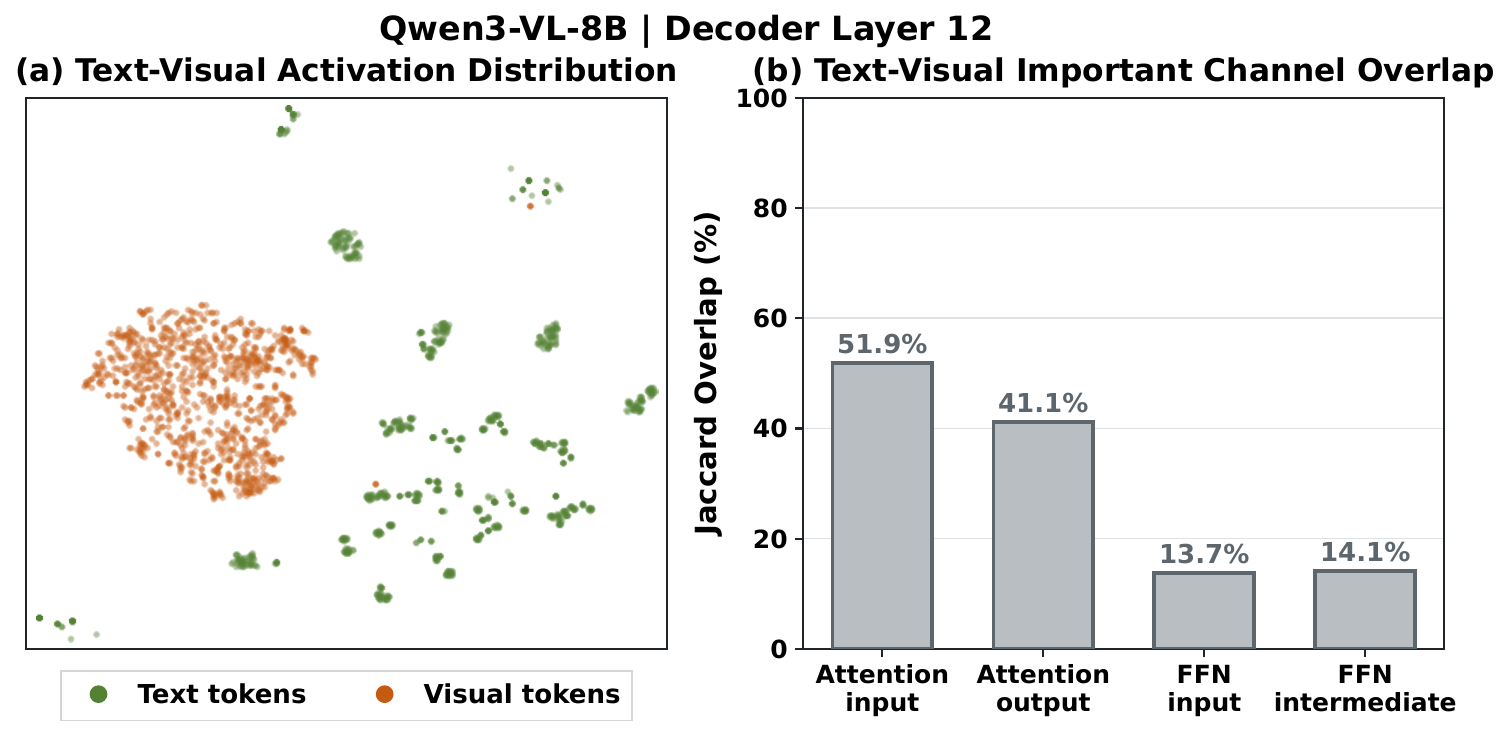} &
        \includegraphics[width=0.367\textwidth]{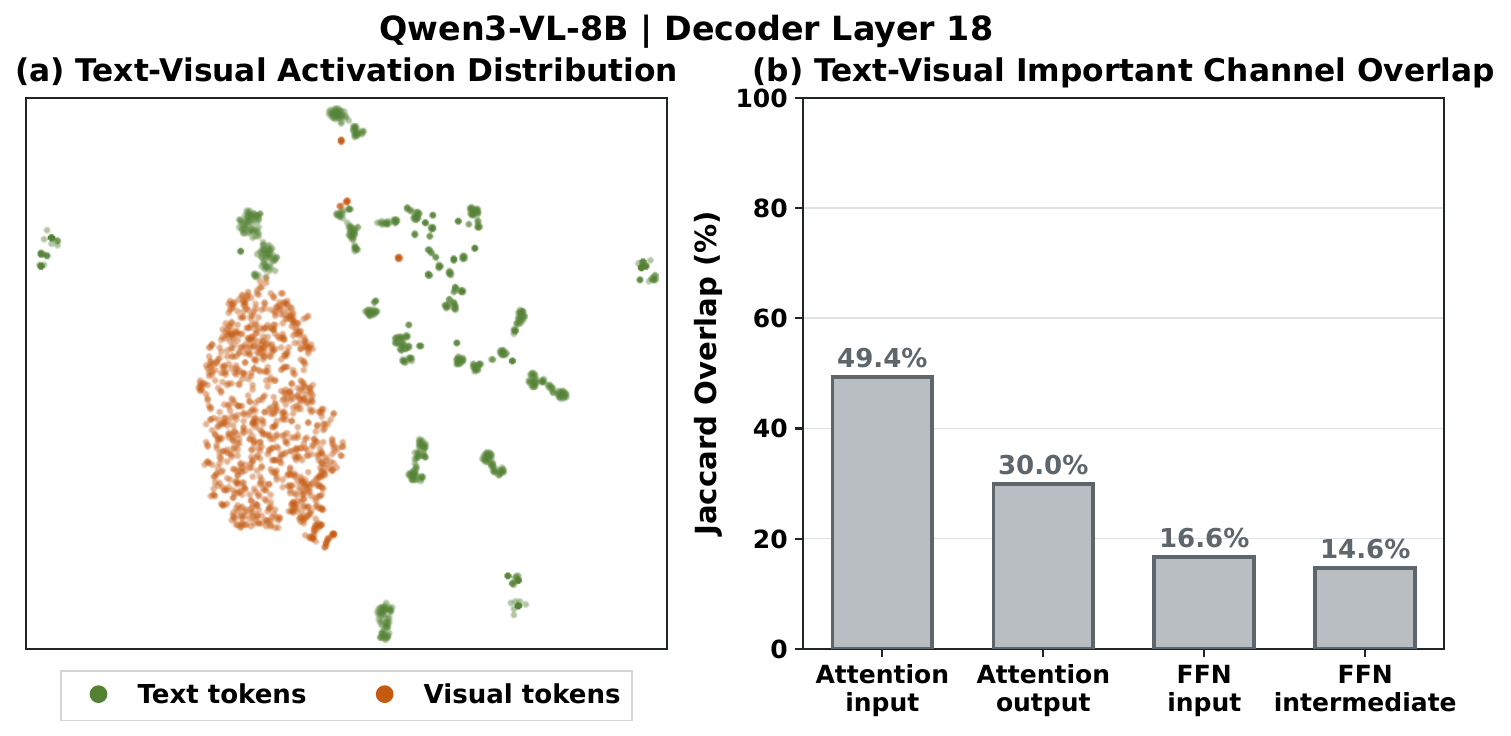} \\
        \includegraphics[width=0.367\textwidth]{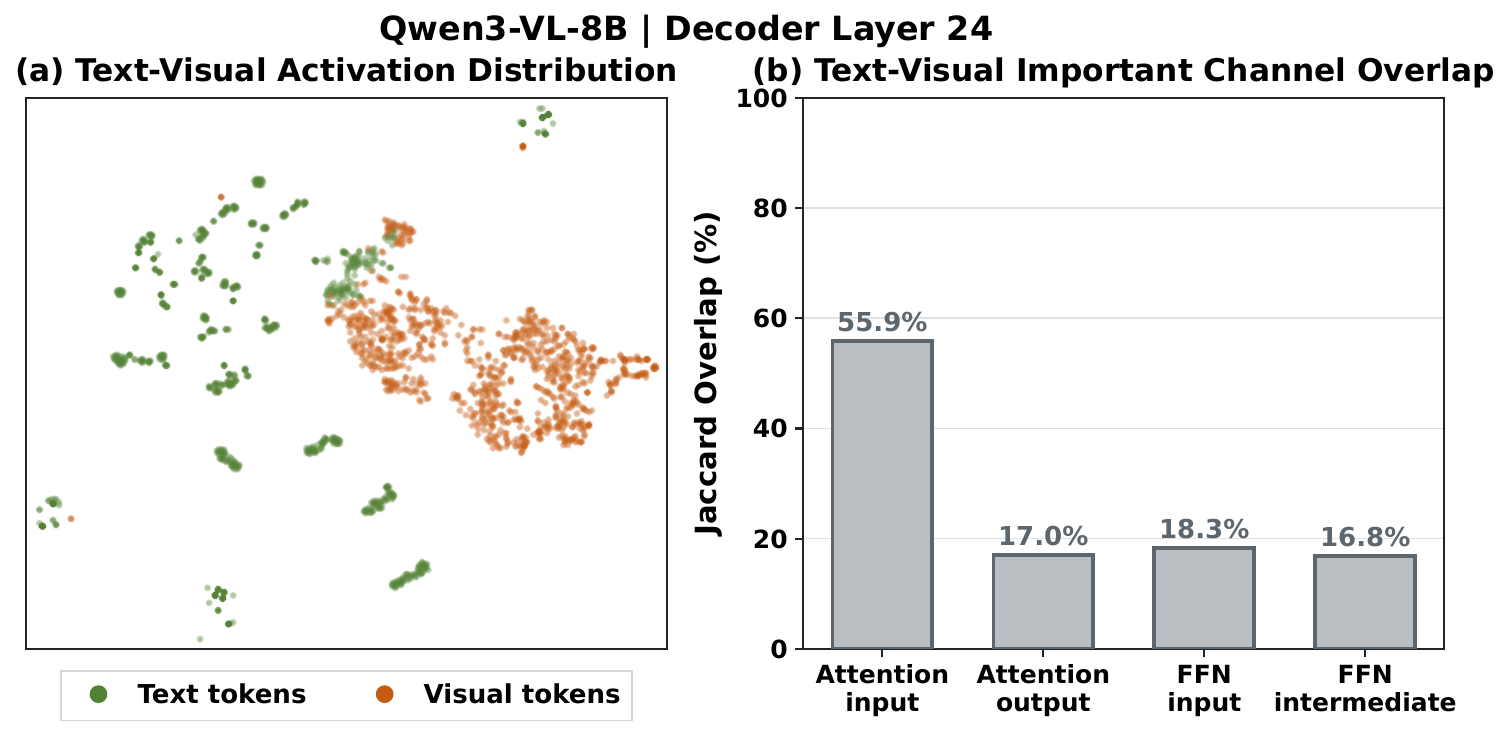} &
        \includegraphics[width=0.367\textwidth]{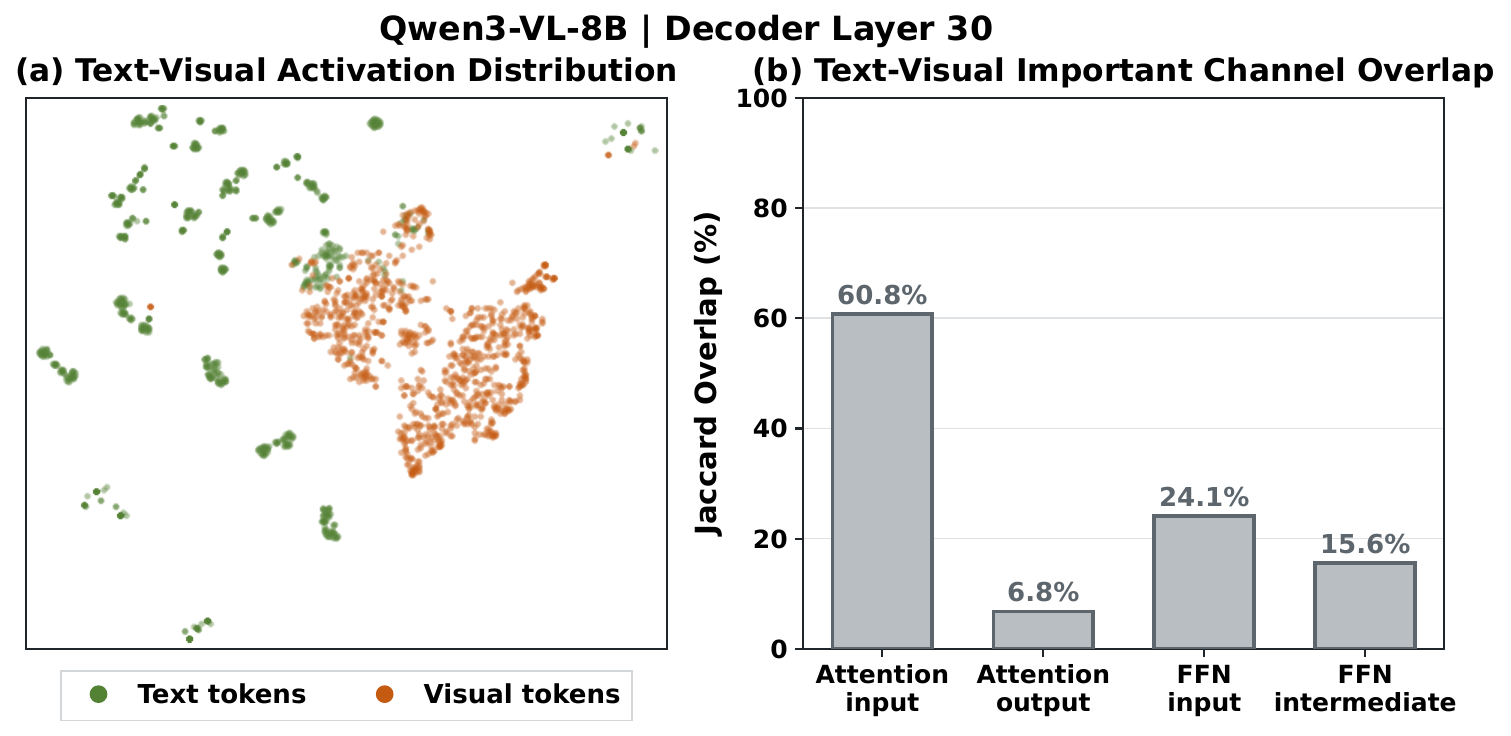}
    \end{tabular}
    \endgroup
    \caption{Layer-wise text--visual activation differences on Qwen3-VL-8B-Instruct using ShareGPT4V. Results are sampled every six decoder layers. In each panel, (a) visualizes Attention Input activations, and (b) reports the top-10\% important-channel Jaccard overlap at four activation sites.}
    \label{fig:layerwise-qwen}

    \begingroup
    \setlength{\tabcolsep}{2pt}
    \begin{tabular}{cc}
        \includegraphics[width=0.367\textwidth]{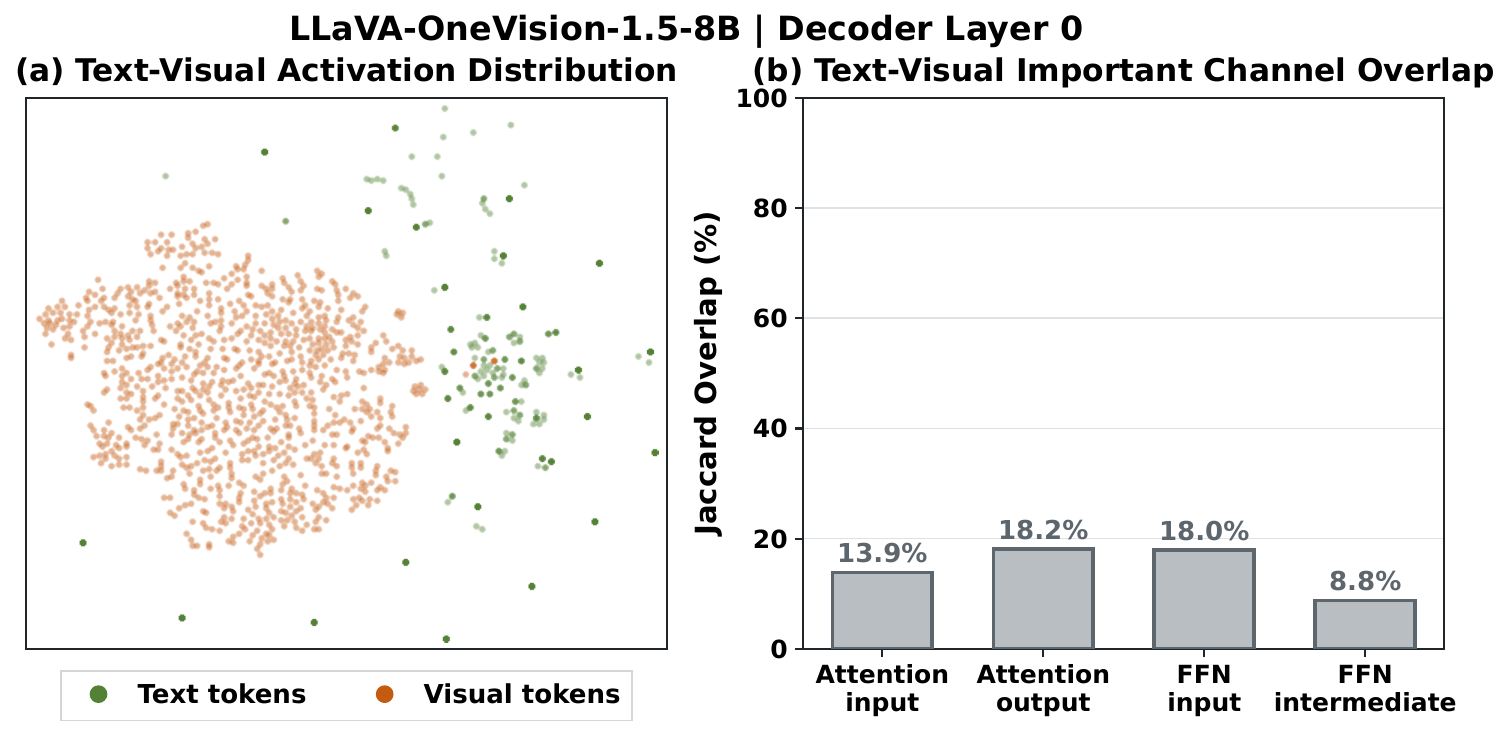} &
        \includegraphics[width=0.367\textwidth]{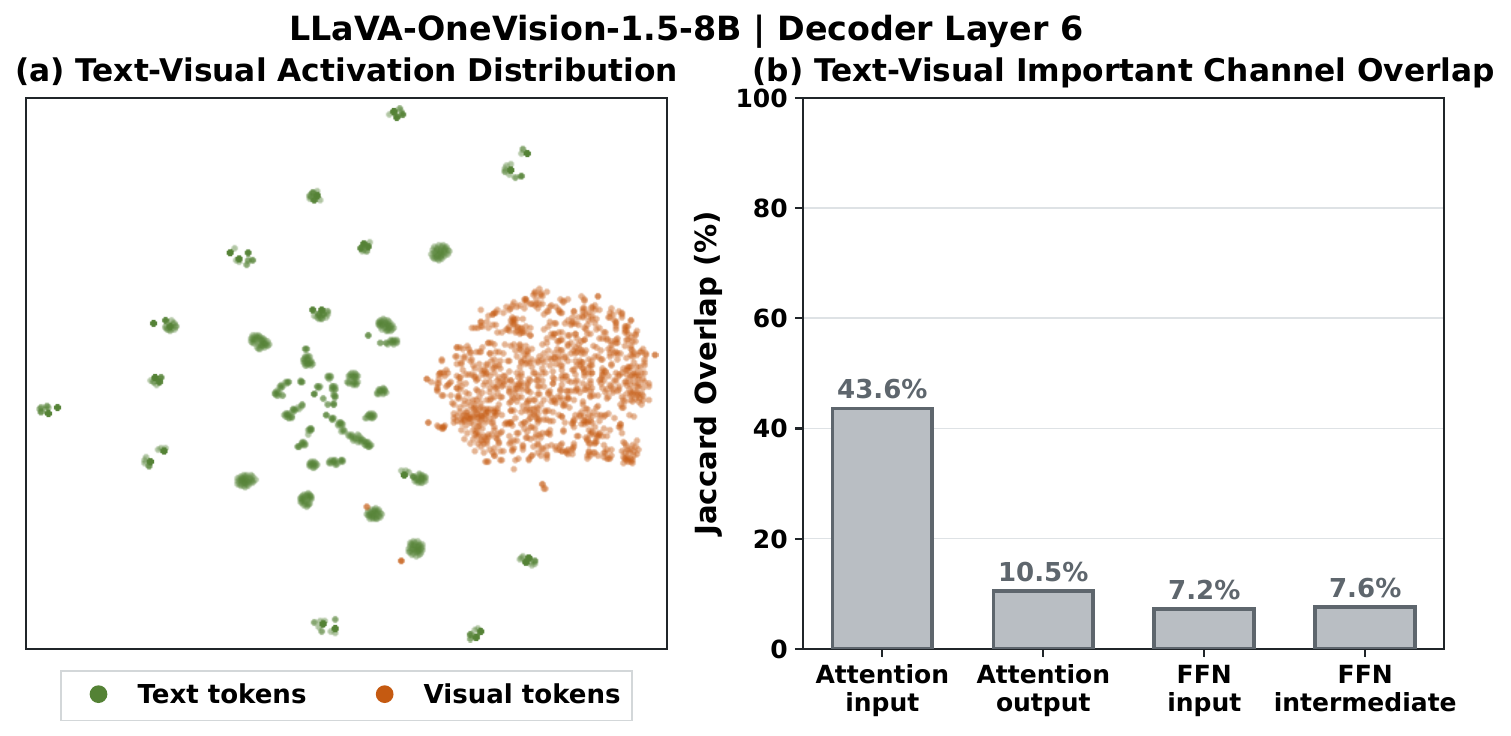} \\
        \includegraphics[width=0.367\textwidth]{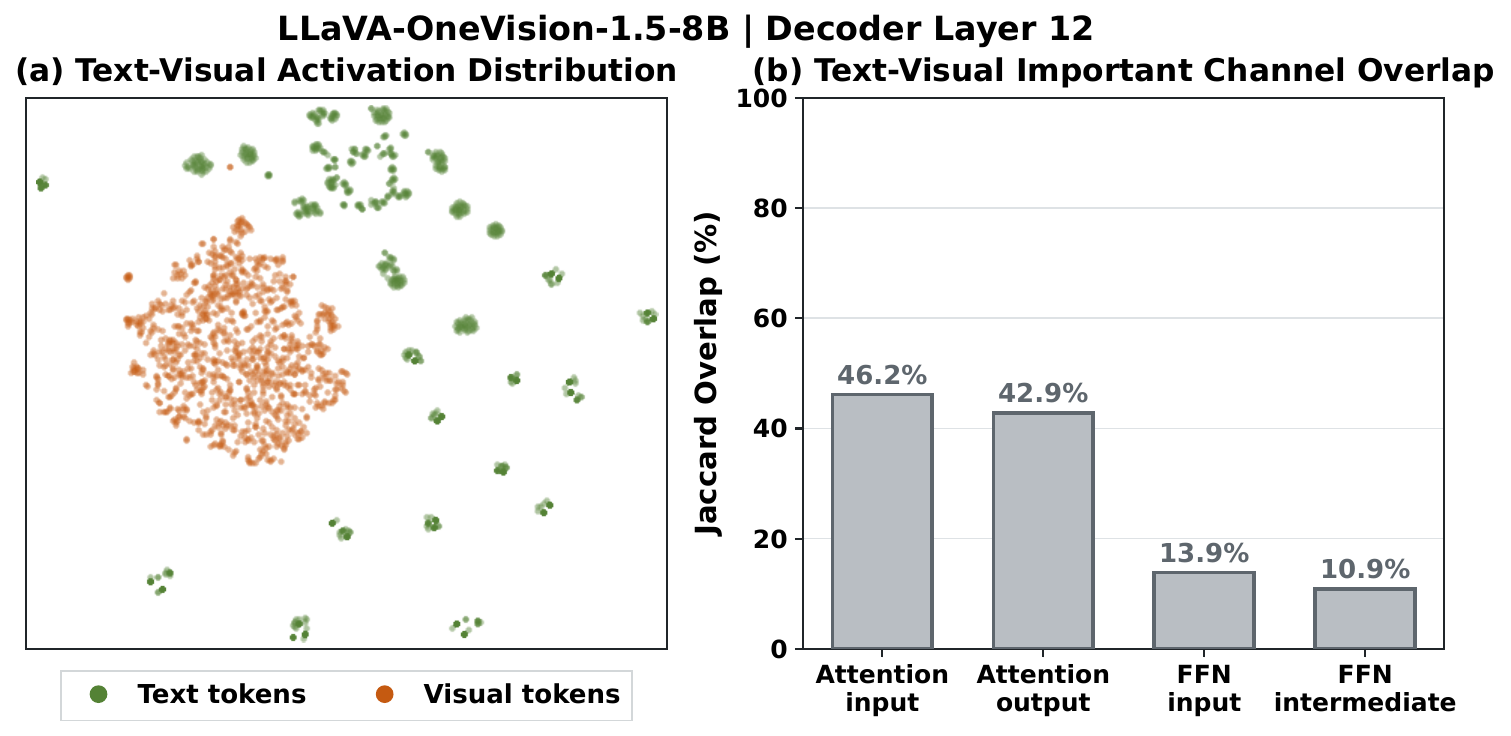} &
        \includegraphics[width=0.367\textwidth]{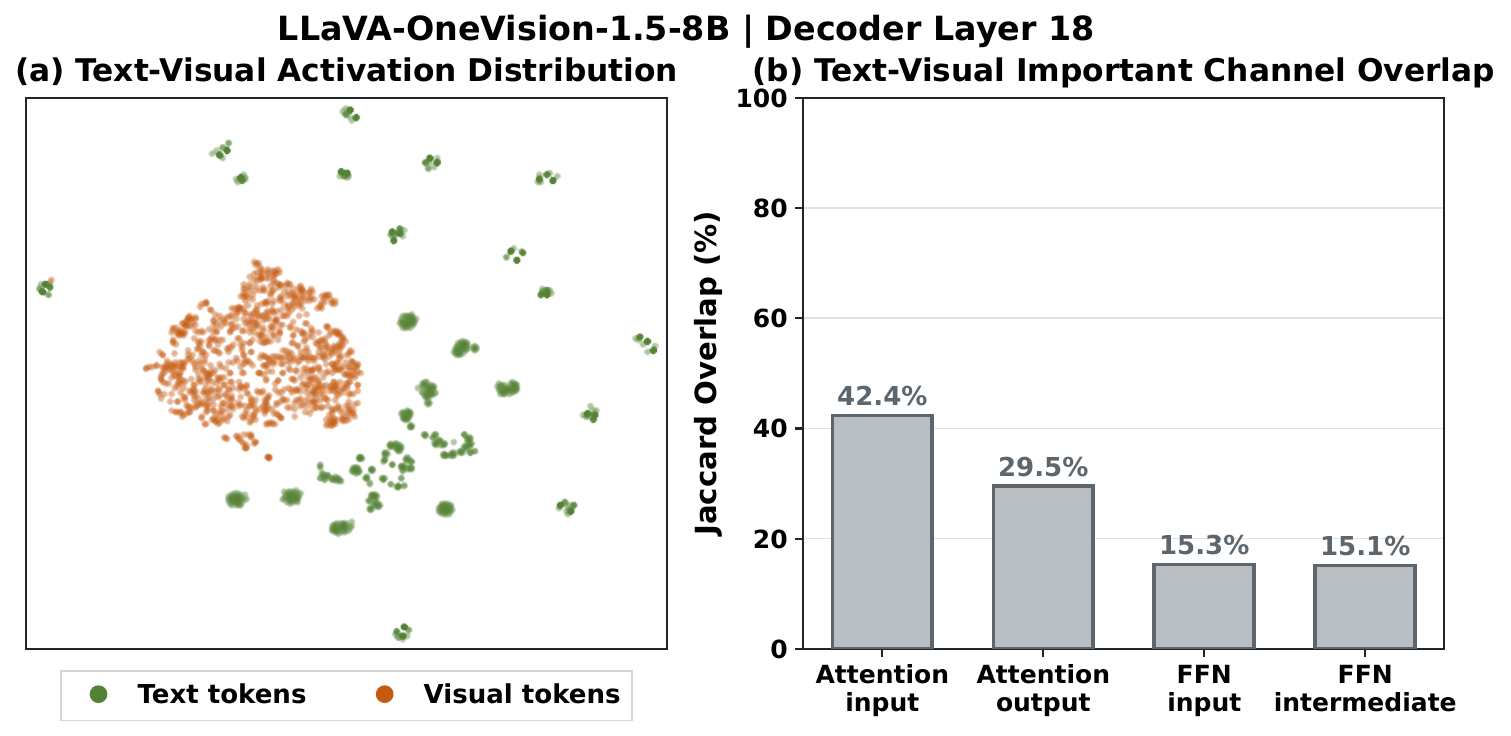} \\
        \includegraphics[width=0.367\textwidth]{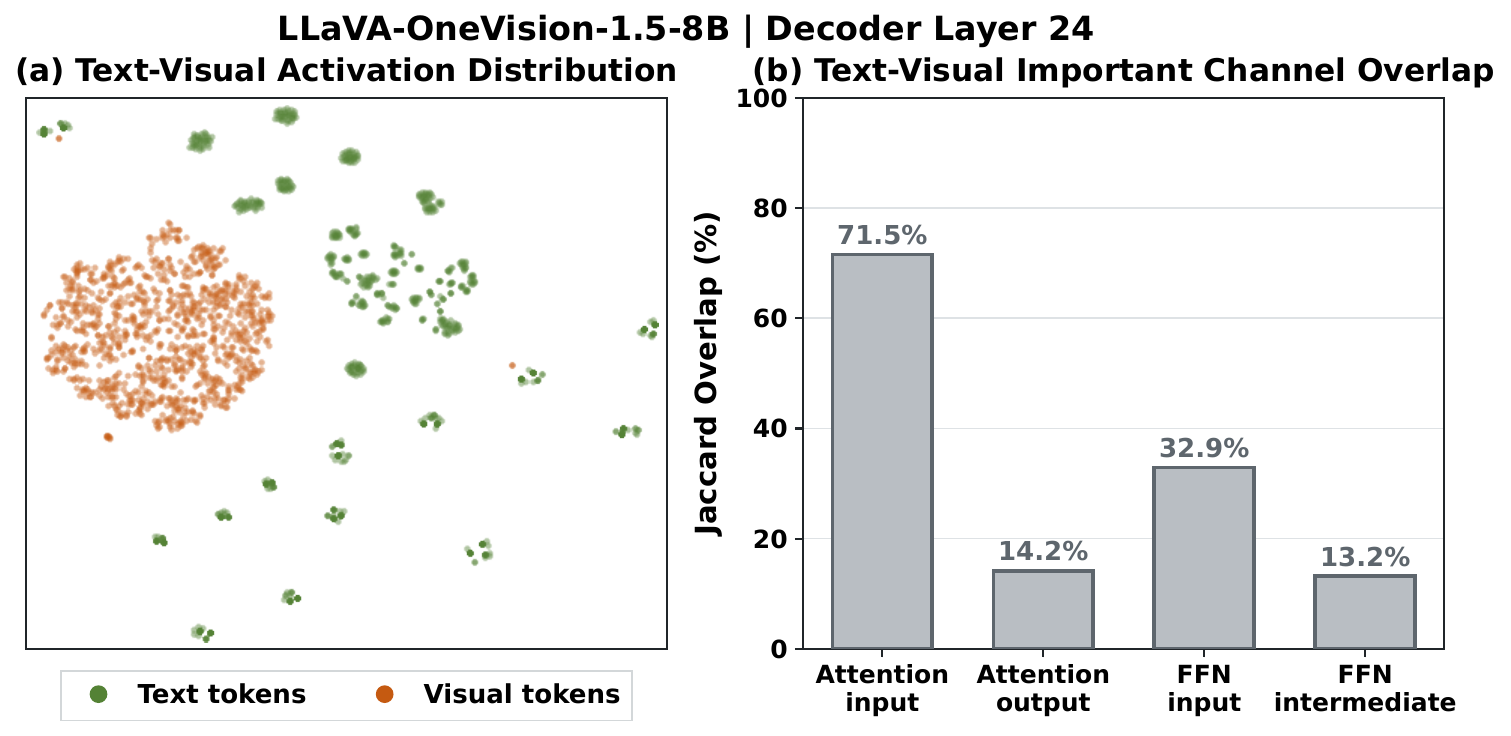} &
        \includegraphics[width=0.367\textwidth]{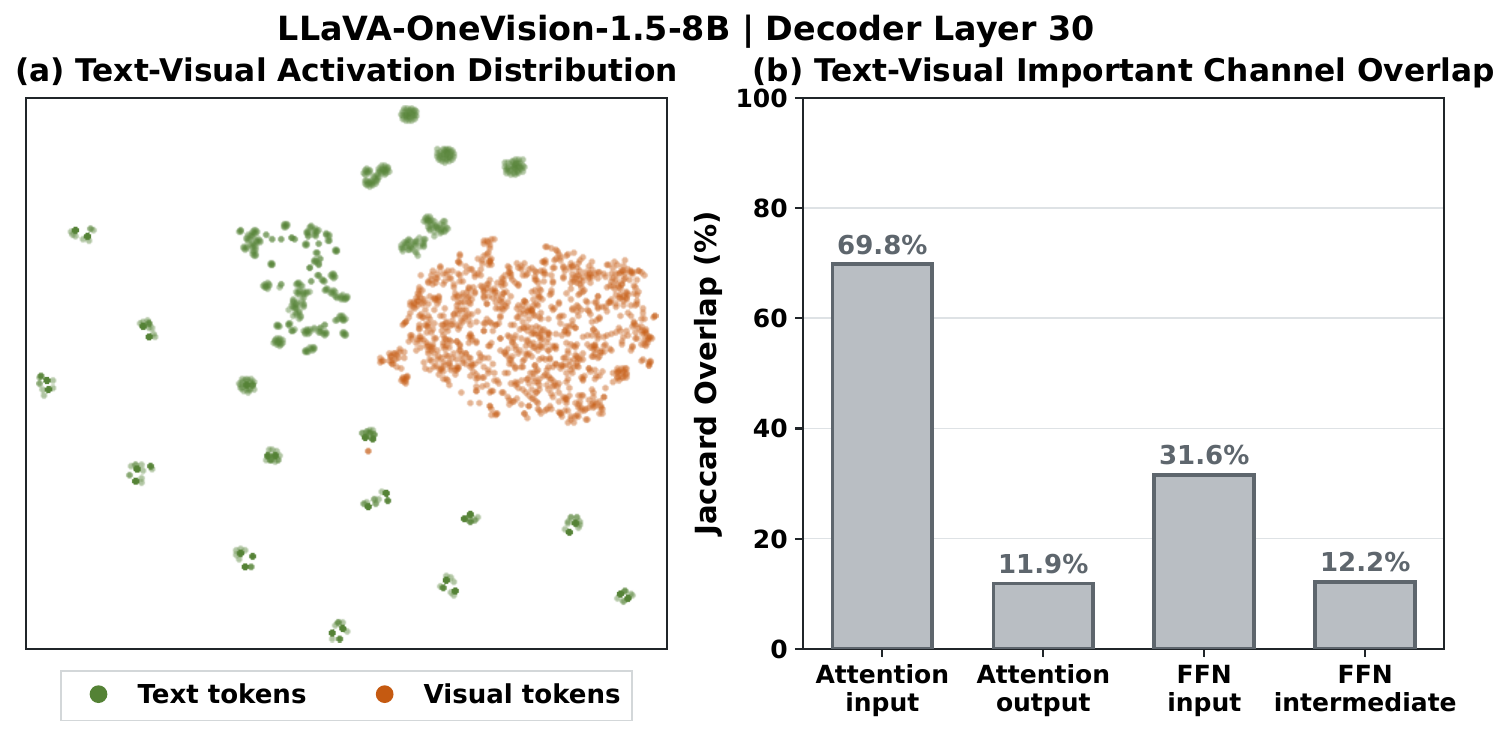}
    \end{tabular}
    \endgroup
    \caption{Layer-wise text--visual activation differences on LLaVA-OneVision-1.5-8B-Instruct using ShareGPT4V. Results are sampled every six decoder layers. In each panel, (a) visualizes Attention Input activations, and (b) reports the top-10\% important-channel Jaccard overlap at four activation sites.}
    \label{fig:layerwise-llava}
\end{figure*}

\begin{figure*}[p]
    \centering
    \begingroup
    \setlength{\tabcolsep}{2pt}
    \begin{tabular}{cc}
        \includegraphics[width=0.4535\textwidth]{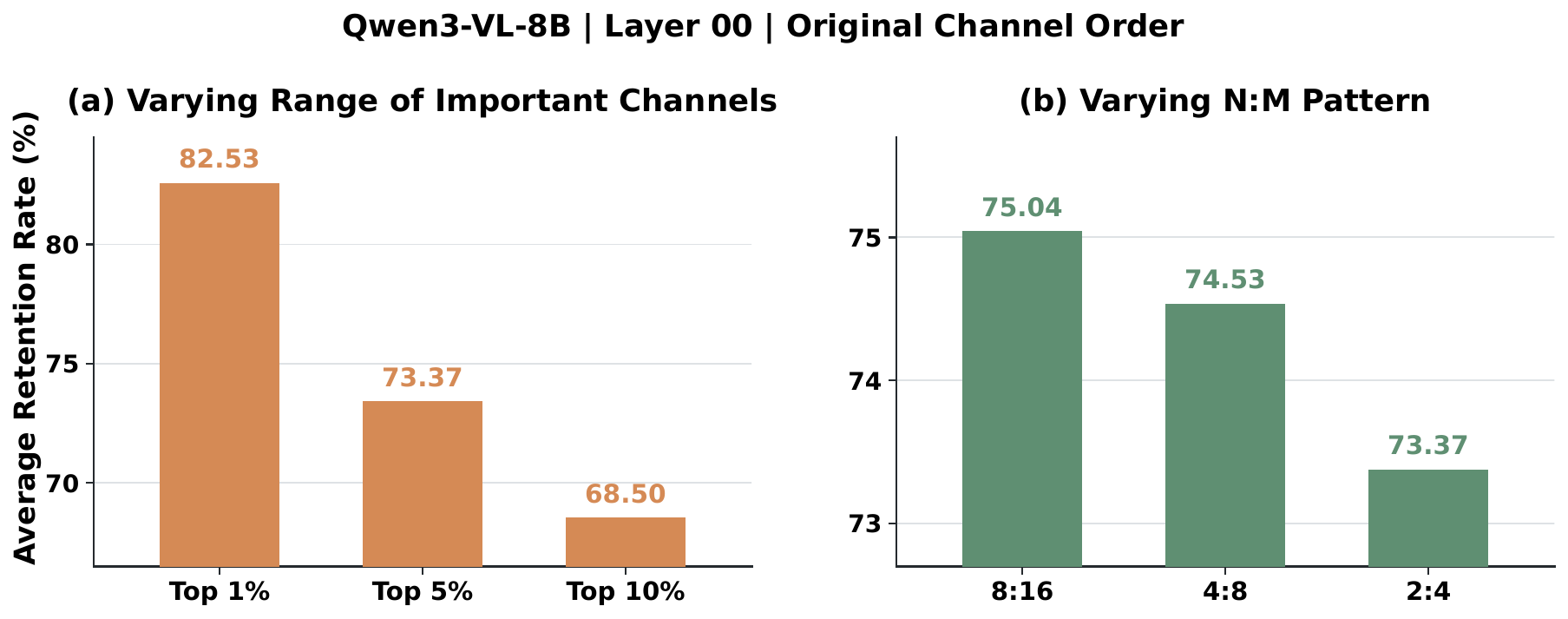} &
        \includegraphics[width=0.4535\textwidth]{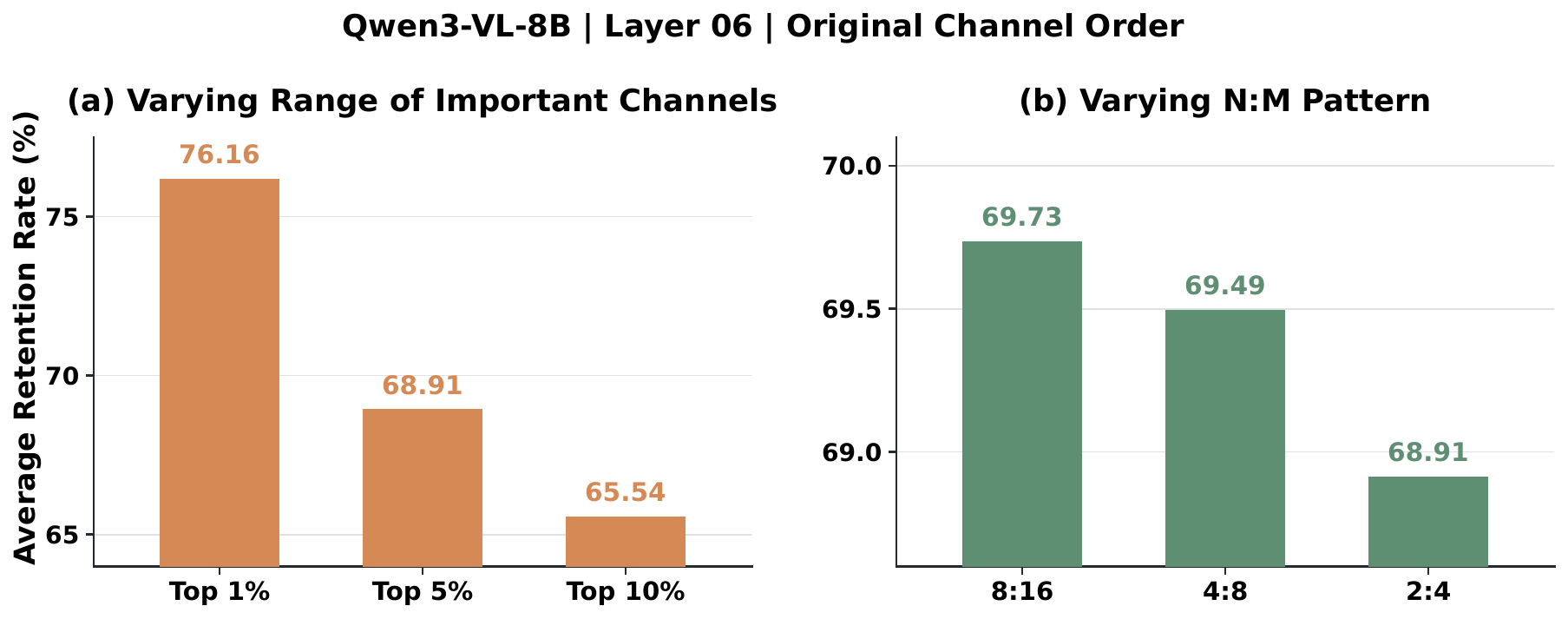} \\
        \includegraphics[width=0.4535\textwidth]{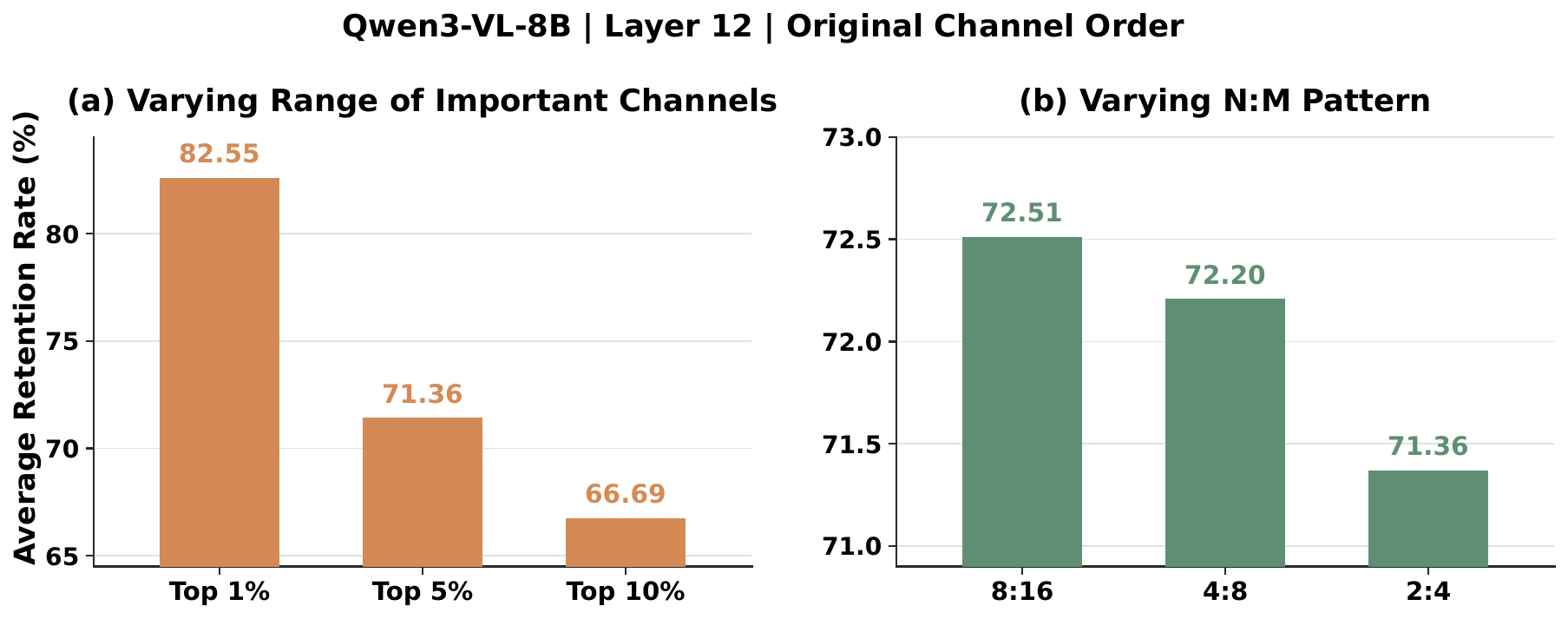} &
        \includegraphics[width=0.4535\textwidth]{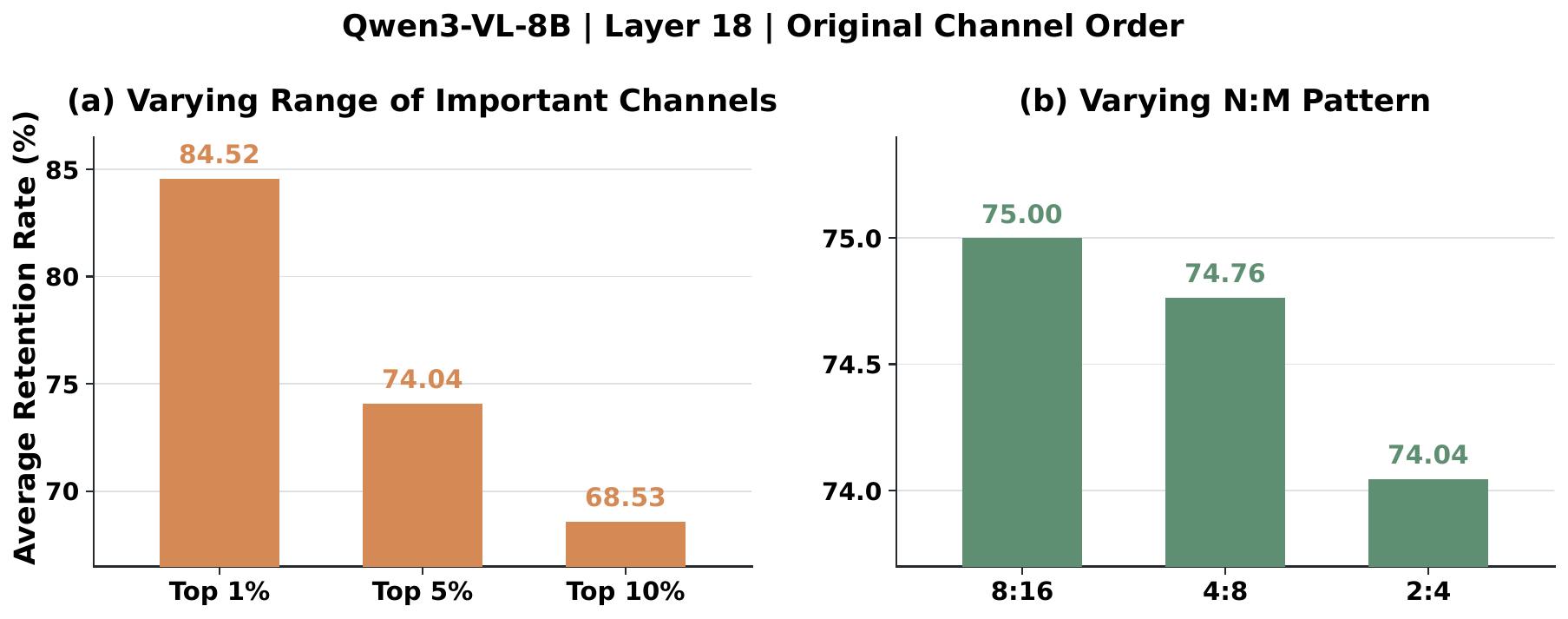} \\
        \includegraphics[width=0.4535\textwidth]{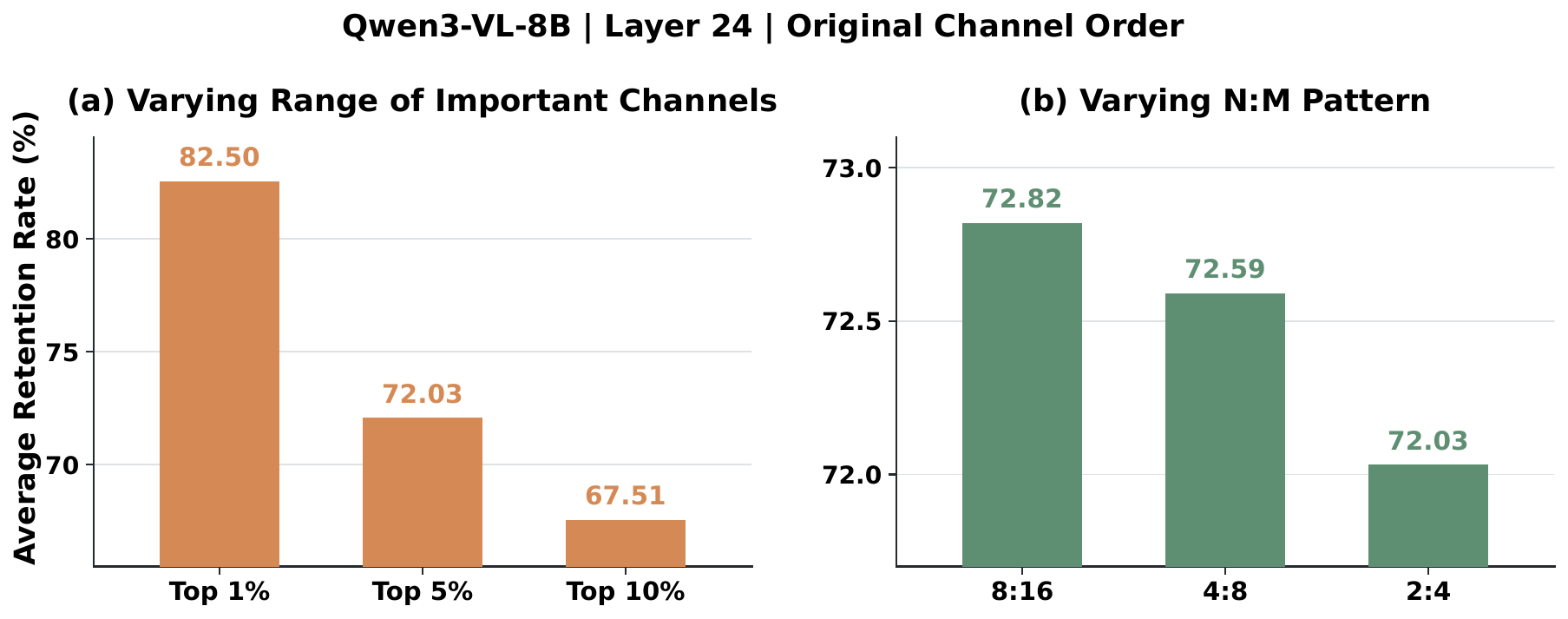} &
        \includegraphics[width=0.4535\textwidth]{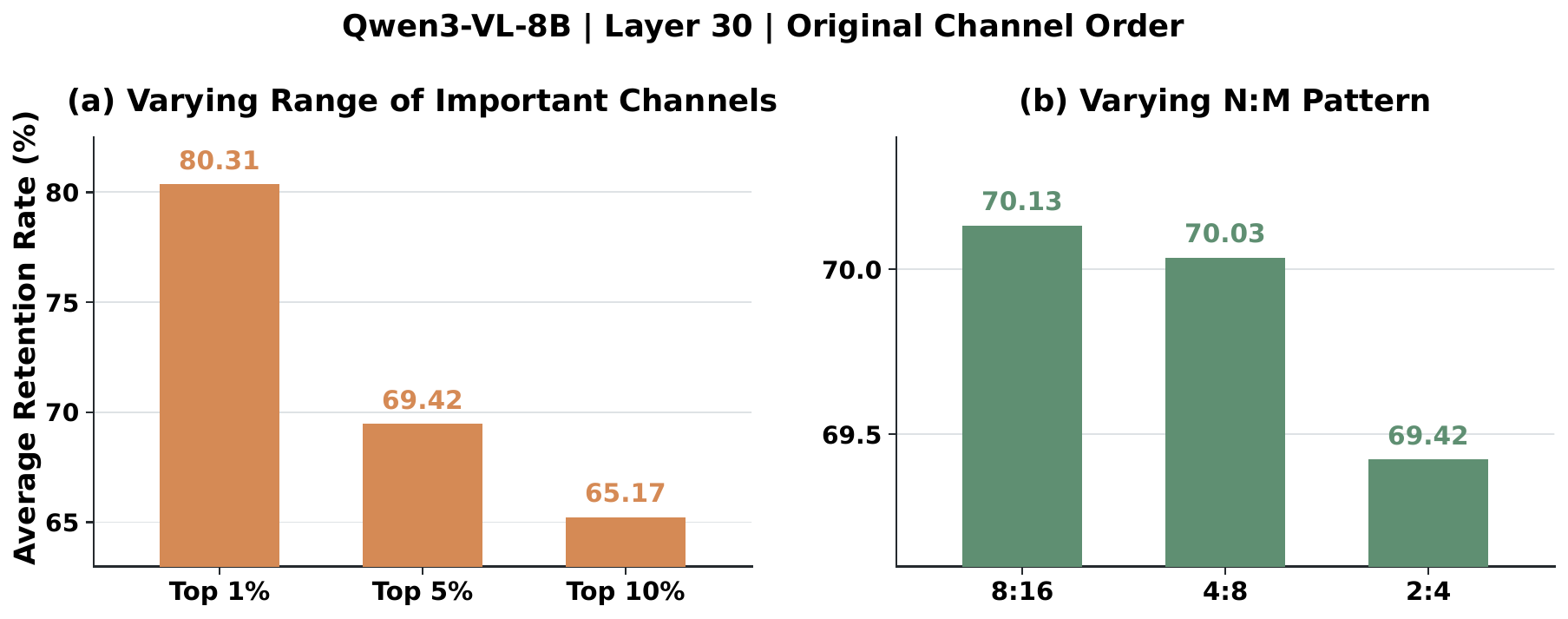}
    \end{tabular}
    \endgroup
    \caption{Layer-wise important-channel retention under the original channel order on Qwen3-VL-8B-Instruct using ShareGPT4V. Results are sampled every six decoder layers and averaged over four activation sites. In each panel, (a) varies the range of important channels under 2:4 sparsity, and (b) compares N:M patterns for the top 5\% channels at 50\% density.}
    \label{fig:layerwise-retention-qwen}

    \begingroup
    \setlength{\tabcolsep}{2pt}
    \begin{tabular}{cc}
        \includegraphics[width=0.4535\textwidth]{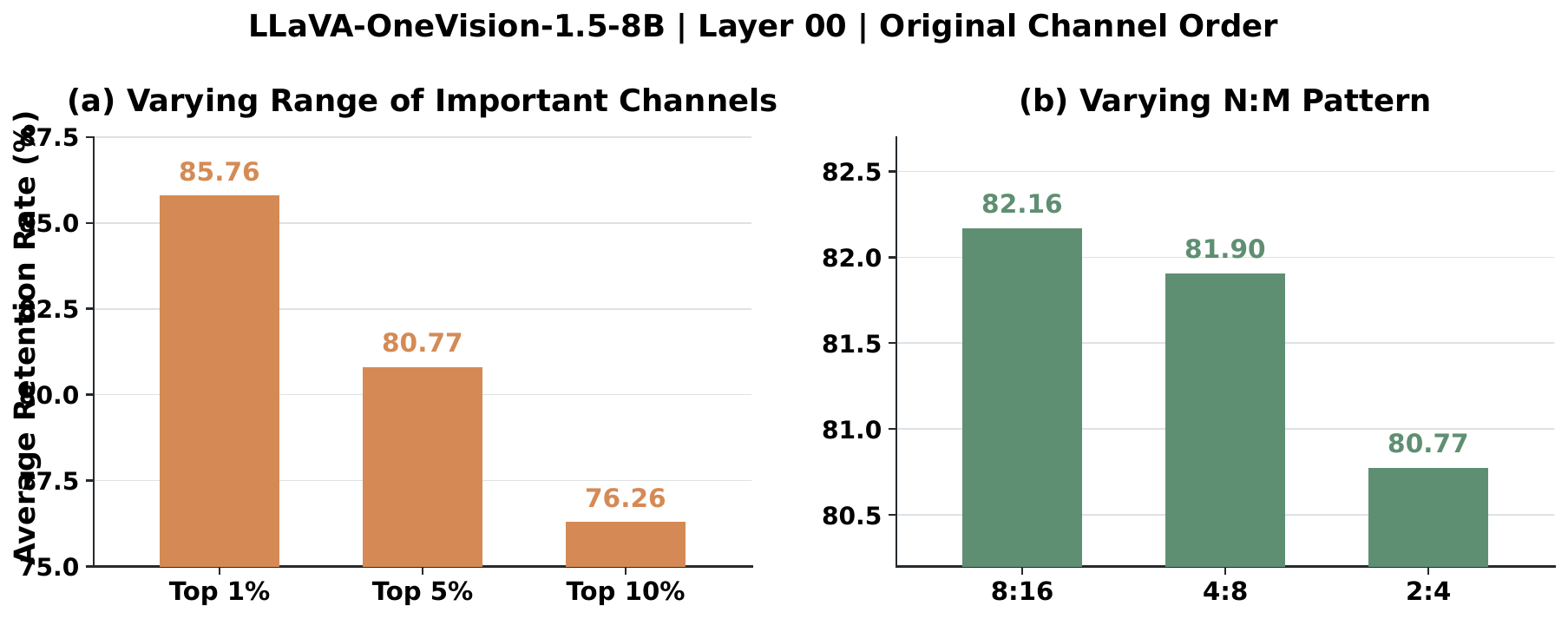} &
        \includegraphics[width=0.4535\textwidth]{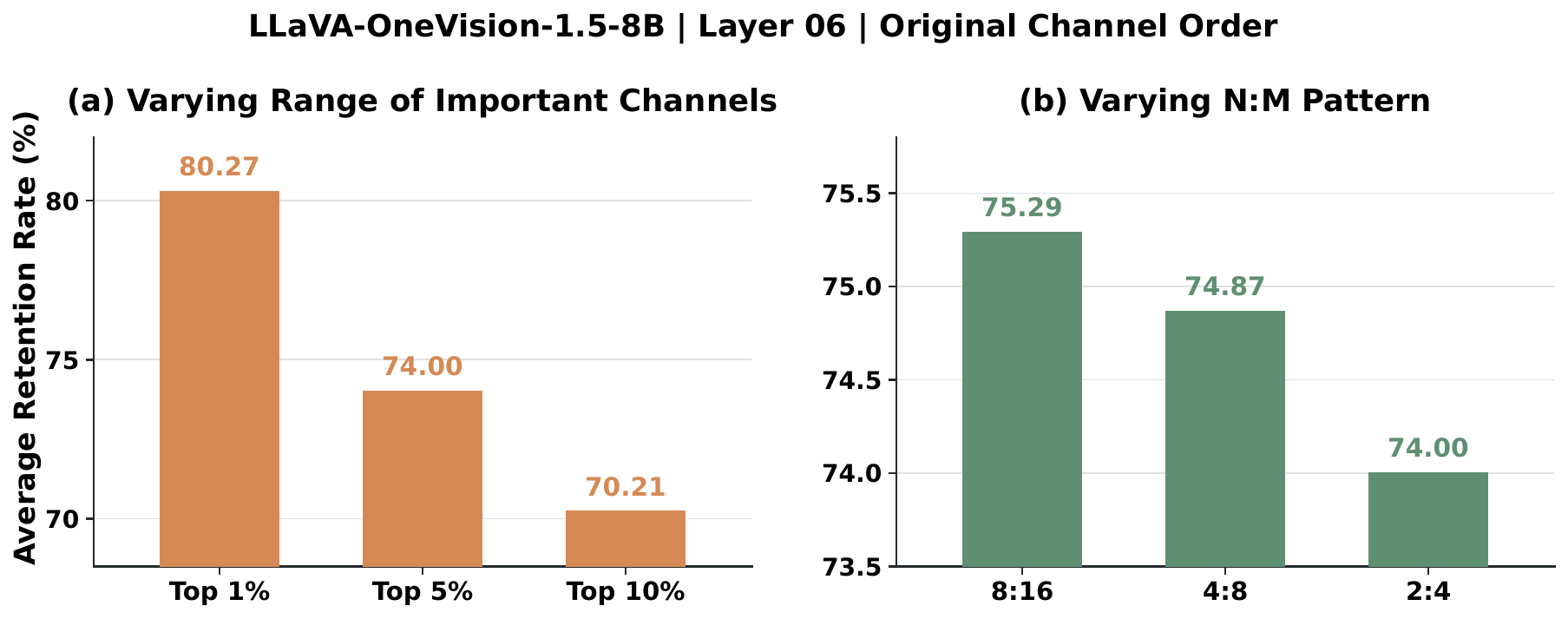} \\
        \includegraphics[width=0.4535\textwidth]{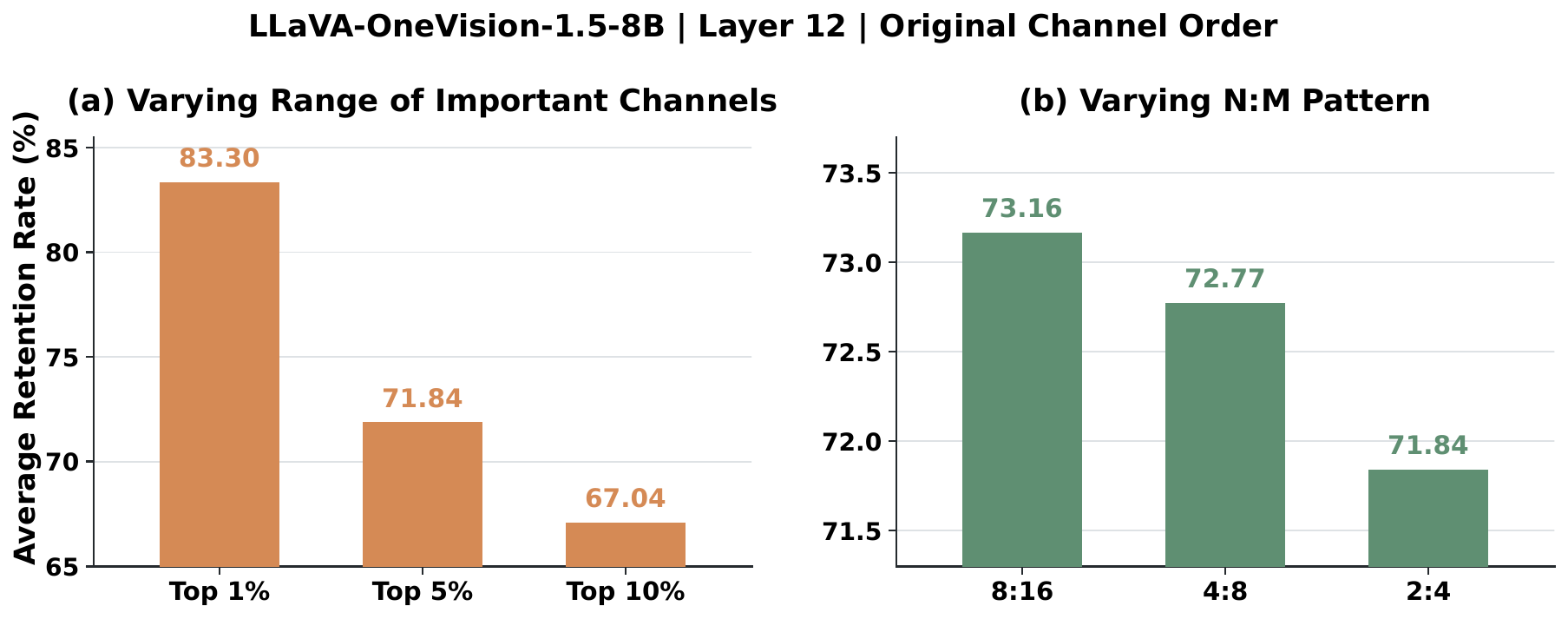} &
        \includegraphics[width=0.4535\textwidth]{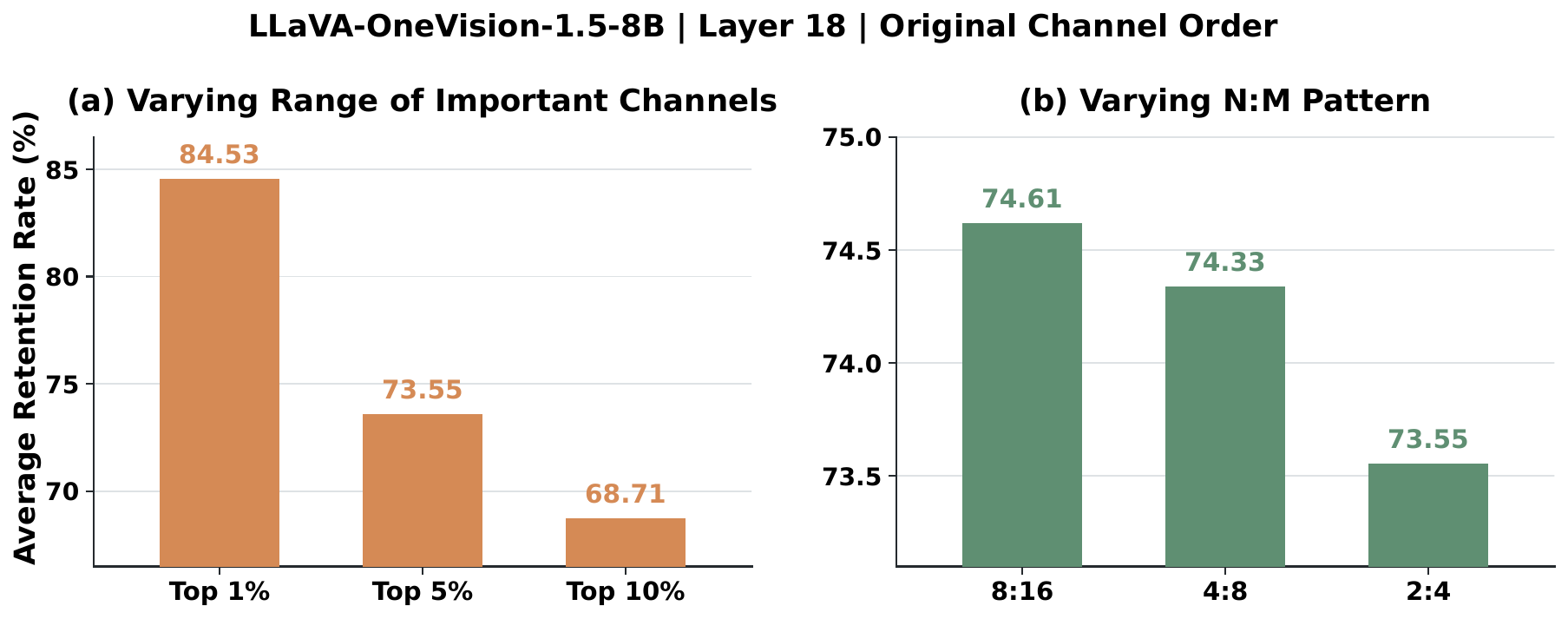} \\
        \includegraphics[width=0.4535\textwidth]{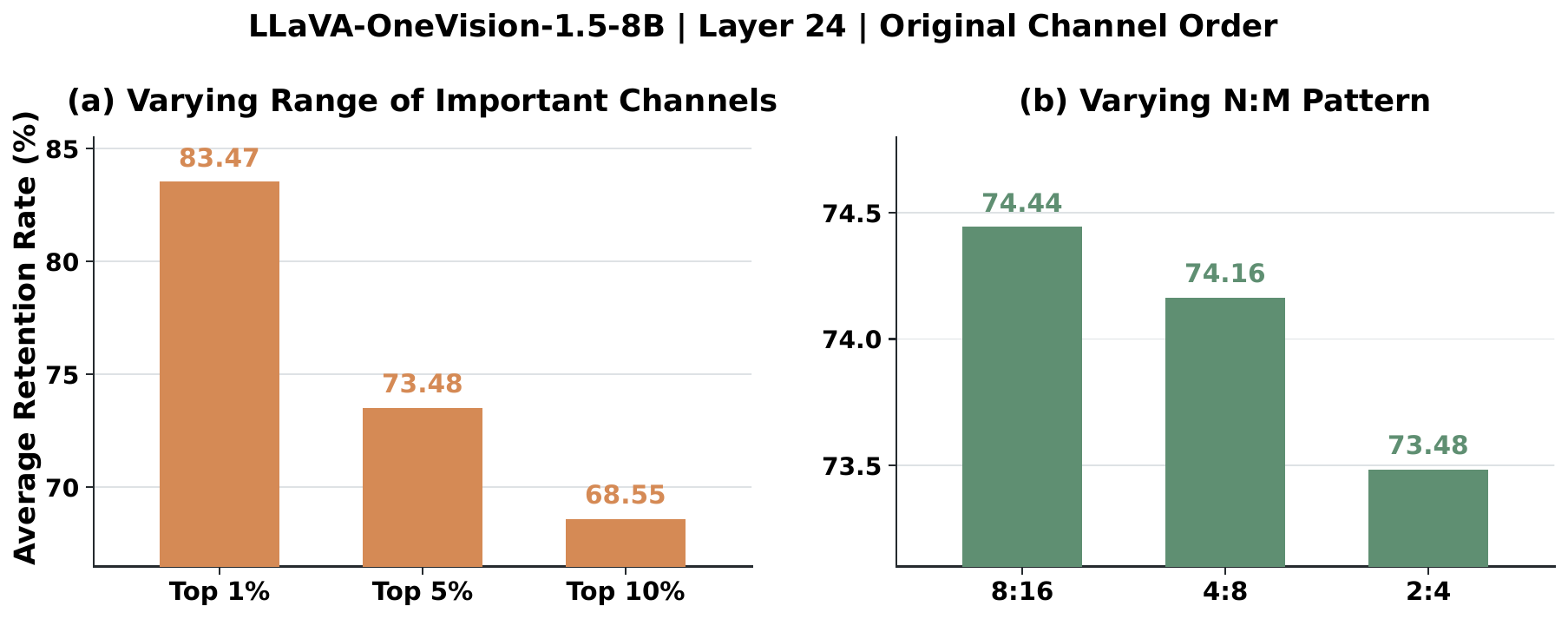} &
        \includegraphics[width=0.4535\textwidth]{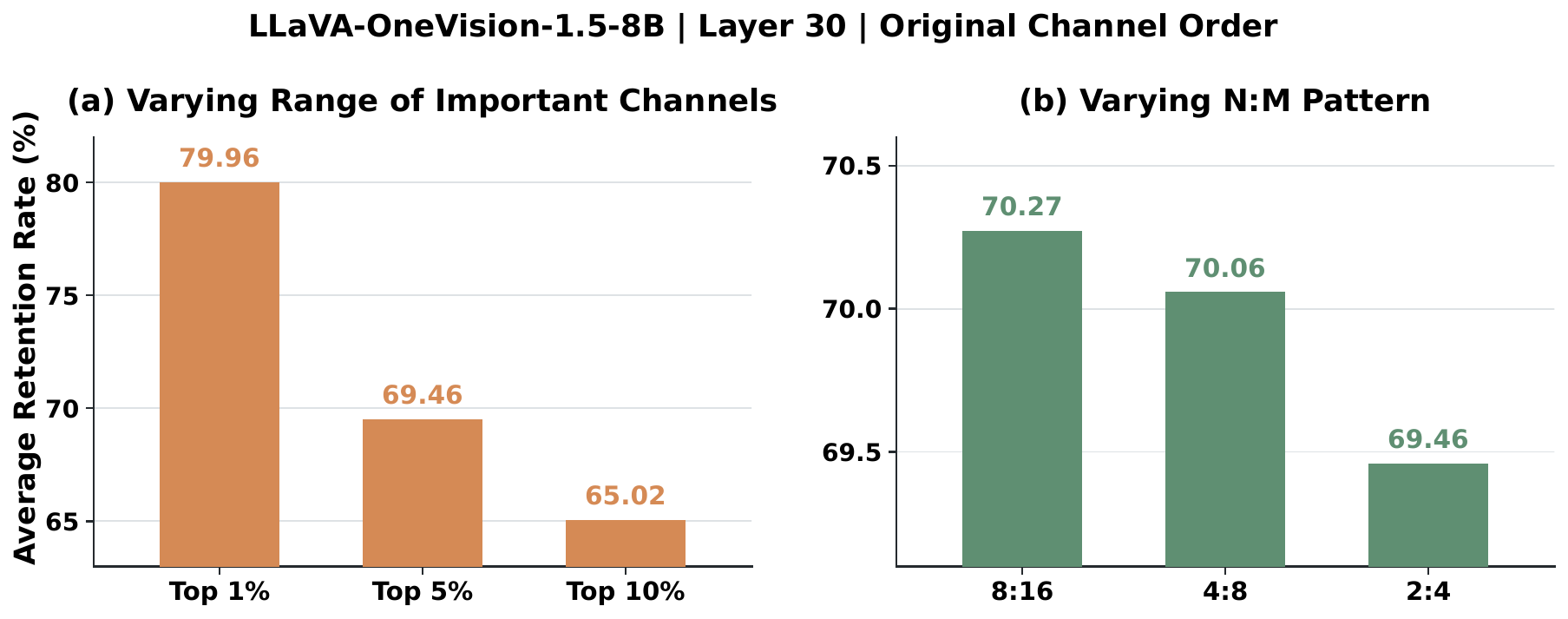}
    \end{tabular}
    \endgroup
    \caption{Layer-wise important-channel retention under the original channel order on LLaVA-OneVision-1.5-8B-Instruct using ShareGPT4V. Results are sampled every six decoder layers and averaged over four activation sites. In each panel, (a) varies the range of important channels under 2:4 sparsity, and (b) compares N:M patterns for the top 5\% channels at 50\% density.}
    \label{fig:layerwise-retention-llava}
\end{figure*}

\subsection{Layer-wise Text--Visual Activation Differences}
\label{app:layerwise-text-visual-differences}

To examine whether the observation in Figure~1 of the main paper is specific to a particular
model or decoder depth, we extend the analysis to Qwen3-VL-8B-Instruct and
LLaVA-OneVision-1.5-8B-Instruct~\cite{bai2025qwen3,an2025llava} on
ShareGPT4V~\cite{chen2024sharegpt4v}. We sample every six decoder
layers, namely layers 0, 6, 12, 18, 24, and 30. At each layer, we use
t-SNE~\cite{vandermaaten2008visualizing} to
project 1,000 text-token and 1,000 visual-token activations from Attention
Input.

\noindent\textbf{Computation details.}
We deterministically split the 2,048 samples into 80\% for importance
statistics and 20\% for visualization. For modality $m$, site $s$, and channel
$c$, we compute the modality-specific importance
\begin{equation}
\begin{aligned}
A_{s,c}^{m}
&=\mathbb{E}_{t\in\mathcal{T}_{m}}[(X_{t,c}^{s})^{2}],\\
I_{s,c}^{m}
&=\sum_{W\in\mathcal{W}_{s}}\operatorname{Norm}\!\left(
A_{s,c}^{m}\lVert W_{:,c}\rVert_{2}^{2}\right),\\
J_{s}^{\rho}
&=\frac{|\mathcal{C}_{s,\mathrm{txt}}^{\rho}\cap
\mathcal{C}_{s,\mathrm{vis}}^{\rho}|}
{|\mathcal{C}_{s,\mathrm{txt}}^{\rho}\cup
\mathcal{C}_{s,\mathrm{vis}}^{\rho}|}.
\end{aligned}
\label{eq:appendix-modality-overlap}
\end{equation}
where $\operatorname{Norm}$ denotes mean normalization and
$\mathcal{C}_{s,m}^{\rho}$ contains the top $\lceil\rho D_s\rceil$ channels
ranked by $I_{s,c}^{m}$. We report $J_s^{\rho}$ with $\rho=0.1$. For t-SNE,
we sample at most 32 tokens per example until collecting 1,000 tokens per
modality, reduce the Attention Input activations to 50 dimensions with PCA,
and run t-SNE with perplexity 30 and random seed 0.

As shown in Figures~\ref{fig:layerwise-qwen} and~\ref{fig:layerwise-llava},
text and visual tokens remain clearly distinguishable in activation space
across the sampled layers of both architectures. Their important-channel sets
also remain only partially shared, with the degree of overlap varying across
layers and activation sites. Although some sites exhibit higher overlap at
particular depths, the two modalities do not converge to an identical set of
important channels throughout the decoder. These results confirm that the
text--visual activation differences observed in Figure~1 of the main paper generalize across
models and decoder depths, supporting modality-aware importance estimation.

\subsection{Layer-wise Important-Channel Retention}
\label{app:layerwise-important-channel-retention}

We further examine whether the important-channel competition observed in
Figure~2 of the main paper persists across models and decoder depths. We use
the same two MLLMs and sample layers 0, 6, 12, 18, 24, and 30. For each layer,
we retain the original contiguous channel order and average the retention of
important channels over the four activation sites. Panel (a) fixes 2:4
sparsity and expands the evaluated range from the top 1\% to the top 10\%
channels, whereas panel (b) fixes the top 5\% channels and compares 8:16, 4:8,
and 2:4 at the same 50\% density.

\noindent\textbf{Computation details.}
We use four-fold cross-fitting so that the samples defining
$\mathcal{C}_{s,m}^{\rho}$ and those measuring retention are disjoint. For a
held-out token $t$, let $B_{t,c}^{N:M}$ indicate whether channel $c$ is selected
by dynamic local Top-$N$ using the weight-aware score
$|X_{t,c}^{s}|\gamma_{s,c}$ in the original contiguous groups. Retention is
the selection probability of the modality-specific important channels:
\begin{equation}
\begin{aligned}
R_{s,m}^{\rho,N:M}
&=\frac{1}{|\mathcal{T}_{m}|}\sum_{t\in\mathcal{T}_{m}}
\frac{1}{|\mathcal{C}_{s,m}^{\rho}|}
\sum_{c\in\mathcal{C}_{s,m}^{\rho}}B_{t,c}^{N:M},\\
\overline{R}_{\ell}
&=\frac{1}{8}\sum_{s\in\mathcal{S}}
\sum_{m\in\{\mathrm{txt},\mathrm{vis}\}}R_{s,m}^{\rho,N:M}.
\end{aligned}
\label{eq:appendix-channel-retention}
\end{equation}
where $\mathcal{S}$ contains the four activation sites. Each plotted value is
$\overline{R}_{\ell}$ for the corresponding decoder layer $\ell$.

Figures~\ref{fig:layerwise-retention-qwen}
and~\ref{fig:layerwise-retention-llava} show consistent trends across all
sampled layers of both models. Under 2:4 sparsity, retention decreases as more
important channels must share the same fixed local budget. At a fixed top-5\%
range, reducing the local budget from 8:16 to 4:8 and 2:4 also progressively
lowers retention. Larger groups therefore alleviate local competition, but
substantial important-channel loss remains under the original channel order.
These layer-wise results confirm that the competition identified in Figure~2
of the main paper is not confined to a particular model or decoder layer,
further motivating importance-balanced grouping.

\section{Additional Method Details}
\label{app:additional-method-details}

\subsection{Detailed MCR and HBG Construction}
\label{app:detailed-grouping-construction}

This section makes the offline grouping procedure in the main paper explicit.
The modality-aware channel importance $I_{s,c}$ and head importance
$I_h^{\mathrm{head}}$ are computed exactly as defined in the main method; the
procedures below only convert these importance values into static mappings.
All mappings are constructed independently for each decoder layer.

\begin{figure}[t]
\refstepcounter{algorithm}\label{alg:appendix-mcr}
\hrule
\smallskip
\noindent\textbf{Algorithm \thealgorithm: Modality-aware Channel Reordering}
\smallskip
\hrule
\smallskip
\begin{algorithmic}[1]
\REQUIRE Importance $\{I_{s,c}\}_{c=1}^{D_s}$ and group size $M$
\ENSURE Balanced permutation $\pi_s$
\STATE $K\leftarrow D_s/M$; initialize $\mathcal{G}_1,\ldots,\mathcal{G}_K\leftarrow\emptyset$
\STATE $L_1,\ldots,L_K\leftarrow 0$
\STATE $\mathcal{R}\leftarrow\operatorname{argsort}_{c}(I_{s,c})$ in descending order
\FOR{$c$ in $\mathcal{R}$}
    \STATE $g^{\star}\leftarrow\arg\min_{g:\,|\mathcal{G}_g|<M}(L_g,|\mathcal{G}_g|,g)$
    \STATE $\mathcal{G}_{g^{\star}}\leftarrow\mathcal{G}_{g^{\star}}\mathbin{\|}[c]$
    \STATE $L_{g^{\star}}\leftarrow L_{g^{\star}}+I_{s,c}$
\ENDFOR
\STATE $\pi_s\leftarrow\mathcal{G}_1\mathbin{\|}\cdots\mathbin{\|}\mathcal{G}_K$
\RETURN $\pi_s$
\end{algorithmic}
\smallskip
\hrule
\par\smallskip

\refstepcounter{algorithm}\label{alg:appendix-hbg}
\hrule
\smallskip
\noindent\textbf{Algorithm \thealgorithm: Head-aware Balanced Grouping}
\smallskip
\hrule
\smallskip
\begin{algorithmic}[1]
\REQUIRE Head importance $\{I_h^{\mathrm{head}}\}_{h=1}^{H}$, $d_h$, and $(N,M)\in\{(2,4),(4,8),(8,16)\}$
\ENSURE Cross-head mapping $\pi_o$ and local N:M groups
\STATE $(r_1,\ldots,r_H)\leftarrow\operatorname{argsort}_{h}(I_h^{\mathrm{head}})$ descending
\STATE $G\leftarrow H/4$; $q\leftarrow M/4$; $\mathcal{B}\leftarrow[\,]$
\FOR{$g=1$ to $G$}
    \FOR{$d=0$ to $d_h-1$}
        \STATE $a\leftarrow r_g$; $b\leftarrow r_{G+g}$
        \STATE $c\leftarrow r_{2G+g}$; $e\leftarrow r_{3G+g}$
        \STATE $\mathcal{B}_{g,d}\leftarrow[(a,d),(b,d),(c,d),(e,d)]$
        \STATE append $\mathcal{B}_{g,d}$ to $\mathcal{B}$
    \ENDFOR
\ENDFOR
\STATE $\pi_o\leftarrow\operatorname{Flatten}(\mathcal{B})$
\STATE form each local group by concatenating $q$ adjacent blocks in $\mathcal{B}$
\RETURN $\pi_o$ and the resulting groups
\end{algorithmic}
\smallskip
\hrule
\end{figure}

\noindent\textbf{Modality-aware Channel Reordering.}
For an MCR site $s$ with $D_s$ channels, Algorithm~\ref{alg:appendix-mcr}
initializes $D_s/M$ empty groups, each with capacity $M$ and zero accumulated
importance. Channels are processed in descending order of $I_{s,c}$. Each
channel is assigned to the non-full group with the smallest accumulated
importance, with group occupancy and index used only for deterministic tie
breaking. Concatenating the completed groups produces the permutation $\pi_s$.
Every channel is assigned exactly once, so $\pi_s$ is a permutation of
$\{1,\ldots,D_s\}$. Its contiguous length-$M$ segments are precisely the
balanced groups used by online local Top-$N$ selection. The same construction
is applied to Attention Input, FFN Input, and FFN Intermediate, using the
site-specific importance and consumer set defined in the main paper.

\noindent\textbf{Head-aware Balanced Grouping.}
Attention Output is indexed by a head--channel pair $(h,d)$, where
$h\in\{1,\ldots,H\}$ and $d\in\{0,\ldots,d_h-1\}$. HBG first sorts heads by
$I_h^{\mathrm{head}}$ and partitions the ranked list into four equal-size rank
strata. A four-channel base block draws one head from each stratum at a shared
within-head dimension. Iterating over every stratum position and every
dimension generates the ordered base-block list. For an N:M pattern, HBG
concatenates $q=M/4$ adjacent base blocks to form each local group, as detailed
in Algorithm~\ref{alg:appendix-hbg}.

For a concrete example, consider $H=8$, $d_h=4$, and the ranked heads
$(r_1,\ldots,r_8)$. The four strata are
$\{r_1,r_2\}$, $\{r_3,r_4\}$, $\{r_5,r_6\}$, and $\{r_7,r_8\}$. For the first
stratum position,
\begin{equation}
\mathcal{B}_{1,d}=[(r_1,d),(r_3,d),(r_5,d),(r_7,d)],
\quad d=0,\ldots,3.
\label{eq:appendix-hbg-example}
\end{equation}
Thus, a 2:4 group is one block $\mathcal{B}_{1,0}$, a 4:8 group is
$\mathcal{B}_{1,0}\mathbin{\|}\mathcal{B}_{1,1}$, and an 8:16 group is
$\mathcal{B}_{1,0}\mathbin{\|}\cdots\mathbin{\|}\mathcal{B}_{1,3}$. The
second stratum position is constructed analogously from
$(r_2,r_4,r_6,r_8)$. Since every ranked head appears in exactly one stratum
position and every $d$ is visited once, $\pi_o$ covers every head--channel pair
exactly once. All heads remain unchanged in the attention computation; HBG
only defines the grouping consumed by the output projection.

\noindent\textbf{Consistent activation and weight mapping.}
Let $\pi$ denote either an MCR permutation or the flattened HBG mapping, written
as the original channel index at each mapped position. For an activation
$\mathbf{X}$ and any consumer weight $\mathbf{W}$, we apply
\begin{equation}
\begin{aligned}
\widehat{X}_{t,j}&=X_{t,\pi(j)}, &
\widehat{W}_{:,j}&=W_{:,\pi(j)},\\
\widehat{\mathbf{X}}\widehat{\mathbf{W}}^{\top}
&=\mathbf{X}\mathbf{W}^{\top}.&&
\end{aligned}
\label{eq:appendix-consistent-mapping}
\end{equation}
For sites with multiple consumers, the same $\pi_s$ is applied to every
consumer: Q/K/V for Attention Input and Gate/Up for FFN Input. The Down and
Output projections use $\pi_s$ and $\pi_o$, respectively. Consumer weight
columns are reordered once offline, while the online kernel realizes the
activation mapping through read addresses before Top-$N$ selection and
packing. This preserves channel correspondence without materializing reordered
activations or applying a runtime inverse permutation.

\subsection{CUDA Packing Kernel Design}
\label{app:cuda-packing-kernel}

Our CUDA path implements the \emph{Map--Online Top-$N$--Pack} interface in the
main paper for BF16 2:4 execution. Let
$\mathbf{X}\in\mathbb{R}^{R\times K}$ denote one activation site after
flattening only its token dimensions, and let $\pi$ and $\boldsymbol{\gamma}$
be its offline mapping and mapped weight-sensitivity vector. The kernel never
materializes $\widehat{\mathbf{X}}$. Instead, it converts $\pi$ directly into
source addresses while producing the compressed activation and sparse
metadata consumed by CUTLASS~\cite{nvidiaCutlass} \texttt{SparseGemm}. The complete packing path is
summarized in Algorithm~\ref{alg:appendix-cuda-pack}.

\begin{algorithm}[t]
\caption{Fused Map--Top-2--Pack for BF16 2:4 Sparsity}
\label{alg:appendix-cuda-pack}
\begin{algorithmic}[1]
\REQUIRE Activation $\mathbf{X}$, mapping $\pi$, sensitivity $\boldsymbol{\gamma}$, rows $R$, channels $K$
\ENSURE Packed values $\mathbf{X}_{\mathrm{cmp}}$ and metadata $\mathbf{E}$
\STATE $R_p\leftarrow32\lceil R/32\rceil$; allocate $\mathbf{X}_{\mathrm{cmp}}\in\mathbb{R}^{R_p\times K/2}$
\FOR{each $(t,u)\in[0,R_p)\times[0,K/16)$ in parallel}
    \IF{$t\ge R$}
        \STATE $\mathbf{X}_{\mathrm{cmp}}[t,8u:8u+8]\leftarrow\mathbf{0}$
        \STATE $\mathbf{E}[\operatorname{LayoutE}(t,u)]\leftarrow\operatorname{Encode}((0,1)^4)$
    \ELSE
        \STATE $e\leftarrow0$
        \FOR{$r=0$ to $3$}
            \FOR{$j=0$ to $3$}
                \STATE $k\leftarrow16u+4r+j$; $c\leftarrow\pi(k)$
                \STATE $v_j\leftarrow\operatorname{Read}(\mathbf{X},t,c)$; $s_j\leftarrow|v_j|\gamma_k$
            \ENDFOR
            \STATE $(i_0,i_1)\leftarrow\operatorname{Sort}(\operatorname{Top2}(s_0,s_1,s_2,s_3))$
            \STATE $\mathbf{X}_{\mathrm{cmp}}[t,8u+2r:8u+2r+2]\leftarrow(v_{i_0},v_{i_1})$
            \STATE $e\leftarrow e\mathbin{|}((i_0+4i_1)\ll4r)$
        \ENDFOR
        \STATE $\mathbf{E}[\operatorname{LayoutE}(t,u)]\leftarrow e$
    \ENDIF
\ENDFOR
\RETURN $\mathbf{X}_{\mathrm{cmp}},\mathbf{E}$
\end{algorithmic}
\end{algorithm}

\noindent\textbf{Fused mapping, selection, and packing.}
One CUDA thread processes one pair $(t,u)$, where $t$ is a token row and $u$
indexes a 16-channel tile. The tile contains four independent 2:4 groups. For
group $r\in\{0,1,2,3\}$ and position $j\in\{0,1,2,3\}$, the thread computes
\begin{equation}
\begin{aligned}
k_{u,r,j}&=16u+4r+j, & c_{u,r,j}&=\pi(k_{u,r,j}),\\
v_{t,u,r,j}&=X_{t,c_{u,r,j}}, &
s_{t,u,r,j}&=|v_{t,u,r,j}|\gamma_{k_{u,r,j}}.
\end{aligned}
\label{eq:appendix-pack-address-score}
\end{equation}
It retains the two largest scores, orders their local positions as
$i_{r,0}<i_{r,1}$, and writes the corresponding BF16 values consecutively to
the compressed row. The four position pairs are encoded in one 16-bit metadata
word,
\begin{equation}
e_{t,u}=\sum_{r=0}^{3}
\left(i_{r,0}+4i_{r,1}\right)2^{4r}.
\label{eq:appendix-cutlass-metadata}
\end{equation}
Thus, each thread emits eight retained values and one metadata word for 16
input channels. Scores and binary masks stay in registers and are never written
to global memory. We launch 256 threads per block over all $R_p(K/16)$ tiles,
where $R_p$ is the physical row count.

\noindent\textbf{CUTLASS-compatible storage.}
The compressed activation has shape $R_p\times K/2$, while the metadata has
logical shape $R_p\times K/16$. Rather than first generating row-major metadata
and then transforming it, the kernel applies CUTLASS's packed metadata
coordinate mapping when storing $e_{t,u}$, including its 32-row interleave.
The resulting buffers can therefore be passed directly to BF16 sparse-A
\texttt{SparseGemm}, which accumulates in FP32. The selected kernel requires
$K$ to be divisible by 64 and $R_p$ by 32. We set
$R_p=32\lceil R/32\rceil$; padded rows receive zero compressed values and valid
metadata selecting those zeros, and are removed from the GEMM output. CUTLASS
uses a $128\times128\times64$ threadblock tile, a $64\times64\times64$ warp
tile, and a three-stage pipeline. Workspaces are cached by problem shape and
CUDA stream to avoid repeated allocation.

\noindent\textbf{Attention-output addressing.}
For Attention Output, the input may remain in a strided 3D or 4D attention
layout. Given a zero-based flattened HBG entry $c$, the packing kernel derives
the zero-based head $h_0=\lfloor c/d_h\rfloor$ and within-head dimension
$d=c\bmod d_h$, then reads the value using the original batch, sequence, head,
and within-head strides. This realizes the HBG cross-head mapping directly from
the native attention output and avoids an explicit concatenation, flattening
copy, or channel-reordering kernel. Both MCR and HBG consequently produce the
same compressed-A and metadata interface for the sparse GEMM backend.

\noindent\textbf{Projection-level reuse and fusion.}
All consumer weights absorb their mappings offline. Using $\pi_A$, $\pi_F$,
and $\pi_Z$ for Attention Input, FFN Input, and FFN Intermediate, respectively,
we form
\begin{equation}
\begin{aligned}
\widehat{W}_{p}&=W_{p}[:,\pi_A],\quad p\in\{q,k,v\}, &
\widehat{W}_{o}&=W_o[:,\pi_o],\\
\widehat{W}_{p}&=W_{p}[\pi_Z,\pi_F],\quad p\in\{g,u\}, &
\widehat{W}_{d}&=W_d[:,\pi_Z].
\end{aligned}
\label{eq:appendix-offline-weight-layout}
\end{equation}
The transposed Q/K/V matrices are concatenated along their output dimension, so
Attention Input is packed once and consumed by one combined sparse GEMM.
The Qwen3-VL path then fuses bias, Q/K normalization, layout transposition, and
RoPE in the post-GEMM layout kernel without changing the sparse selection.
Gate/Up are handled analogously. Their output rows are already in $\pi_Z$
order; a fused SwiGLU--packing kernel computes
$\operatorname{SiLU}(G)\odot U$, performs weight-aware 2:4 selection, and
directly emits the compressed input for the Down sparse GEMM. It therefore
avoids materializing the dense FFN Intermediate activation, its scores, or its
mask. Together with stride-aware Attention Output packing, these paths keep all
prompt-dependent mapping and selection inside the packing kernels, while
permutations, sensitivity vectors, and transformed weights are prepared and
cached once per layer.

\subsection{Effectiveness Analysis}
\label{app:mechanism-analysis}

\begin{figure*}[p]
    \centering
    \begingroup
    \setlength{\tabcolsep}{1pt}
    \begin{tabular}{ccc}
        \includegraphics[width=0.328\textwidth]{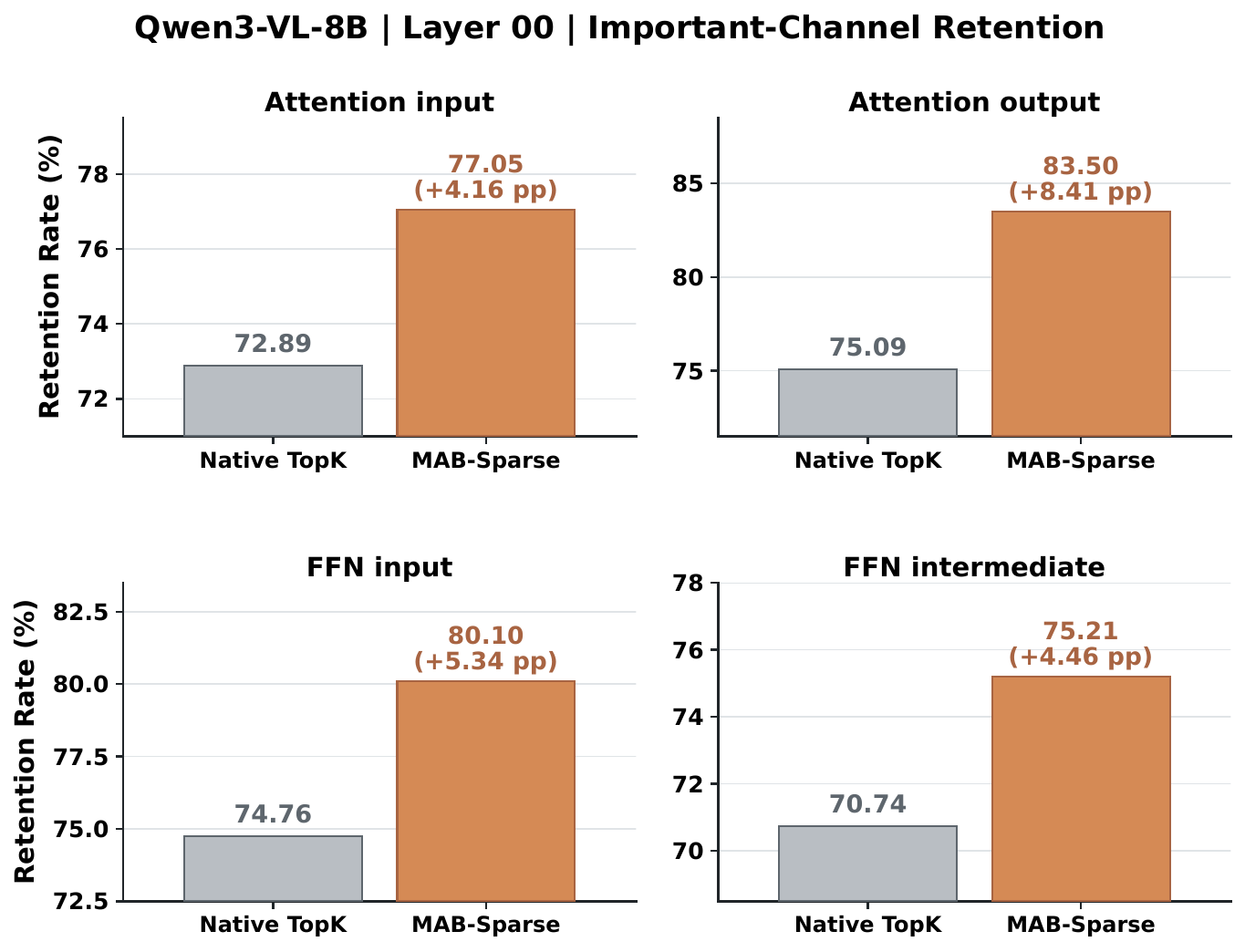} &
        \includegraphics[width=0.328\textwidth]{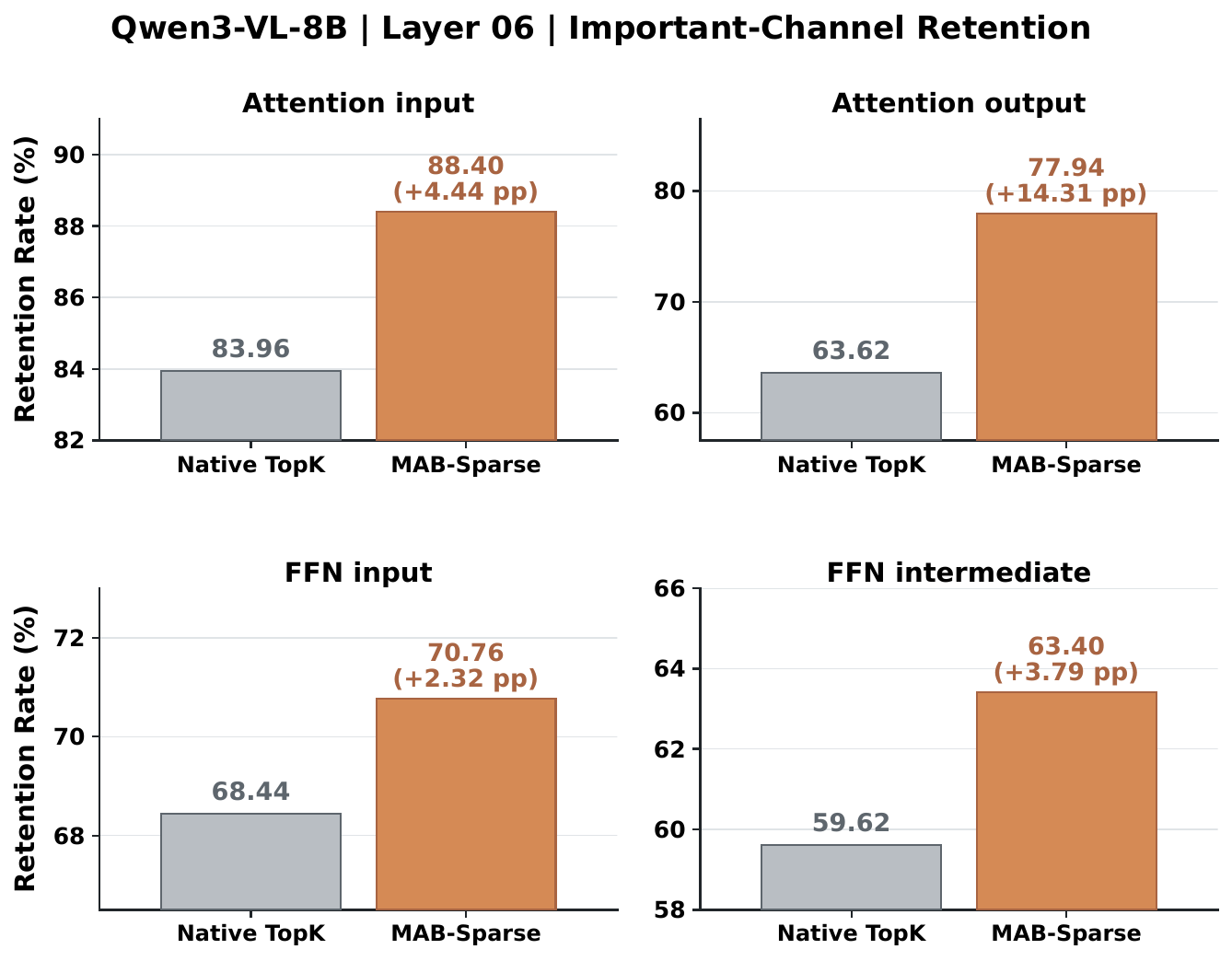} &
        \includegraphics[width=0.328\textwidth]{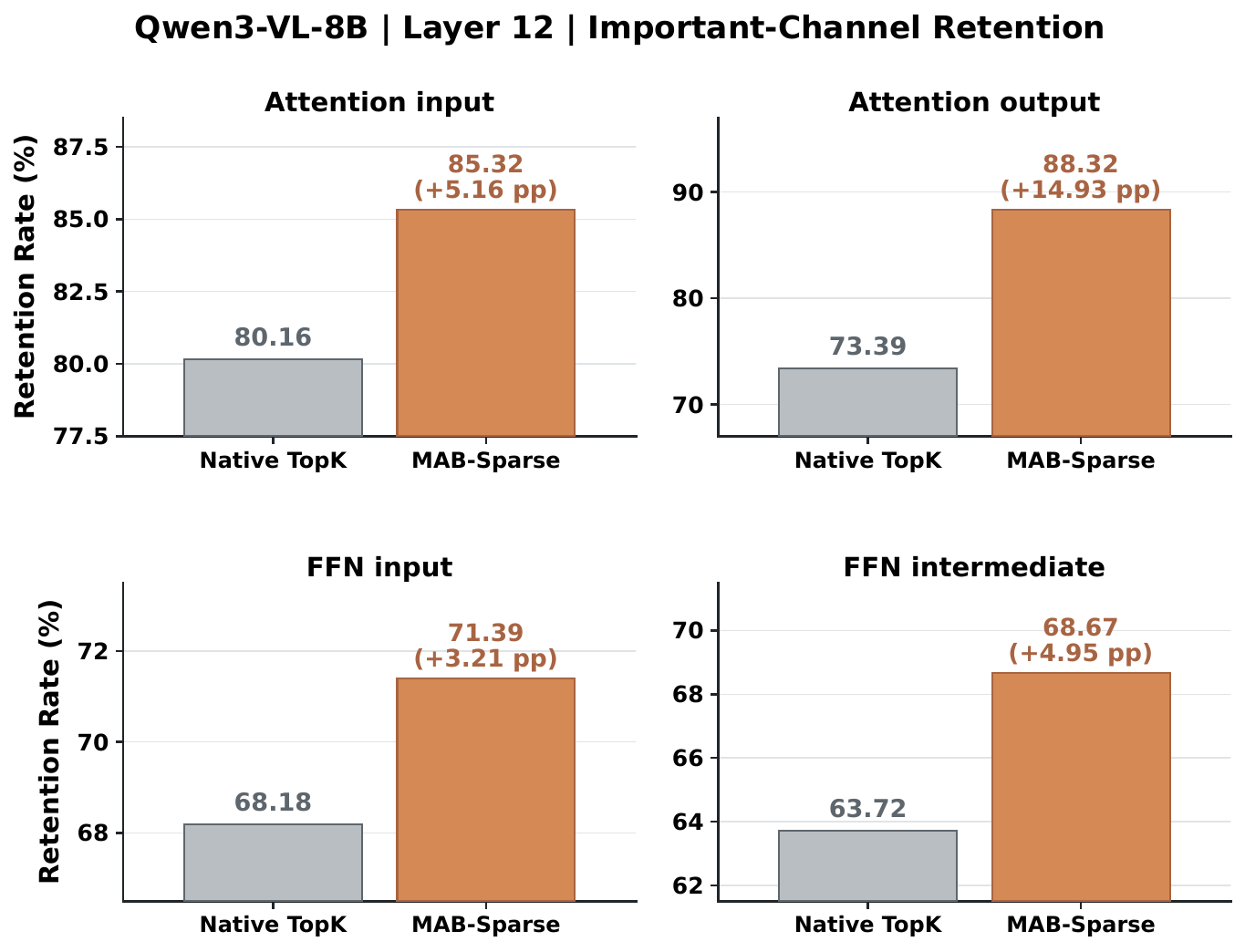} \\
        \includegraphics[width=0.328\textwidth]{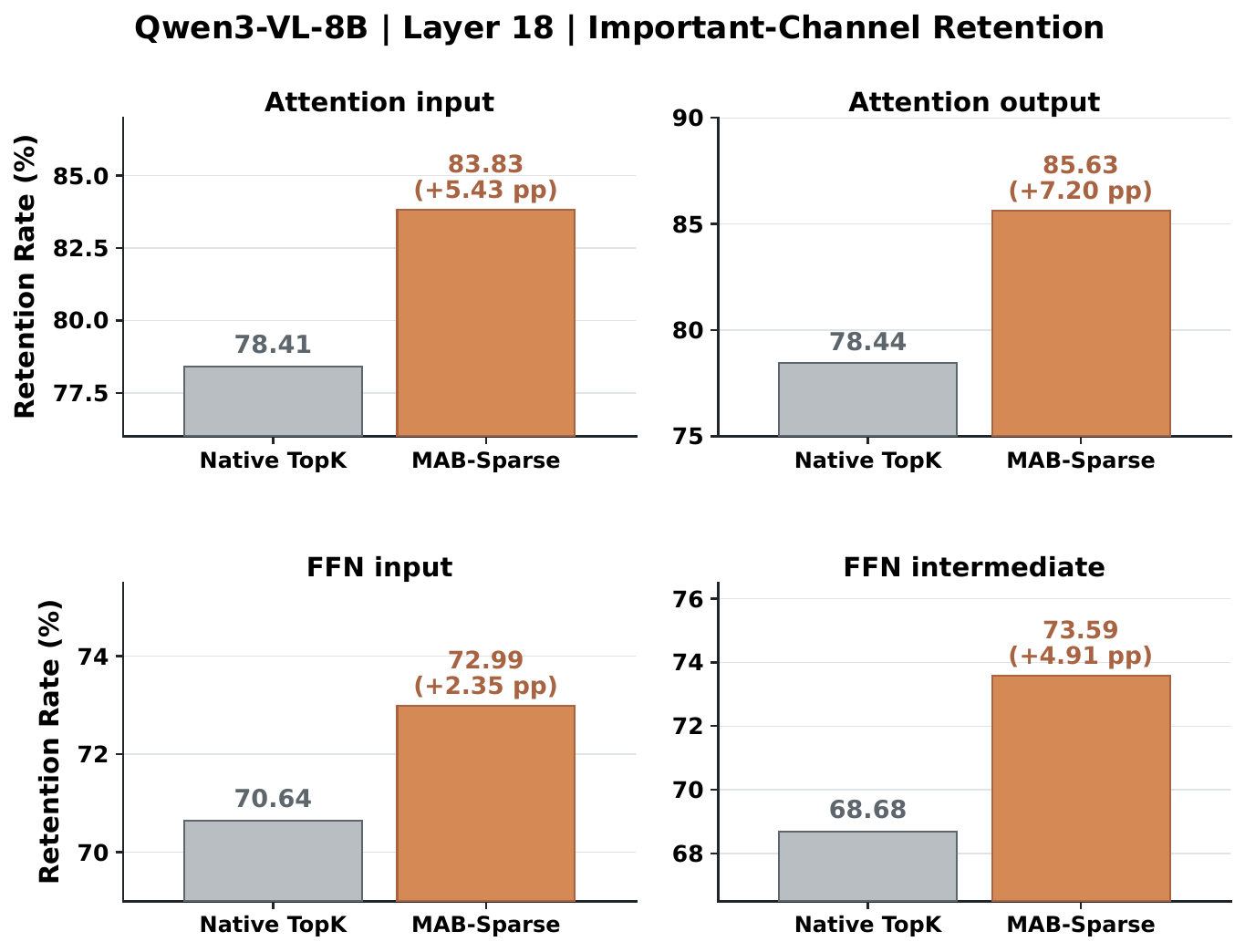} &
        \includegraphics[width=0.328\textwidth]{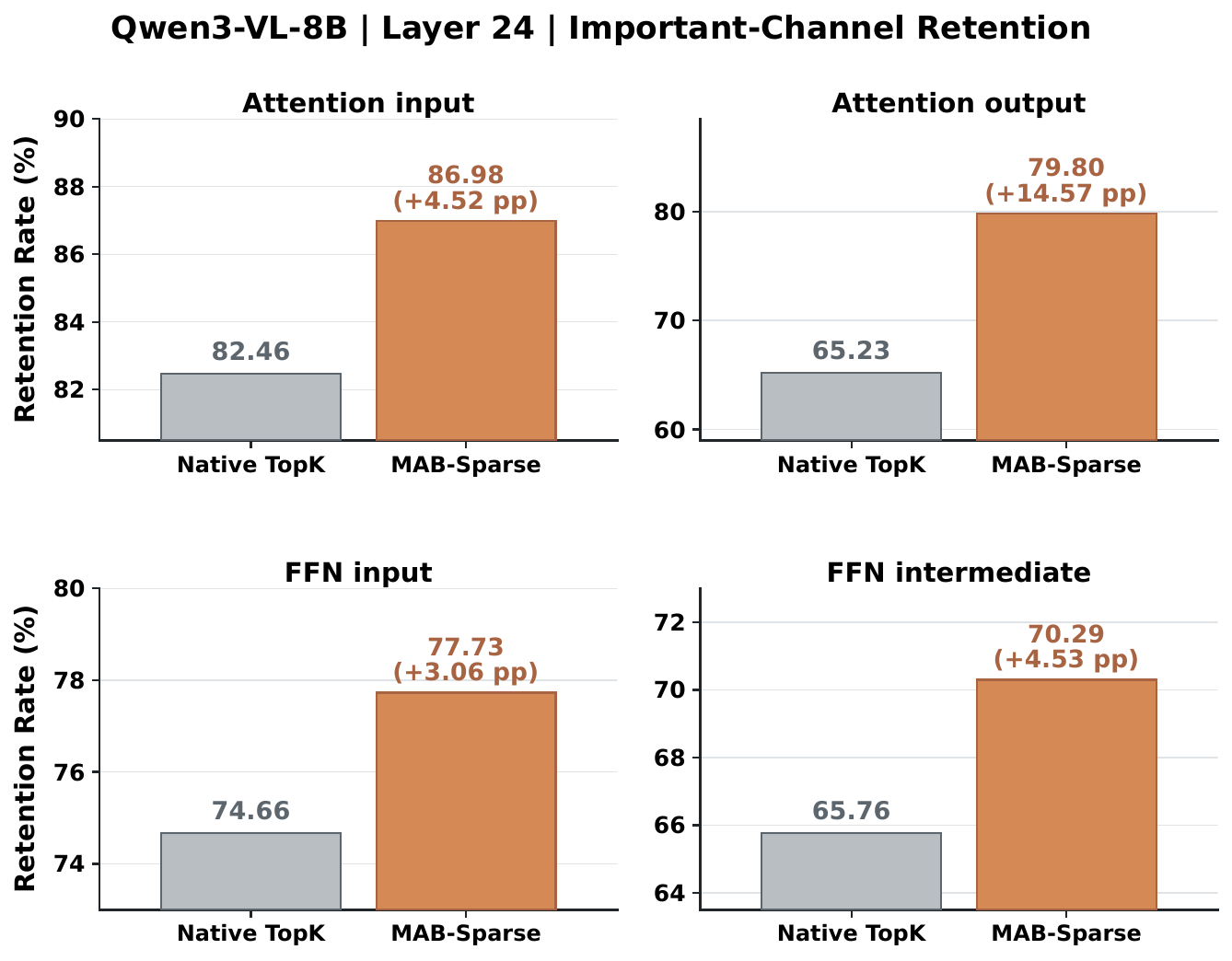} &
        \includegraphics[width=0.328\textwidth]{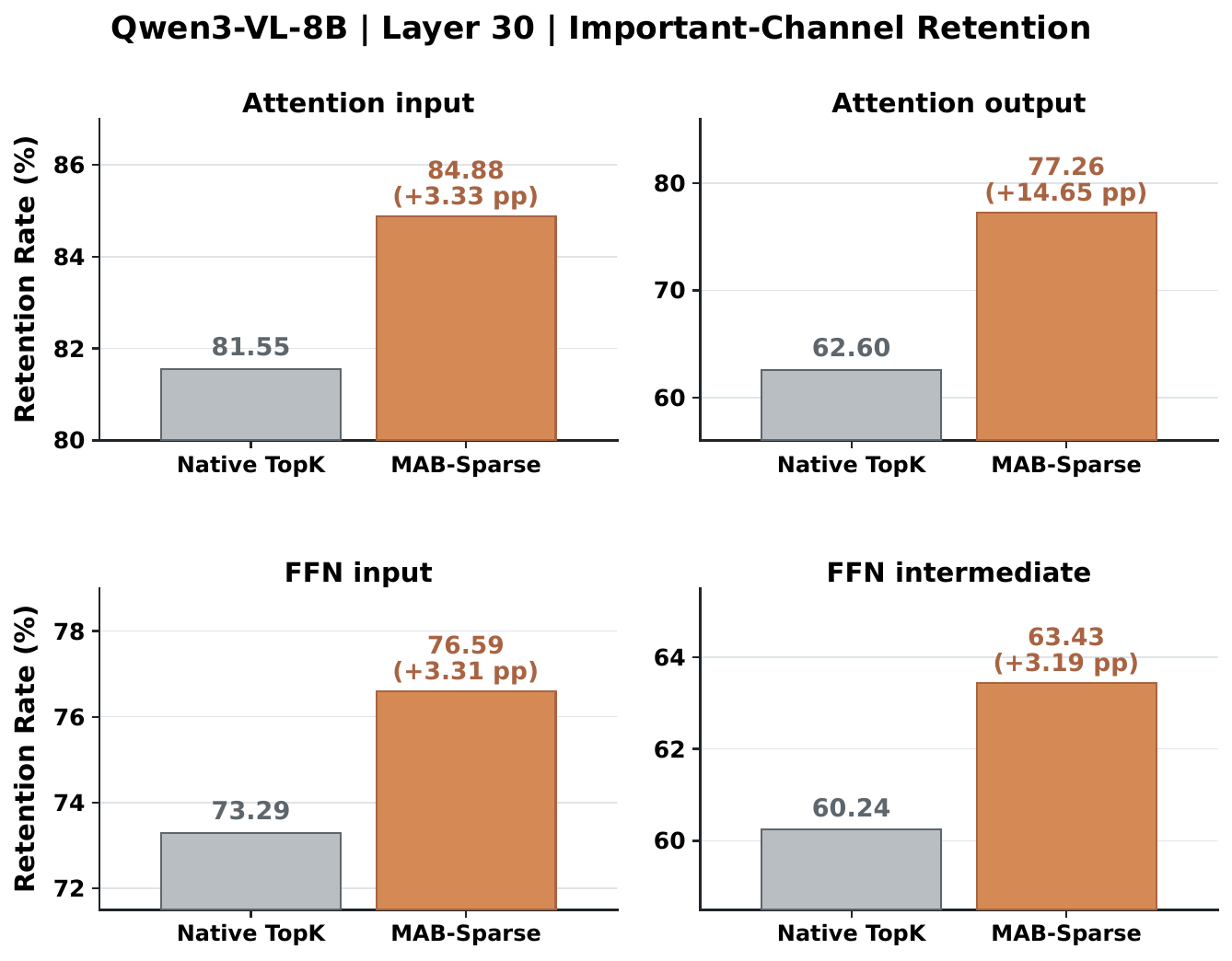}
    \end{tabular}
    \endgroup
    \caption{Layer-wise top-5\% important-channel retention on Qwen3-VL-8B-Instruct using ShareGPT4V. Results are sampled every six decoder layers. Each panel compares Native Top-$k$ in the original contiguous groups with MAB-Sparse at four activation sites under 2:4 sparsity; retention is averaged equally over text and visual tokens.}
    \label{fig:mechanism-retention-qwen}

    \begingroup
    \setlength{\tabcolsep}{1pt}
    \begin{tabular}{ccc}
        \includegraphics[width=0.328\textwidth]{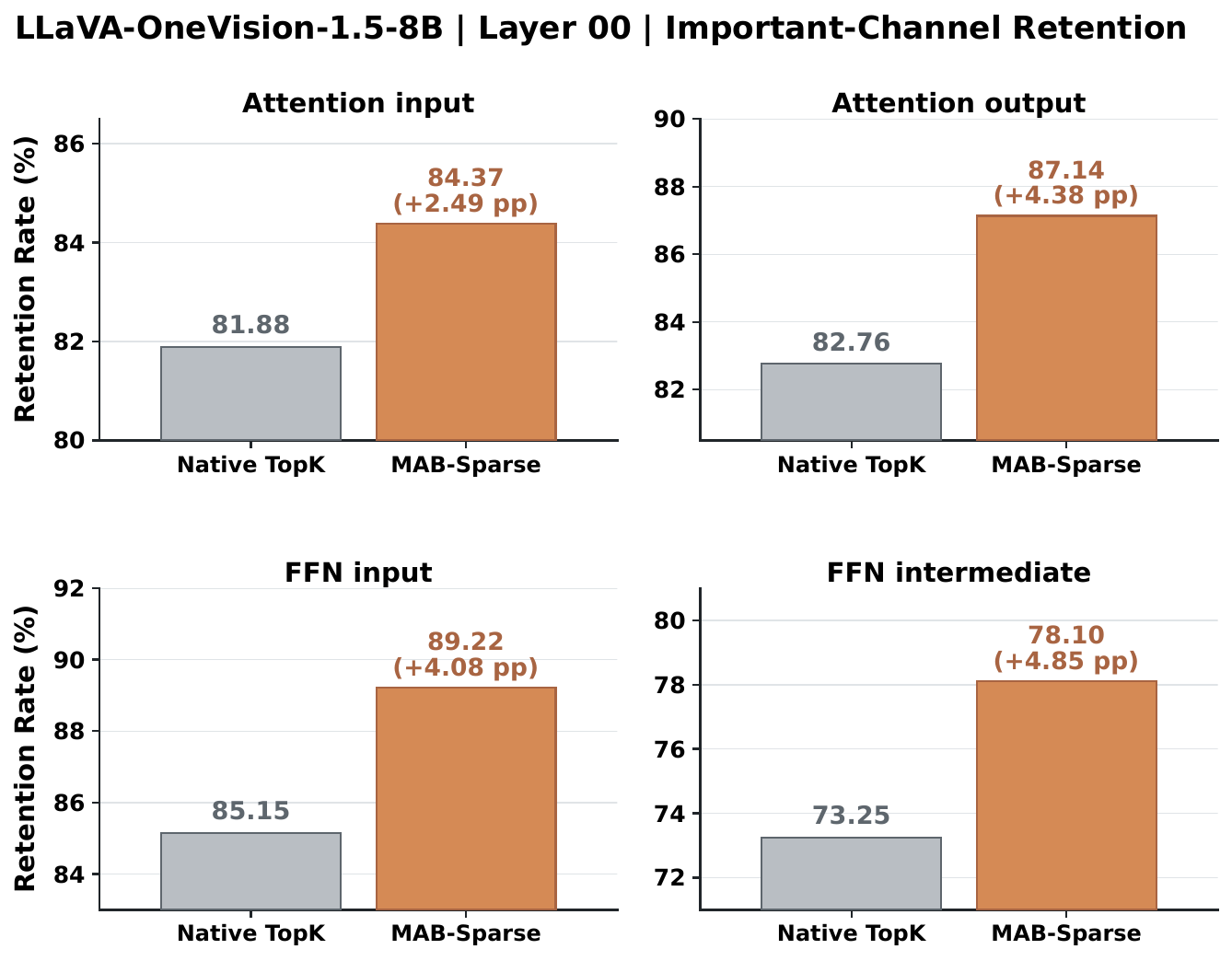} &
        \includegraphics[width=0.328\textwidth]{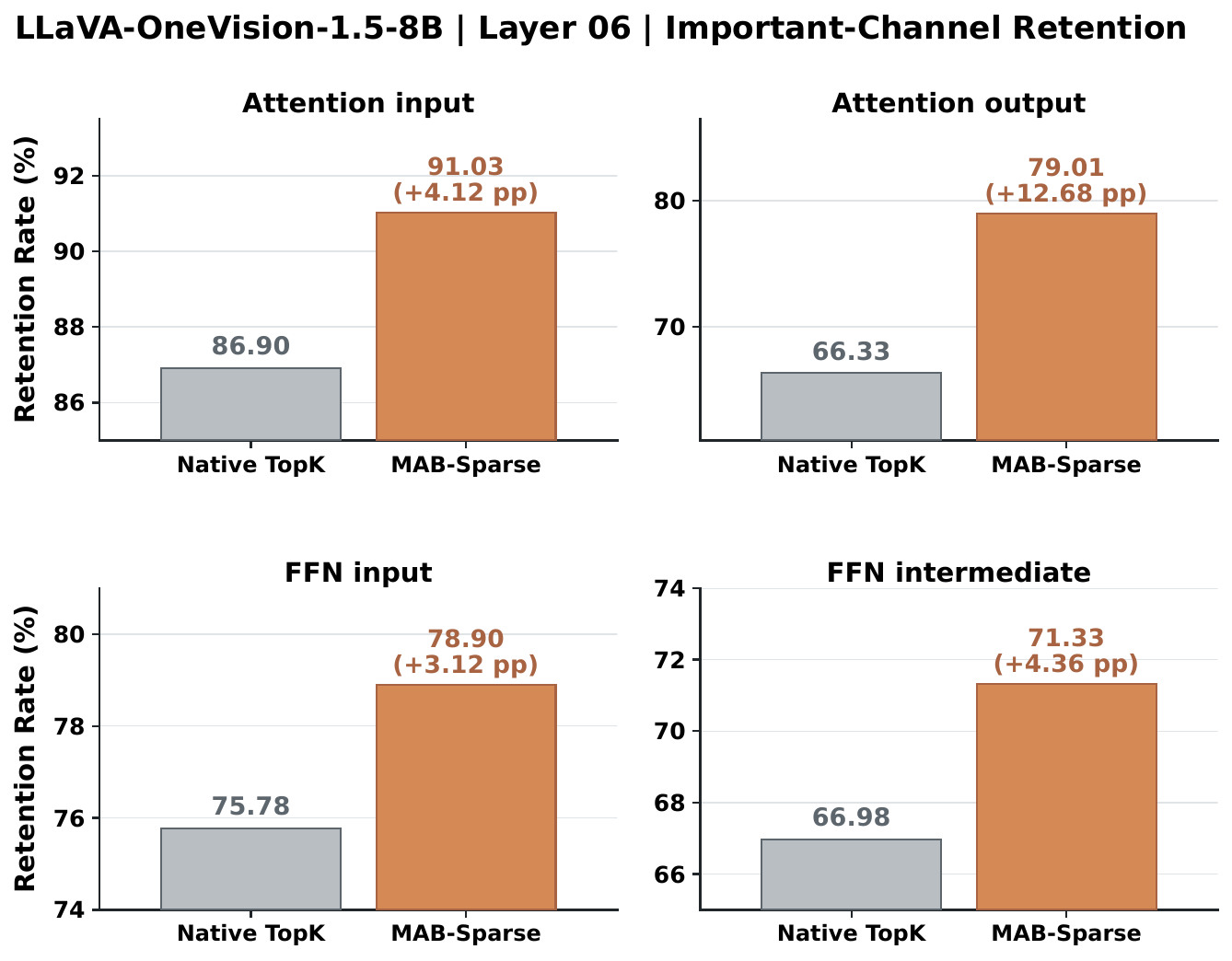} &
        \includegraphics[width=0.328\textwidth]{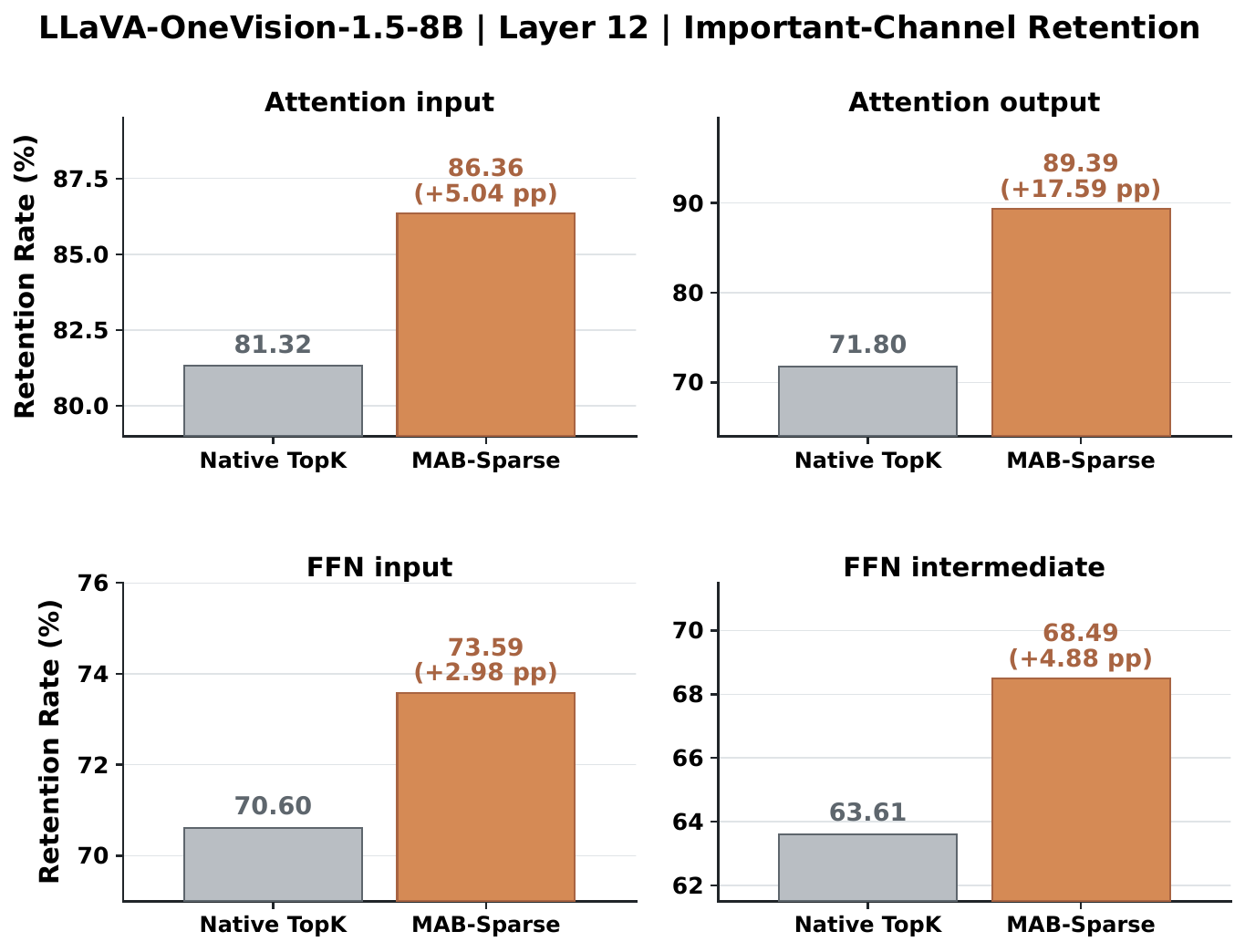} \\
        \includegraphics[width=0.328\textwidth]{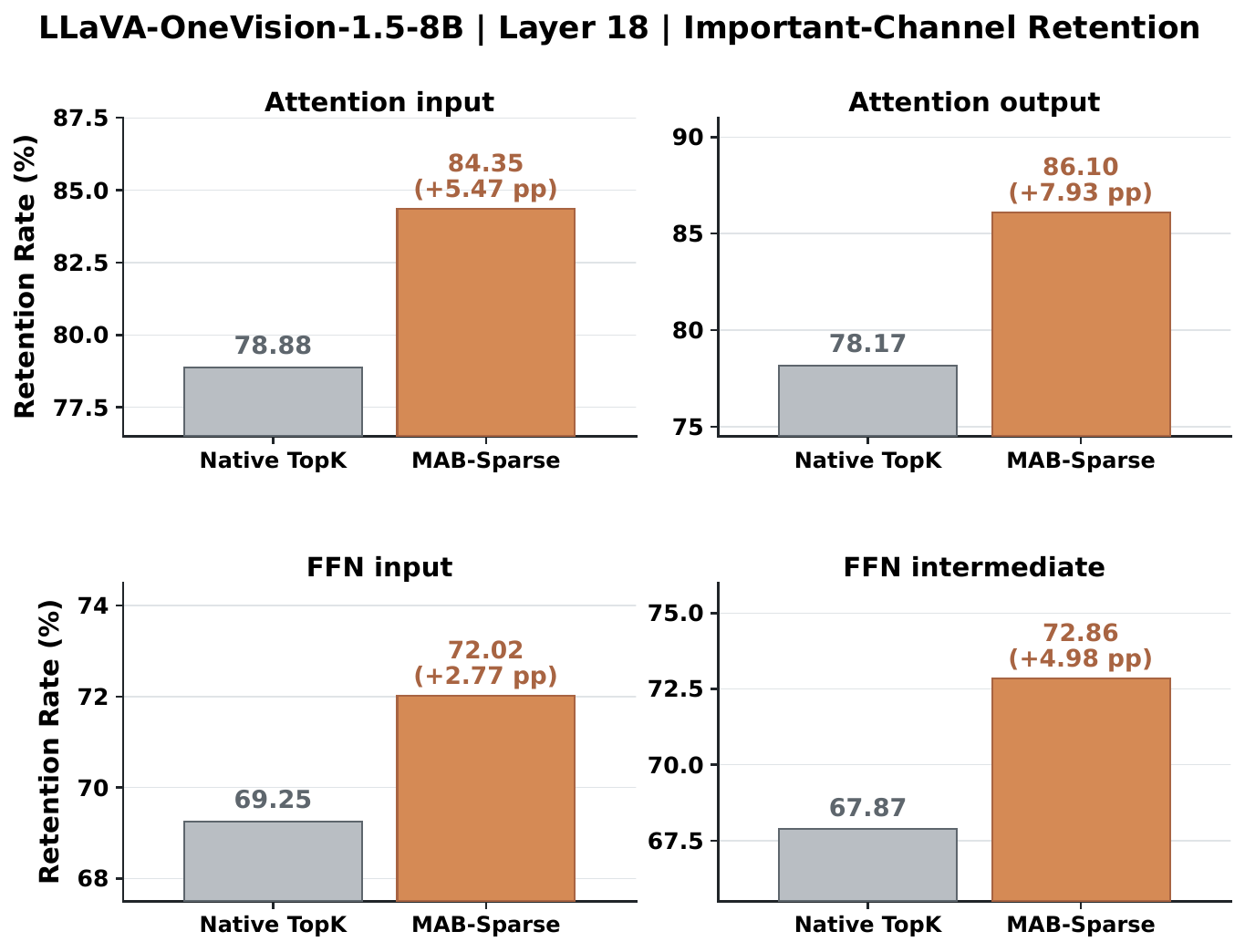} &
        \includegraphics[width=0.328\textwidth]{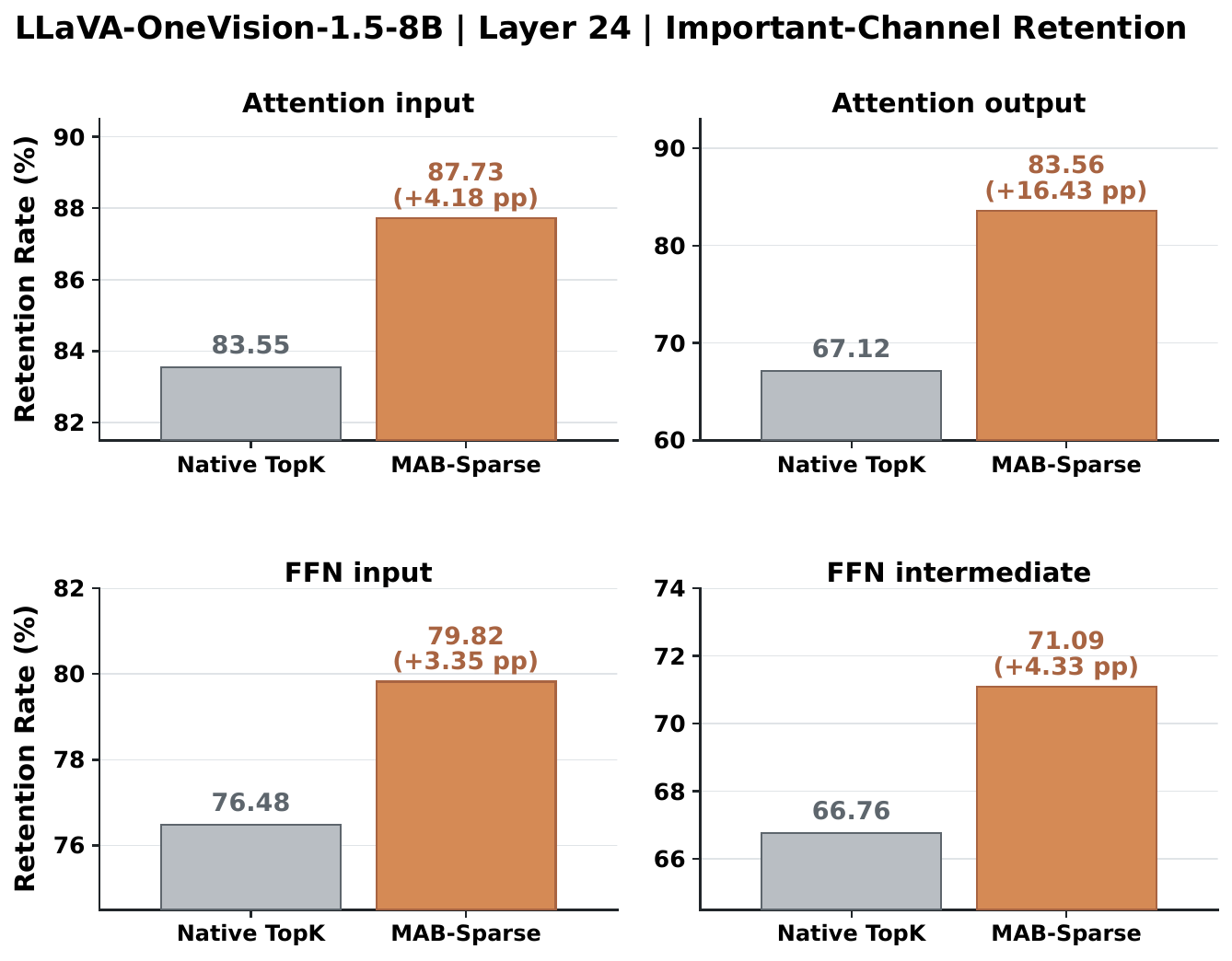} &
        \includegraphics[width=0.328\textwidth]{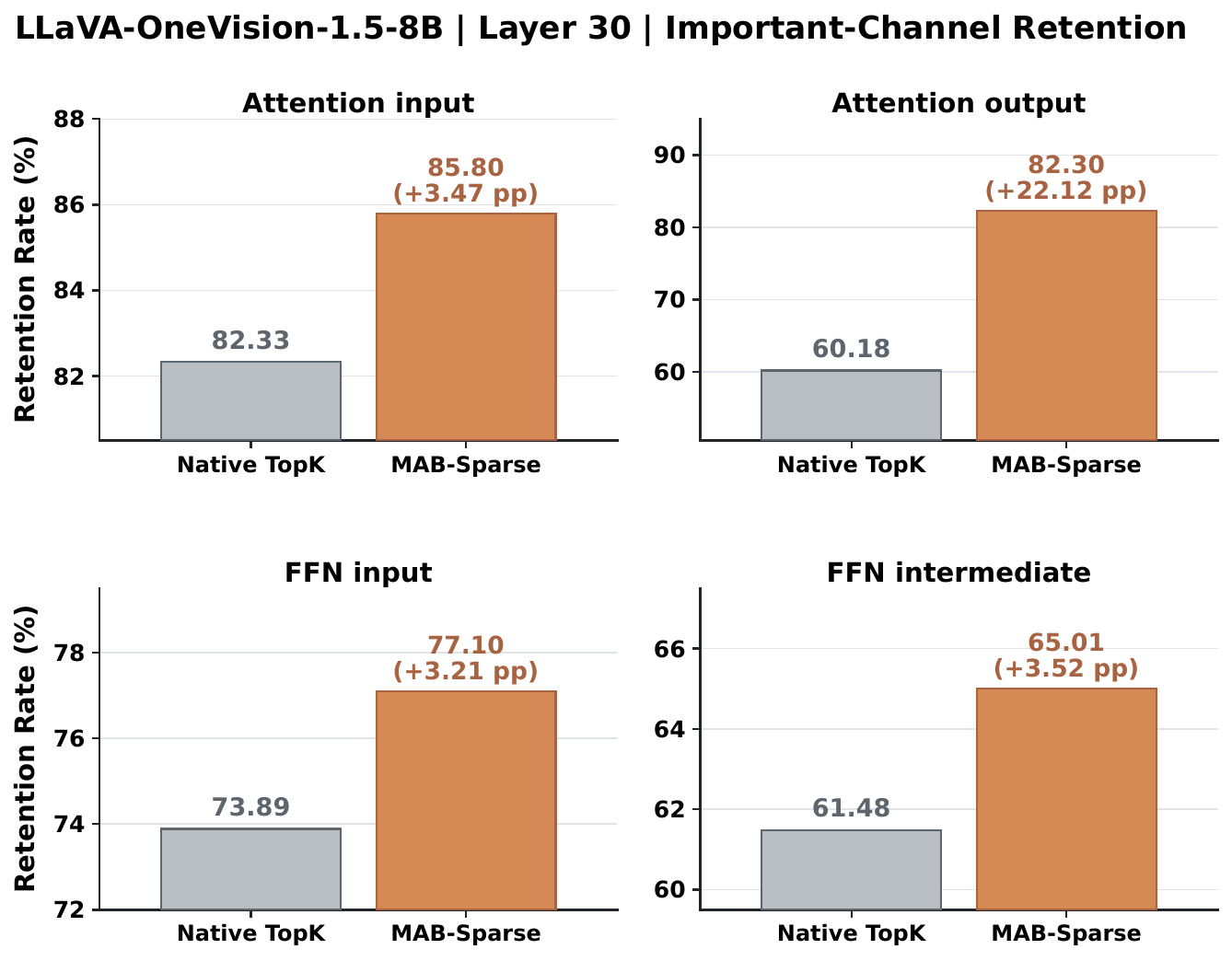}
    \end{tabular}
    \endgroup
    \caption{Layer-wise top-5\% important-channel retention on LLaVA-OneVision-1.5-8B-Instruct using ShareGPT4V. Results are sampled every six decoder layers. Each panel compares Native Top-$k$ in the original contiguous groups with MAB-Sparse at four activation sites under 2:4 sparsity; retention is averaged equally over text and visual tokens.}
    \label{fig:mechanism-retention-llava}
\end{figure*}

\begin{table*}[!t]
    \centering
    {\small
\setlength{\tabcolsep}{1mm}
\renewcommand{\arraystretch}{1.0}
\begin{tabular}{@{}ccl*{10}{c}@{}}
    \toprule
    Model & $N$:$M$ & \multicolumn{1}{c}{Method} & DocVQA & GQA & MME & MMMU & MMStar & MuirBench & POPE & TextVQA & MathVista & Avg. \\
    \midrule
    \multirow{13}{*}{\rotatebox[origin=c]{90}{Qwen3-VL-32B}}
      & -- & Dense & 96.05 & 61.42 & 2468.0 & 59.89 & 67.64 & 58.50 & 89.88 & 82.88 & 76.0 & 100.00\% \\
    \cmidrule(l){2-13}
      & \multirow{4}{*}{2:4} & Native Top-$k$ & 94.33 & 57.20 & 2357.1 & 49.78 & \underline{57.29} & 48.96 & \textbf{89.00} & \underline{77.09} & \underline{67.6} & 91.04\% \\
      & & Wanda & 93.93 & 56.82 & 2368.5 & 49.78 & 56.77 & \underline{49.96} & 88.69 & 76.96 & \underline{67.6} & 91.02\% \\
      & & Amber Pruner & \underline{94.39} & \underline{57.22} & \underline{2370.0} & \underline{51.78} & 56.03 & 49.42 & 88.74 & 76.90 & 66.0 & \underline{91.07\%} \\
      & & \textbf{MAB-Sparse} & \textbf{95.61} & \textbf{59.31} & \textbf{2377.7} & \textbf{55.44} & \textbf{60.95} & \textbf{53.54} & \underline{88.99} & \textbf{79.80} & \textbf{70.9} & \textbf{95.02\%} \\
    \cmidrule(l){2-13}
      & \multirow{4}{*}{4:8} & Native Top-$k$ & \underline{95.25} & 59.10 & \underline{2421.4} & 53.33 & 58.80 & 52.31 & 88.88 & \underline{78.10} & 70.6 & 93.88\% \\
      & & Wanda & 95.05 & 58.94 & 2412.4 & \underline{55.56} & 59.67 & 52.62 & \underline{89.11} & 78.05 & \underline{71.2} & \underline{94.51\%} \\
      & & Amber Pruner & 94.82 & \underline{59.14} & 2403.2 & 53.11 & \underline{60.00} & \underline{52.96} & 88.46 & 77.76 & 70.2 & 93.88\% \\
      & & \textbf{MAB-Sparse} & \textbf{95.98} & \textbf{59.88} & \textbf{2435.8} & \textbf{56.67} & \textbf{63.05} & \textbf{53.58} & \textbf{89.32} & \textbf{80.45} & \textbf{72.4} & \textbf{96.36\%} \\
    \cmidrule(l){2-13}
      & \multirow{4}{*}{8:16} & Native Top-$k$ & \underline{95.70} & \underline{59.95} & \underline{2428.0} & 54.00 & 61.17 & 53.23 & 89.00 & 78.76 & \textbf{72.6} & \underline{95.20\%} \\
      & & Wanda & 95.25 & 59.63 & 2388.0 & 54.33 & 60.97 & \underline{53.38} & 89.19 & 78.03 & 71.1 & 94.67\% \\
      & & Amber Pruner & 95.64 & 59.64 & 2407.0 & \underline{55.00} & \underline{61.24} & 53.00 & \underline{89.28} & \underline{78.96} & 71.3 & 95.06\% \\
      & & \textbf{MAB-Sparse} & \textbf{96.03} & \textbf{60.00} & \textbf{2441.4} & \textbf{58.33} & \textbf{63.53} & \textbf{55.00} & \textbf{89.33} & \textbf{80.64} & \underline{72.0} & \textbf{97.04\%} \\
    \bottomrule
\end{tabular}
\caption{Detailed results for Qwen3-VL-32B-Instruct across nine multimodal benchmarks. Avg. is the mean performance retention relative to Dense; bold and underlined values denote the best and second-best sparse results within each $N$:$M$ pattern.}
\label{tab:appendix-main-results-32b}
\par}
    \vspace{6pt}
    {\small
\setlength{\tabcolsep}{1mm}
\renewcommand{\arraystretch}{1.0}
\begin{tabular}{@{}ccl*{10}{c}@{}}
    \toprule
    Model & $N$:$M$ & \multicolumn{1}{c}{Method} & DocVQA & GQA & MME & MMMU & MMStar & MuirBench & POPE & TextVQA & MathVista & Avg. \\
    \midrule
    \multirow{13}{*}{\rotatebox[origin=c]{90}{Qwen3-VL-30B-A3B}}
      & -- & Dense & 95.00 & 62.46 & 2465.6 & 53.56 & 63.80 & 50.31 & 89.96 & 83.65 & 73.6 & 100.00\% \\
    \cmidrule(l){2-13}
      & \multirow{4}{*}{2:4} & Native Top-$k$ & 92.03 & \underline{57.60} & 2236.0 & 44.33 & 52.53 & 42.27 & 87.84 & 79.19 & \underline{60.8} & 89.32\% \\
      & & Wanda & \underline{92.26} & 57.55 & 2236.2 & 45.56 & \underline{53.44} & \textbf{43.62} & \textbf{88.36} & 79.68 & \underline{60.8} & \underline{90.17\%} \\
      & & Amber Pruner & 91.91 & 57.00 & \underline{2242.7} & \underline{46.44} & 53.10 & 43.12 & 87.89 & \underline{79.81} & 60.7 & 90.02\% \\
      & & \textbf{MAB-Sparse} & \textbf{93.37} & \textbf{59.21} & \textbf{2276.1} & \textbf{48.33} & \textbf{54.88} & \underline{43.15} & \underline{88.31} & \textbf{81.07} & \textbf{66.7} & \textbf{92.57\%} \\
    \cmidrule(l){2-13}
      & \multirow{4}{*}{4:8} & Native Top-$k$ & 93.30 & 59.54 & \underline{2328.2} & \underline{47.33} & 54.46 & 45.19 & \underline{88.94} & \underline{81.51} & \textbf{67.7} & 93.32\% \\
      & & Wanda & 93.30 & \underline{59.58} & 2314.0 & 46.89 & 55.64 & \underline{45.69} & 88.87 & 81.33 & 66.0 & 93.19\% \\
      & & Amber Pruner & \underline{93.60} & 59.45 & 2272.5 & 46.78 & \underline{57.46} & \textbf{45.96} & 88.72 & 81.32 & \underline{67.5} & \underline{93.58\%} \\
      & & \textbf{MAB-Sparse} & \textbf{94.34} & \textbf{60.20} & \textbf{2376.6} & \textbf{50.78} & \textbf{57.70} & 45.58 & \textbf{89.24} & \textbf{81.95} & 67.4 & \textbf{95.19\%} \\
    \cmidrule(l){2-13}
      & \multirow{4}{*}{8:16} & Native Top-$k$ & \underline{94.06} & 60.15 & \textbf{2393.7} & 48.11 & \underline{56.59} & \textbf{47.04} & \textbf{89.49} & 81.58 & 68.3 & \underline{94.92\%} \\
      & & Wanda & 93.68 & 60.31 & 2368.8 & \underline{48.78} & 55.48 & \textbf{47.04} & \underline{89.40} & 81.56 & 67.9 & 94.66\% \\
      & & Amber Pruner & 93.68 & \underline{60.49} & 2366.7 & 48.44 & 54.65 & \underline{46.54} & 88.97 & \underline{81.98} & \underline{68.7} & 94.48\% \\
      & & \textbf{MAB-Sparse} & \textbf{94.44} & \textbf{60.89} & \underline{2390.4} & \textbf{52.33} & \textbf{57.96} & 46.12 & 89.36 & \textbf{82.55} & \textbf{68.9} & \textbf{96.19\%} \\
    \bottomrule
\end{tabular}
\caption{Detailed results for Qwen3-VL-30B-A3B-Instruct across nine multimodal benchmarks. Avg. is the mean performance retention relative to Dense; bold and underlined values denote the best and second-best sparse results within each $N$:$M$ pattern.}
\label{tab:appendix-main-results-moe}
\par}
\end{table*}

We empirically test whether MAB-Sparse works through the mechanism motivated by
our observations: distributing important channels across local groups should
reduce their competition for a fixed sparsity budget and thereby increase their
retention. We compare MAB-Sparse with Native Top-$k$ under 2:4 sparsity on
Qwen3-VL-8B-Instruct and LLaVA-OneVision-1.5-8B-Instruct using 2,048
ShareGPT4V samples. Following the four-fold protocol in
Equation~\ref{eq:appendix-channel-retention}, the samples used to identify the
top-5\% modality-specific important channels are disjoint from those used to
measure retention. Text and visual retention are weighted equally, and the
same online weight-aware Top-2 rule is used for both grouping schemes.

Figures~\ref{fig:mechanism-retention-qwen}
and~\ref{fig:mechanism-retention-llava} show results sampled every six decoder
layers. Over the complete 36-layer measurements, MAB-Sparse retains more
important channels than Native Top-$k$ at every layer and site in both models.
Averaged across layers and sites, retention increases from 73.03\% to 79.13\%
on Qwen3-VL-8B and from 74.11\% to 81.18\% on LLaVA-OneVision-1.5-8B,
corresponding to gains of 6.10 and 7.07 percentage points. Since the sparsity
budget and online selection rule are unchanged, these gains show that MCR and
HBG reduce collisions among important channels by redistributing them across
local groups. This result directly supports the competition explanation behind
our initial observation and explains why MAB-Sparse better preserves model
accuracy.

The improvement is consistent with the role of both grouping modules. Across
the three MCR sites, average retention rises by $3.18$--$4.93$ points on
Qwen3-VL-8B and $3.24$--$4.87$ points on LLaVA-OneVision-1.5-8B. At Attention
Output, HBG yields larger gains of $11.83$ and $15.94$ points, respectively.
Because these measurements use held-out tokens and an identical online Top-2
rule, they isolate balanced grouping as the source of the retention gains
rather than a change in sparsity or selection budget.

\section{Additional Experiments}
\label{app:additional-experiments}

\subsection{Detailed Results on Large Models}
\label{app:detailed-large-model-results}

Tables~\ref{tab:appendix-main-results-32b}
and~\ref{tab:appendix-main-results-moe} provide the per-benchmark results behind
the aggregate large-model results in the main paper. We report each task's
original metric, while Avg. averages the performance retention relative to the
corresponding dense score over all nine benchmarks. All methods use the same
calibration and evaluation settings as the main experiments.

\noindent\textbf{Dense 32B model.}
MAB-Sparse achieves $95.02\%$, $96.36\%$, and $97.04\%$ average retention
under 2:4, 4:8, and 8:16 sparsity, exceeding the strongest baseline by $3.95$,
$1.85$, and $1.84$ percentage points, respectively. The advantage is largest
under the restrictive 2:4 budget: compared with the best competing result on
each task, MAB-Sparse improves MMMU, MMStar, MuirBench, and MathVista by
$3.66$, $3.66$, $3.58$, and $3.30$ points. It further ranks first on every
benchmark under 4:8 and on eight of nine benchmarks under 8:16, showing that
the gains extend across perception and reasoning tasks at larger dense scale.

\noindent\textbf{MoE model.}
On Qwen3-VL-30B-A3B~\cite{bai2025qwen3}, MAB-Sparse retains $92.57\%$, $95.19\%$, and $96.19\%$
of dense performance, outperforming the strongest baseline by $2.40$, $1.61$,
and $1.27$ points across the three sparsity patterns. Under 2:4 sparsity, the
gains include $5.9$ points on MathVista, $33.4$ points on MME, and $1.89$
points on MMMU relative to the strongest alternative. The remaining tasks stay
close to the best baseline, while the consistent average improvements show that
balanced activation grouping also transfers to an expert-routed architecture.

\setcounter{topnumber}{1}
\begin{table}[t]
    \centering
    \small
\setlength{\tabcolsep}{2.0pt}
\renewcommand{\arraystretch}{0.95}
\begin{tabular*}{\columnwidth}{@{\extracolsep{\fill}}lcrrrrr@{}}
    \toprule
    \multirow{2}{*}{Task} & \multirow{2}{*}{Batch}
        & \multicolumn{2}{c}{Speedup}
        & \multicolumn{3}{c}{Score (\%)} \\
    \cmidrule(lr){3-4}\cmidrule(l){5-7}
        & & Dec.-prefill & TTFT & Dense & Ref. & CUDA \\
    \midrule
    \multirow{5}{*}{GQA}
        & 1  & $\times 1.05$ & $\times 1.00$ & 61.62 & 56.58 & 56.64 \\
        & 2  & $\times 1.28$ & $\times 1.10$ & 61.54 & 57.11 & 57.04 \\
        & 4  & $\times 1.46$ & $\times 1.24$ & 61.63 & 56.62 & 56.50 \\
        & 8  & $\times 1.58$ & $\times 1.36$ & 61.70 & 56.66 & 56.46 \\
        & 16 & $\times 1.61$ & $\times 1.39$ & 61.72 & 56.60 & 56.37 \\
    \cmidrule(lr){1-7}
    \multirow{5}{*}{POPE}
        & 1  & $\times 1.04$ & $\times 1.01$ & 88.80 & 87.91 & 87.82 \\
        & 2  & $\times 1.36$ & $\times 1.26$ & 88.79 & 88.12 & 88.04 \\
        & 4  & $\times 1.47$ & $\times 1.22$ & 88.82 & 87.99 & 87.92 \\
        & 8  & $\times 1.59$ & $\times 1.37$ & 88.81 & 88.06 & 88.01 \\
        & 16 & $\times 1.62$ & $\times 1.38$ & 88.92 & 88.07 & 88.28 \\
    \bottomrule
\end{tabular*}
\caption{Full-dataset speed and task performance of 2:4 MAB-Sparse on Qwen3-VL-8B-Instruct. Ref. uses dense GEMM for the same sparse selections; CUDA uses our packing kernel and CUTLASS sparse GEMM. Dec.-prefill denotes decoder-prefill.}
\label{tab:appendix-full-dataset-speed-accuracy}

\end{table}

\subsection{Detailed Experimental Settings}
\label{app:detailed-experimental-settings}

\noindent\textbf{MoE adaptation.}
For Qwen3-VL-30B-A3B-Instruct, MCR at Attention Input and HBG at Attention
Output are identical to those used for dense models. In each MoE block, the
router receives the original dense FFN Input and all routing decisions remain
dense. Activation sparsity is introduced only after routing: for every selected
expert, MCR first sparsifies the routed Gate/Up input, the expert computes its
fused Gate/Up projections and SwiGLU activation, and MCR then sparsifies the FFN
Intermediate before the Down projection. The resulting expert outputs are
multiplied by their routing weights and accumulated at the corresponding token
positions. Thus, routing behavior and expert composition are preserved while
the same four activation--projection interfaces as in the dense models are
sparsified.

\begin{table}[t]
    \centering
    \small
\setlength{\tabcolsep}{1.8pt}
\renewcommand{\arraystretch}{0.95}
\begin{tabular*}{\columnwidth}{@{\extracolsep{\fill}}c*{6}{r}@{}}
    \toprule
    \multirow{2}{*}{Length}
        & \multicolumn{3}{c}{Decoder-prefill}
        & \multicolumn{3}{c}{TTFT} \\
    \cmidrule(lr){2-4}\cmidrule(l){5-7}
        & Dense & CUDA & Speedup & Dense & CUDA & Speedup \\
    \midrule
    512 & 67.2   & 53.5  & $\times 1.25$ & 89.0   & 77.4  & $\times 1.15$ \\
    1K  & 114.8  & 82.3  & $\times 1.40$ & 136.3  & 99.3  & $\times 1.37$ \\
    2K  & 222.3  & 139.9 & $\times 1.59$ & 244.2  & 163.9 & $\times 1.49$ \\
    4K  & 486.0  & 306.1 & $\times 1.59$ & 509.7  & 331.2 & $\times 1.54$ \\
    8K  & 1051.0 & 686.5 & $\times 1.53$ & 1077.7 & 713.5 & $\times 1.51$ \\
    \bottomrule
\end{tabular*}
\caption{Batch-1 latency of Dense and CUDA-accelerated 2:4 MAB-Sparse on Qwen3-VL-8B-Instruct. Latencies are in milliseconds; each input contains 144 visual tokens.}
\label{tab:appendix-batch1-long-sequence-speedup}

\end{table}

For each MoE activation site, all experts within one decoder layer share a
site-specific MCR permutation and online sensitivity vector. During calibration,
every routed token--expert pair contributes to layer-level activation statistics
before routing-weight multiplication, while text and visual statistics remain separate. For a layer
with $E$ experts, hidden size $D$, and expert intermediate size $D_e$, we stack
the fused Gate/Up weights into
$\overline{\mathbf W}_{gu}\in\mathbb{R}^{2ED_e\times D}$ and the Down weights
into $\overline{\mathbf W}_{d}\in\mathbb{R}^{ED\times D_e}$. Their column
norms aggregate sensitivity across all experts and are used in the same
modality-aware importance, least-loaded assignment, and online scoring defined
for MCR. This layer-shared construction lets every routed expert reuse one
mapping while accounting for the weights and routed activations of the full
expert set.

\noindent\textbf{Baseline implementations.}
Native Top-$k$, Wanda~\cite{sun2024simple}, and Amber Pruner~\cite{an2025amber}
are evaluated at the same four activation sites and with the same N:M patterns
as MAB-Sparse. All three retain the original contiguous $M$-channel groups,
apply token-dependent local Top-$N$ selection during decoder prefill, and leave
decoding dense; neither MCR nor HBG is used. For site $s$, let
$\mathcal{W}_s$ contain its consumer matrices (Q/K/V, Gate/Up, Output, or Down).
Their scores are
\begin{equation}
\begin{aligned}
S_{t,c}^{\mathrm{Native}} &= |X^s_{t,c}|,\\
S_{t,c}^{\mathrm{Wanda}} &= |X^s_{t,c}|\,\Gamma^{\mathrm{W}}_{s,c},
& \eta_c^{\mathrm{W}}(W)&=\lVert W_{:,c}\rVert_2,\\
S_{t,c}^{\mathrm{Amber}} &= |X^s_{t,c}|\,\Gamma^{\mathrm{A}}_{s,c},
& \eta_c^{\mathrm{A}}(W)&=\lVert \widetilde W_{:,c}\rVert_2,
\end{aligned}
\label{eq:appendix-baseline-scores}
\end{equation}
where $\widetilde W$ is obtained by clipping all entries of $W$ to its global
$0.5$th and $99.5$th percentiles and then standardizing the clipped matrix by
its global mean and standard deviation. At shared-input sites, we mean-normalize
each consumer coefficient before aggregation,
$\Gamma^b_{s,c}=\sum_{W\in\mathcal{W}_s}
\operatorname{Norm}(\boldsymbol{\eta}^{b}(W))_c$ for
$b\in\{\mathrm{W},\mathrm{A}\}$; a single consumer uses its own coefficient.
Coefficients are rescaled by their minimum positive value for numerical
conditioning, which leaves every local ranking unchanged. Native Top-$k$ uses
$k=N$ and requires no weight coefficient. Our Wanda adaptation applies its
weight-aware metric to dynamic activation selection, and our Amber Pruner
implementation applies its robust coefficient at every matched activation site
without layer skipping. For MoE FFNs, the stacked expert matrices above are
also used to obtain the Wanda and Amber coefficients.

\subsection{Additional Speedup Results}
\label{app:additional-speedup-results}

\noindent\textbf{Full-dataset speed and task performance.}
We evaluate Qwen3-VL-8B-Instruct in BF16 on one NVIDIA RTX 4090 using the full
GQA~\cite{hudson2019gqa} and POPE~\cite{li2023evaluating} evaluation sets, 2:4
MAB-Sparse, and batch sizes from 1 to 16.
Besides Dense and the CUDA implementation used for timing, we run a reference
implementation that applies the identical mappings and dynamic selection but
uses dense GEMM, allowing us to isolate numerical differences introduced by
packing and sparse GEMM. Table~\ref{tab:appendix-full-dataset-speed-accuracy}
reports decoder-prefill and TTFT speedups together with the corresponding task
scores. Across all batch sizes, CUDA differs from the reference by at most
$0.23$ points while retaining the speedups reported in the main paper,
confirming that the accelerated path closely reproduces the reference behavior.

\noindent\textbf{Batch-1 long-sequence speedup.}
Under the same model, hardware, precision, and kernel settings, we use one fixed
single-image TextVQA~\cite{singh2019towards} prompt and vary only its text length to construct exact
decoder inputs from 512 to 8,192 tokens, with 144 visual tokens held fixed. We
report mean latency over 20 runs after five warm-up iterations.
Table~\ref{tab:appendix-batch1-long-sequence-speedup} shows that decoder-prefill
speedup reaches $1.59\times$ at 2K--4K tokens and remains $1.53\times$ at 8K;
the corresponding TTFT speedup reaches $1.51\times$ at 8K. These results show
that MAB-Sparse provides substantial acceleration for long multimodal inputs
even at batch size 1.

\subsection{Additional Ablation Results}
\label{app:additional-ablation-results}

Unless stated otherwise, all experiments use Qwen3-VL-8B-Instruct, 2,048
ShareGPT4V calibration samples, and the same evaluation settings as the main
paper. We report GQA, POPE, TextVQA, and MMStar~\cite{chen2024we} under all three evaluated
sparsity patterns.

\noindent\textbf{Importance-guided versus random reordering.}
We extend the random-reordering comparison from 2:4 to 4:8 and 8:16, retaining
three random seeds for every task and pattern. As shown in
Table~\ref{tab:appendix-random-reordering-full}, Random improves over Native
Top-$k$ by $0.08$, $0.43$, and $0.31$ points on average under 2:4, 4:8, and
8:16, respectively, but its gains are inconsistent across tasks. MAB-Sparse
further exceeds Random by $2.01$, $1.08$, and $0.60$ points, showing that
dispersion alone can partially reduce local competition, whereas
importance-guided balancing provides more reliable groups.

\makeatletter
\setlength{\@fptop}{0pt}
\makeatother
\begin{table}[t]
    \centering
    \small
\setlength{\tabcolsep}{3.0pt}
\renewcommand{\arraystretch}{0.95}
\begin{tabular*}{\columnwidth}{@{\extracolsep{\fill}}c l c c c@{}}
    \toprule
    $N$:$M$ & Task & Native Top-$k$ & Random & MAB-Sparse \\
    \midrule
    \multirow{4}{*}{2:4}
        & GQA     & 54.99 & $55.20 \pm 0.28$ & \textbf{56.85} \\
        & POPE    & 87.61 & $87.81 \pm 0.35$ & \textbf{88.24} \\
        & TextVQA & 76.82 & $77.03 \pm 0.14$ & \textbf{78.28} \\
        & MMStar  & 48.95 & $48.63 \pm 1.95$ & \textbf{53.35} \\
    \cmidrule(lr){1-5}
    \multirow{4}{*}{4:8}
        & GQA     & 57.73 & $58.22 \pm 0.35$ & \textbf{58.42} \\
        & POPE    & 88.18 & $88.15 \pm 0.29$ & \textbf{88.49} \\
        & TextVQA & 78.79 & $78.66 \pm 0.41$ & \textbf{79.49} \\
        & MMStar  & 51.55 & $52.94 \pm 1.02$ & \textbf{55.90} \\
    \cmidrule(lr){1-5}
    \multirow{4}{*}{8:16}
        & GQA     & 59.07 & $58.82 \pm 0.25$ & \textbf{59.16} \\
        & POPE    & 88.07 & $88.19 \pm 0.16$ & \textbf{88.86} \\
        & TextVQA & 78.85 & $79.30 \pm 0.21$ & \textbf{79.70} \\
        & MMStar  & 54.72 & $55.63 \pm 0.76$ & \textbf{56.61} \\
    \bottomrule
\end{tabular*}
\caption{Native, random, and importance-guided reordering on Qwen3-VL-8B. Random reports mean $\pm$ std over three seeds.}
\label{tab:appendix-random-reordering-full}

\end{table}

\noindent\textbf{Modality-aware importance across sparsity patterns.}
We compare separate text--visual statistics with pooled, text-only, and
visual-only estimates. Across the three sparsity patterns in
Table~\ref{tab:appendix-modality-awareness-full}, MAB-Sparse improves over
Pooled, Text-only, and Visual-only by $0.86$, $0.58$, and $0.83$ points on
average, respectively. It matches or exceeds Pooled and Text-only on every
task, and exceeds Visual-only except on MMStar under 8:16, supporting separate
statistics for both modalities across different local group sizes.

\begin{table}[t]
    \centering
    \small
\setlength{\tabcolsep}{2.2pt}
\renewcommand{\arraystretch}{0.95}
\begin{tabular*}{\columnwidth}{@{\extracolsep{\fill}}c l c c c c@{}}
    \toprule
    $N$:$M$ & Task & Pooled & Text-only & Visual-only & MAB-Sparse \\
    \midrule
    \multirow{4}{*}{2:4}
        & GQA     & 56.30 & 56.38 & 56.50 & \textbf{56.85} \\
        & POPE    & 87.86 & 88.03 & 87.10 & \textbf{88.24} \\
        & TextVQA & 78.06 & 77.49 & 77.69 & \textbf{78.28} \\
        & MMStar  & 48.99 & 52.85 & 50.28 & \textbf{53.35} \\
    \cmidrule(lr){1-6}
    \multirow{4}{*}{4:8}
        & GQA     & \textbf{58.42} & 58.22 & 58.07 & \textbf{58.42} \\
        & POPE    & 88.09 & 88.48 & 87.89 & \textbf{88.49} \\
        & TextVQA & 78.74 & 78.47 & 78.50 & \textbf{79.49} \\
        & MMStar  & 54.22 & 53.96 & 54.14 & \textbf{55.90} \\
    \cmidrule(lr){1-6}
    \multirow{4}{*}{8:16}
        & GQA     & 58.92 & 58.88 & 58.95 & \textbf{59.16} \\
        & POPE    & 88.44 & 88.52 & 88.13 & \textbf{88.86} \\
        & TextVQA & 79.63 & 79.15 & 79.45 & \textbf{79.70} \\
        & MMStar  & 55.38 & 55.97 & \textbf{56.72} & 56.61 \\
    \bottomrule
\end{tabular*}
\caption{Modality-aware importance ablation on Qwen3-VL-8B across sparsity patterns. Pooled combines text and visual calibration tokens.}
\label{tab:appendix-modality-awareness-full}

    \medskip
    \small
\setlength{\tabcolsep}{4.0pt}
\renewcommand{\arraystretch}{0.95}
\begin{tabular*}{\columnwidth}{@{\extracolsep{\fill}}c l c c@{}}
    \toprule
    $N$:$M$ & Task & Activation-only & Weight-aware \\
    \midrule
    \multirow{4}{*}{2:4}
        & GQA     & 56.50 & \textbf{56.85} \\
        & POPE    & 87.74 & \textbf{88.24} \\
        & TextVQA & 78.12 & \textbf{78.28} \\
        & MMStar  & 49.94 & \textbf{53.35} \\
    \cmidrule(lr){1-4}
    \multirow{4}{*}{4:8}
        & GQA     & 58.21 & \textbf{58.42} \\
        & POPE    & 88.16 & \textbf{88.49} \\
        & TextVQA & 78.72 & \textbf{79.49} \\
        & MMStar  & 54.79 & \textbf{55.90} \\
    \cmidrule(lr){1-4}
    \multirow{4}{*}{8:16}
        & GQA     & 58.88 & \textbf{59.16} \\
        & POPE    & 88.57 & \textbf{88.86} \\
        & TextVQA & 79.07 & \textbf{79.70} \\
        & MMStar  & 54.58 & \textbf{56.61} \\
    \bottomrule
\end{tabular*}
\caption{Weight-sensitivity ablation on Qwen3-VL-8B. Weight-aware scoring is used in both offline importance estimation and online selection.}
\label{tab:appendix-weight-sensitivity-full}

\end{table}

\noindent\textbf{Weight sensitivity across sparsity patterns.}
We replace weight-aware scoring in both offline importance estimation and
online Top-$N$ selection with activation magnitude alone. As shown in
Table~\ref{tab:appendix-weight-sensitivity-full}, weight-aware scoring improves
every evaluated task, with average gains of $1.10$, $0.60$, and $0.81$ points
under 2:4, 4:8, and 8:16, respectively. The consistent advantage confirms that
activation magnitude alone does not fully capture a channel's downstream
effect, even when the local sparsity budget is relaxed.

\section{Models and Datasets}
\label{app:models-and-datasets}

\subsection{Models}
\label{app:models}

We evaluate four instruction-tuned MLLMs that cover two model families, dense
decoders at different scales, and an expert-routed decoder. All checkpoints are
used without retraining or parameter updates. MAB-Sparse is applied only to the
four decoder activation sites during prefill; the vision encoder, multimodal
connector, and autoregressive decoding remain dense.

\noindent\textbf{LLaVA-OneVision-1.5-8B-Instruct.}
This checkpoint~\cite{an2025llava} represents the LLaVA family and couples a
separately pretrained vision tower and multimodal connector with a dense
autoregressive decoder. It provides a distinct multimodal architecture at the
8B scale for testing whether balanced activation grouping transfers across
different multimodal integration designs.

\noindent\textbf{Qwen3-VL dense models.}
The 8B and 32B Qwen3-VL-Instruct checkpoints~\cite{bai2025qwen3} use dense
decoders from the same model family. The 8B model supports direct comparison
with LLaVA-OneVision at a similar scale, while the 32B model tests whether the
accuracy benefit of MAB-Sparse persists as decoder capacity increases. Their
shared family also makes this scale comparison less confounded by architecture
differences.

\noindent\textbf{Qwen3-VL MoE model.}
The 30B-A3B checkpoint~\cite{bai2025qwen3} is a mixture-of-experts model with
approximately 30B total parameters and 3B activated parameters per token. It
evaluates whether MAB-Sparse extends beyond dense FFNs to routed expert
computation. As detailed in Section~\ref{app:detailed-experimental-settings},
the router remains dense, while routed Gate/Up and Down inputs use site-specific
layer-level MCR mappings shared across experts.

\subsection{Datasets}
\label{app:datasets}

\noindent\textbf{Calibration dataset.}
We sample 2,048 image--text examples from ShareGPT4V~\cite{chen2024sharegpt4v}
for offline calibration. ShareGPT4V contains diverse natural images paired with
high-quality, information-rich descriptions that cover objects, attributes,
spatial relations, and broader visual context. Such examples provide both
substantial visual-token responses and varied language-token semantics, which
are needed to estimate the separate activation statistics used by MCR and HBG.
Calibration requires only multimodal inputs and does not use task labels.
Using this generic corpus, rather than the training data of each downstream
benchmark, also avoids task-specific calibration and provides a stricter test
of transfer. The calibration-domain experiments in the main paper show that
these statistics generalize comparably to task-matched calibration data.

\noindent\textbf{Evaluation benchmarks.}
We use the standard LMMS-Eval~\cite{zhang2025lmms} task configurations and
official metrics. The evaluated suite contains the following nine benchmarks.

\noindent\textbf{DocVQA.}
DocVQA~\cite{mathew2021docvqa} evaluates question answering over document
images. Its questions require recognizing textual content while understanding
document layout and the relationships among fields, making it a representative
test of OCR-intensive and document-level multimodal understanding. We evaluate
the validation split used by LMMS-Eval.

\noindent\textbf{GQA.}
GQA~\cite{hudson2019gqa} evaluates compositional reasoning over real-world
images. Questions are constructed around objects, attributes, relations, and
scene-graph structure, requiring grounded spatial and relational reasoning
rather than visual recognition alone.

\noindent\textbf{MME.}
MME~\cite{fu2026mme} provides a broad evaluation of both perception and
cognition through 14 subtasks. It uses paired yes/no questions to probe object
recognition, OCR, spatial understanding, commonsense reasoning, and related
capabilities. We report its official aggregate score, which explains its
different numerical scale from the accuracy-based benchmarks.

\noindent\textbf{MMMU.}
MMMU~\cite{yue2024mmmu} contains expert-level multimodal questions drawn from
college examinations, quizzes, and textbooks across 30 subjects and six broad
disciplines. Its diagrams, charts, photographs, and scientific figures test
disciplinary knowledge together with multi-step visual reasoning. We use the
MMMU validation configuration.

\noindent\textbf{MMStar.}
MMStar~\cite{chen2024we} is a curated, vision-indispensable benchmark covering
six core multimodal capabilities. Its samples are selected to reduce questions
that can be answered from language priors alone and to limit data leakage,
making performance more dependent on genuine use of the visual input.

\noindent\textbf{MuirBench.}
MuirBench~\cite{wang2025muirbench} evaluates robust multi-image understanding
through tasks such as scene comparison, ordering, and reasoning over multiview
or temporal relations. Each question jointly depends on multiple images, so it
also represents the longer multimodal contexts for which prefill efficiency is
particularly important.

\noindent\textbf{POPE.}
POPE~\cite{li2023evaluating} evaluates object hallucination with polling-based
object-presence questions. Positive and sampled negative queries test whether a
model grounds its answers in the image instead of producing plausible but
absent objects. We report the official POPE accuracy.

\noindent\textbf{TextVQA.}
TextVQA~\cite{singh2019towards} evaluates question answering over text appearing
in natural scene images, including signs, labels, and other embedded text. It
requires combining scene-text recognition with the surrounding visual and
linguistic context. We evaluate the validation split.

\noindent\textbf{MathVista.}
MathVista~\cite{lu2024mathvista} evaluates mathematical reasoning grounded in
visual contexts such as charts, diagrams, geometry figures, and scientific
illustrations. It requires both accurate visual interpretation and multi-step
quantitative reasoning. We use the official testmini configuration.

Together, these benchmarks span general and compositional VQA, OCR and document
understanding, hallucination, expert knowledge, multi-image contexts, and visual
mathematical reasoning, providing broad coverage of the multimodal capabilities
affected by decoder-prefill activation sparsity.

\end{document}